\documentclass{article}

\usepackage{microtype}
\usepackage{graphicx}
\usepackage{booktabs}
\usepackage{multirow}
\usepackage{placeins}
\usepackage{hyperref}

\usepackage[preprint]{icml2027}
\makeatletter
\renewcommand{\ICML@preprint}{}
\makeatother
\hypersetup{pdfsubject={Preprint}}
\usepackage{xurl}
\usepackage{amsmath}
\usepackage{amssymb}
\usepackage{mathtools}
\usepackage{amsthm}

\theoremstyle{plain}
\newtheorem{theorem}{Theorem}
\newtheorem{proposition}{Proposition}
\theoremstyle{definition}
\newtheorem{definition}{Definition}

\newcommand{\RTS}{\mathrm{RTS}}
\newcommand{\Solved}{\mathrm{Solved}@10}
\newcommand{\CSex}{\mathrm{CS}_{\mathrm{exact}}@10}
\newcommand{\CSiso}{\mathrm{CS}_{\mathrm{iso}}@10}
\newcommand{\CShard}{\mathrm{CS}_{\mathrm{hard\_transfer}}@10}
\newcommand{\CSnov}{\mathrm{CS}_{\mathrm{novel\_transfer}}@10}
\newcommand{\passk}[1]{\widehat{\mathrm{pass}}^{#1}}
\newcommand{\Pcond}{\hat{P}(C_x{=}5\mid\RTS{\leq}10)}
\definecolor{rawPoint}{HTML}{384D64}
\definecolor{procPoint}{HTML}{006D65}
\newcommand{\rawDot}{\textcolor{rawPoint}{\small$\circ$}}
\newcommand{\procDot}{\textcolor{procPoint}{\rule[.42pt]{3.65pt}{3.65pt}}}
\newcommand{\pairTicks}{\begingroup\setlength{\unitlength}{2.15pt}%
\begin{picture}(39,3)(-2,0)
\put(0,1.3){\makebox(0,0){\scriptsize 0}}
\put(10,1.3){\makebox(0,0){\scriptsize 10}}
\put(20,1.3){\makebox(0,0){\scriptsize 20}}
\put(30,1.3){\makebox(0,0){\scriptsize 30}}
\end{picture}\endgroup}
\newcommand{\retainedPair}[2]{\begingroup\setlength{\unitlength}{2.15pt}%
\begin{picture}(39,4)(-2,-1)
\color{rawPoint!24}\linethickness{0.35pt}
\multiput(0,-1)(10,0){4}{\line(0,1){4.8}}
\put(0,1.35){\line(1,0){35}}
\put(#1,2.46){\makebox(0,0){\rawDot}}
\put(#2,0.24){\makebox(0,0){\procDot}}
\end{picture}\endgroup}

\icmltitlerunning{RTS-Bench: Repeatability and Transfer After First Success in Open-Weight LLMs}

\begin{document}

\twocolumn[
  \icmltitle{RTS-Bench for Measuring Repeatability and Transfer\texorpdfstring{\\}{ } After First Success in Open-Weight LLMs}

  \icmlsetsymbol{corresponding}{*}
  \begin{icmlauthorlist}
    \icmlauthor{Zhenyu Peng}{dhu}
    \icmlauthor{Tingting Wang}{sjtu}
    \icmlauthor{Xingxuan Zhang}{sjtu}
    \icmlauthor{Yuanyi Zheng}{sjtu,corresponding}
  \end{icmlauthorlist}
  \icmlaffiliation{dhu}{Donghua University, Shanghai, China}
  \icmlaffiliation{sjtu}{Shanghai Key Laboratory of Neuro-Ultrasound for Diagnosis and Treatment, Department of Ultrasound in Medicine, Shanghai Sixth People's Hospital Affiliated to Shanghai Jiao Tong University School of Medicine, Shanghai, China}
  \icmlcorrespondingauthor{Yuanyi Zheng}{zhengyuanyi@sjtu.edu.cn}
  \icmlkeywords{LLM Evaluation, Agent Memory, Repeatability, Counterfactual Replay, Test-Time Adaptation}

  \vskip 0.18in
]

\printAffiliationsAndNotice{}

\begin{abstract}
How much does a note saved at first success help a frozen language model solve the problem again or handle a variant? RTS-Bench clears history before each trial and randomizes memory interventions at the same solved checkpoint. Task-specific notes improve five-trial repeatability over length-matched shuffled notes on two Qwen models; the pooled Phi-4-mini estimate is inconclusive. On a shared roster, neither Qwen model shows a Holm-adjusted advantage over shuffle for failure-only Reflexion, frozen-bank ExpeL, or A-MEM with within-task updates, and ExpeL lowers Qwen4 end-to-end retention relative to stateless search. On Qwen4's pooled solved math pairs, rewritten and scrubbed notes yield larger single-trial gains on originals than variants in exploratory comparisons with shuffle and clear. In a pre-registered synthetic rule-invalidation stress-test with zero blind recovery, Phi-4-mini shows Holm-adjusted stale-rule overrides over clear and a rule-validity interaction, attenuating toward ceiling on stronger models. A single passing probe can admit harmful notes. Strict paired gating raises the ratio of favorable to unfavorable acceptance rates but rejects most favorable cases; with two probes per arm, an online tie rule costs four probes per solved task without a reliable pooled gain over keeping all notes.
\end{abstract}

\section{Introduction}
\label{sec:intro}

Frozen language models can solve hard reasoning problems after iterative search using verifier feedback or distilled notes \citep{madaan2023selfrefine,shinn2023reflexion,suzgun2026dynamic,zhang2026ace,ouyang2026reasoningbank}. Yet one verified success after multiple attempts can mask severe cold-start instability (fixed-difficulty example in Appendix~\ref{app:proofs}). Evaluating whether external memory helps repeatability therefore requires separating persistent reuse from task selection and sampling variance.

Prior suites address separate pieces of this problem. Repeated-trial and revision benchmarks---$\tau$-bench \citep{yao2025taubench}, reliability audits \citep{rabanser2026reliability}, and RefineBench \citep{lee2026refinebench}---omit freezing external state at first success. Streaming-memory and evolving-harness benchmarks---MemoryBench \citep{ai2026memorybench}, MemoryAgentBench \citep{hu2026memoryagentbench}, Evo-Memory \citep{wei2025evomemory}, EvoMemBench \citep{wang2026evomembench}, and EvoHarnessBench \citep{ke2026evoharnessbench}---follow policy-specific trajectories, so solved task sets and contexts diverge. Failed-trace debuggers such as CAR and AgenTracer \citep{shah2026car,zhang2025agentracer} intervene inside failed traces with prior history intact. None combines freezing external state at first verified success, clearing history before every trial, and swapping interventions at identical checkpoints.

\begin{figure*}[t]
    \centering
    \includegraphics[width=0.66\textwidth]{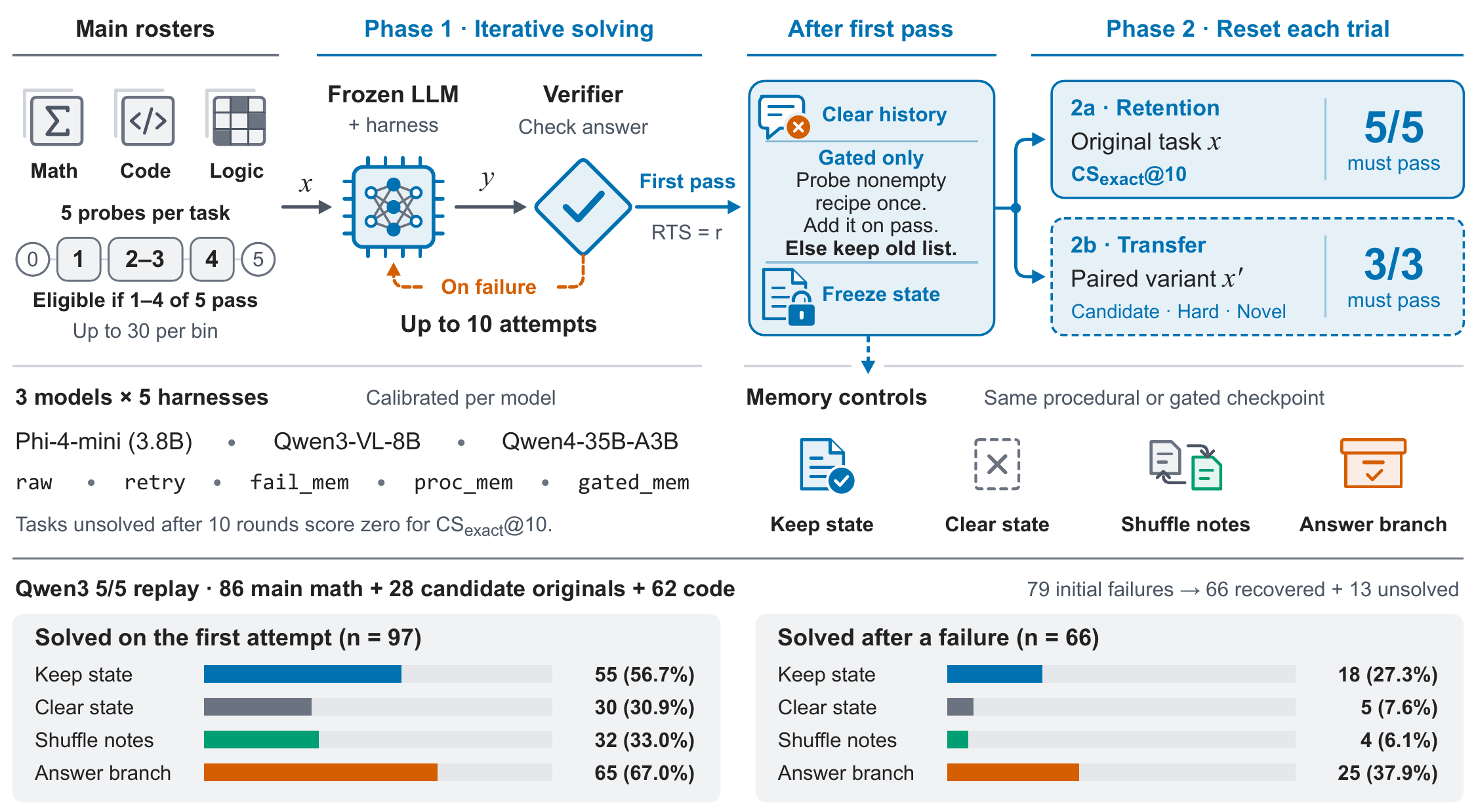}
    \caption{\textbf{Search ends at first success. Each repeat or variant starts with an empty history.} Only the gated policy tests a nonempty recipe in one unscored cold trial. A pass adds it to the list. Failure or no proposal preserves the prior list, possibly empty. Below, replacing logic puzzles with candidate math originals yields the Qwen3-VL-8B replay roster. We separate immediate solves from recoveries (Appendix~\ref{app:trace}).}
    \label{fig:overview}
\end{figure*}

Consider a saved program that passes every repeat. Its exact text may suffice on the original and mislead the solver after a change to the problem. Even an unrelated note changes prompt length. And a single validation success on an easy task may conceal a drop in reliability. These possibilities call for interventions at the same checkpoint, a common scale for originals and variants, and a comparison with clearing memory (Figure~\ref{fig:overview}).

RTS-Bench measures joint solve-and-retain rates, then swaps interventions at identical solves. Kept notes beat length-matched shuffle on both Qwen models after Holm correction, while Phi-4-mini is inconclusive; cached programs lead on Code but never exceed keep on calibrated math variants. On a shared roster, adapted memory systems show no adjusted gain over stateless search, and Qwen4 loses retention under ExpeL. On pooled solved Qwen4 math pairs, rewritten and scrubbed notes leave larger single-trial gains on originals than variants, and a rule-invalidation stress-test (Appendix~\ref{app:pris}) isolates stale-rule overrides from scrubbed notes off ceiling. We also ask what paired probes reveal about keeping a note.

We make five contributions.
\begin{enumerate}\setlength{\itemsep}{1pt}\setlength{\parskip}{0pt}
  \item \textbf{Controlled checkpoint replay (Sec.~\ref{sec:v5_main}).} Swap kept, cleared, length-matched shuffled, and cached arms in randomized order at identical first-success checkpoints.
  \item \textbf{Dual-denominator protocol and retry ceiling (Sec.~\ref{sec:theory}).} Pair full-roster scoring (unsolved $=0$) with conditional replay and bound feedback-only retries.
  \item \textbf{External memory, transfer, and leakage audits (Sec.~\ref{sec:ext_mem_v6}).} Test Reflexion, ExpeL, and A-MEM under unified sandboxing, cross-model transfer, and blind note-only recovery checks.
  \item \textbf{Matched-exponent transfer test (Sec.~\ref{sec:theory}, \ref{sec:v7a_synthesis}).} Compare originals and variants at matched exponents vs.\ shuffled and cleared controls, noting what non-uniformity leaves open; add a pre-registered rule-invalidation stress-test isolating stale-procedure fixation (Appendix~\ref{app:pris}).
  \item \textbf{Counterfactual gating analysis (Sec.~\ref{sec:theory}, \ref{sec:v7a_synthesis}).} Derive the risk of harmful admission and a signed shift in selection bias. Show why probe counts cannot identify tie utility and measure the cost of paired probes.
\end{enumerate}

\section{Related Work}
\label{sec:related}

Table~\ref{tab:benchmark_comparison} (Appendix~\ref{app:full_main_results}) compares protocols by state timing, shared checkpoints, and denominators: consistency suites omit first-success freezing, streaming suites follow policy-specific trajectories, and failed-trace debuggers retain prior history. Memory agents \citep{shinn2023reflexion,zhao2024expel,xu2025amem,zhang2026ace,suzgun2026dynamic,ouyang2026reasoningbank} motivate testing what saved content adds once task and checkpoint are fixed. RTS-Bench freezes $\mu^\star$ at first success, clears history, and swaps arms at identical checkpoints.

\section{Protocol and Theoretical Analysis}
\label{sec:theory}

Let a frozen model $\mathcal{M}$ and harness $\mathcal{H}$ attempt a task $x$ with binary verifier $V_x$. Definition~\ref{def:protocol} formalizes how we separate search from repeatability and transfer.

\begin{definition}[Two-Phase Longitudinal Evaluation]
\label{def:protocol}
(1) \textbf{Phase 1 (Search, $\le R_{\max}{=}10$ rounds):} Initialize $\mu_0{=}\emptyset, h_0{=}[\,]$. For $r{=}1,\dots,R_{\max}$, sample $y_r \sim \mathcal{H}(\mathcal{M},x,h_{r-1},\mu_{r-1})$ and check $V_x(y_r)$. If $V_x(y_r){=}0$ and $r{<}R_{\max}$, update history $h_r$ and state $\mu_r$ according to the policy and continue. At the first $V_x(y_r){=}1$, apply any policy-specific first-success update to produce frozen state $\mu^\star$, record $\RTS(x){=}r$, and stop. If all $R_{\max}$ rounds fail, set $\RTS(x){=}\infty$, skip Phase~2 cold starts, and score zero in full-roster retention and transfer.
(2) \textbf{Phase 2a (Retention, $K{=}5$):} Clear history while holding $\mu^\star$ fixed and count passes $C_x \in \{0,\dots,5\}$ (unsolved $=0$), writing $E_i \triangleq \{\RTS_i \le R_{\max}\}$, for both the full-roster rate and the conditional rate among solved tasks:
\begin{align}
  \CSex &= N^{-1}\sum_{i=1}^N \mathbb{I}[E_i \land C_{x_i}{=}K], \\
  \Pcond &= \frac{\sum_i \mathbb{I}[E_i \land C_{x_i}{=}K]}{\sum_i \mathbb{I}[E_i]}.
\end{align}
We also report unbiased $\passk{k} = N^{-1}\sum_i \binom{C_{x_i}}{k}/\binom{5}{k}$ \citep{yao2025taubench}, distinct from $\mathrm{pass}\text{@}k$ \citep{chen2021evaluating}.
(3) \textbf{Phase 2b (Transfer, $3$ trials):} Pass $\mu^\star(x)$ to three empty-history trials on paired variant $x'$; transfer succeeds iff all three pass. Every task with a paired variant enters the denominator, with unsolved originals scored as zero.
\end{definition}

Three formal results guide our empirical tests: Proposition~\ref{prop:retry_ceiling} bounds expected gains from feedback-only retries, Proposition~\ref{prop:qcb} defines a matched-exponent Query-Conditional Binding gap ($\Delta_{\mathrm{QCB}}^{(k)}$) for variant transfer, and Theorem~\ref{thm:pca} motivates Paired Counterfactual Abstention (PCA; strict rule \texttt{PCA-Strict} and online tie-breaker \textsc{PCA-Online}, Algorithm~\ref{alg:pca_online}).

\begin{proposition}[Feedback-only retention ceiling]\label{prop:retry_ceiling}
Fix task $x$ with stateless pass probability $p$. If \texttt{retry} solves within $R$ rounds with probability $s\le 1$ and both \texttt{retry} and \texttt{raw} reset to $K$ i.i.d.\ $\mathrm{Bernoulli}(p)$ cold starts after solving, then for $Z_h = \mathbb{I}[\RTS_h \le R \land C_x{=}K]$,
\begin{align}
  \mathbb{E}[Z_{\rm retry}-Z_{\rm raw}\mid x]
  &= \bigl(s-[1-(1-p)^R]\bigr)p^K \nonumber \\
  &\le (1-p)^R p^K.
\end{align}
For $R{=}10, K{=}5$, the bound peaks at $p{=}K/(R+K){=}1/3$:
\begin{equation}\label{eq:retry_ceiling}
  \max_{p\in[0,1]}(1-p)^{10}p^5 = (2/3)^{10}(1/3)^5 \simeq 7.1364\times 10^{-5}.
\end{equation}
\end{proposition}
\noindent\textit{Remark.} If \texttt{retry} and \texttt{raw} solve with equal probability, the expected difference is zero. Equation~(\ref{eq:retry_ceiling}) bounds expected gains; finite samples may exceed it, and persistent state violates its premise (Appendix~\ref{app:proofs}).

\begin{proposition}[Matched-exponent transfer contrast]\label{prop:qcb}
Fix a solved pair $(x,x')$, state $\mu$ distilled from $x$, and baseline $b\in\{\texttt{shuffle},\texttt{clear}\}$. For matched exponent $k\in\{1,3\}$, let $O_\mu^{(k)}=\binom{C_{x,\mu}}{k}/\binom{5}{k}$ and $V_\mu^{(k)}=\binom{C'_{x',\mu}}{k}/\binom{3}{k}$, and define the Query-Conditional Binding gap
\begin{equation}\label{eq:delta_qcb}
  \Delta_{\mathrm{QCB}}^{(k)}(\mu;b) \triangleq \mathbb{E}\!\bigl[(O_\mu^{(k)}-O_b^{(k)})-(V_\mu^{(k)}-V_b^{(k)})\bigr].
\end{equation}
Under equal mean per-trial gains ($\mathbb{E}[p_{x,\mu}-p_{x,b}]=\mathbb{E}[p_{x',\mu}-p_{x',b}]$), $\Delta_{\mathrm{QCB}}^{(1)}(\mu;b)=0$ even when baseline difficulties differ. All-success rates depend nonlinearly on both baseline and exponent. Equal per-trial gains can therefore produce a gap at $5/5$ versus $3/3$, or even at matched $3/3$ (Appendix~\ref{app:proofs}). We use $k{=}1$ for the additive question and $k{=}3$ for exploratory stability comparisons. A nonzero gap alone cannot distinguish query-specific cues, differences in procedural applicability, or donor interference under \texttt{shuffle}.
\end{proposition}

\begin{figure*}[t]
    \centering
    \includegraphics[width=\textwidth]{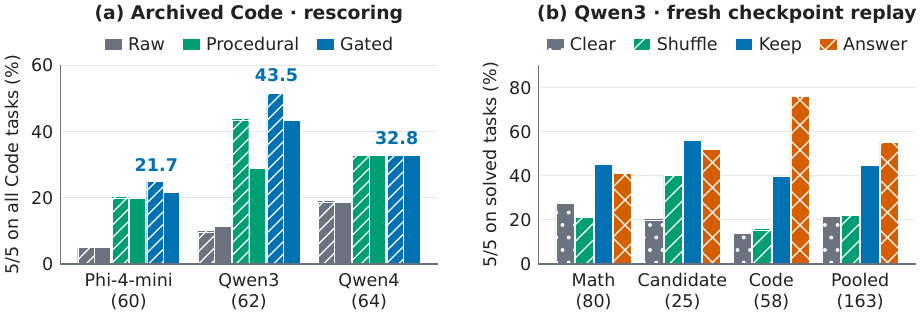}
    \caption{\textbf{Full-suite rescoring lowers Qwen3 Code retention. Fresh replay favors keeping notes over shuffle.} (a) Hatched bars show historical sampled-test retention ($\leq 15$ tests). Adjacent solid bars use the full suite on the same programs. Labels show gated full-suite rates. (b) Randomized Qwen3 replay at solved checkpoints. The answer arm supplies up to 3,800 characters of the first accepted program, and every branch generates fresh programs scored on the full suite.}
    \label{fig:fig5}
\end{figure*}

\begin{theorem}[Harmful-memory paradox, signed selection shift, and tie-break non-identifiability]\label{thm:pca}
At solved checkpoint $x$, let $p_0(x)$ and $p_1(x)$ be cold-start pass probabilities under a fallback state $\emptyset$ and candidate state $\mu$. Conditional on $(p_0(x),p_1(x))$, probes $Y_b\sim\mathrm{Bernoulli}(p_b)$ and $K$ fresh disjoint evaluation trials are mutually independent. This binary choice matches \texttt{gated\_mem} on first-round solves (empty prior list $L{=}\emptyset$) and Algorithm~\ref{alg:pca_online}; when a nonempty failure list $L$ exists, \texttt{gated\_mem} retains $L$ on rejection (with $p_0$ representing $L$) and skips validation for empty proposals.
\begin{enumerate}\setlength{\itemsep}{1pt}\setlength{\parskip}{0pt}
  \item \textbf{Harmful-memory acceptance:} Single-trial gating (\texttt{1-Gate}) accepts $\mu$ iff $Y_1{=}1$. When $0 < p_1 < p_0$, it admits $\mu$ with probability $p_1$, incurring strictly positive expected loss $L_{\rm 1g}(x) = p_1(p_0^K - p_1^K)$ (example in Appendix~\ref{app:proofs}).
  \item \textbf{Ease-selection bias:} For non-degenerate $p_0$ and $\mathbb{E}[p_1]{>}0$, $\mathbb{E}[p_0\mid Y_1{=}1] - \mathbb{E}[p_0] = \mathrm{Cov}(p_0,p_1)/\mathbb{E}[p_1]$, which is strictly positive under $p_1\equiv p_0$.
  \item \textbf{Signed shift under strict gating.} Strict PCA (\texttt{PCA-Strict}) accepts iff $Y_1{=}1\land Y_0{=}0$, scaling harmful acceptance by $(1-p_0)$. Under $\mathrm{d}Q \propto p_1\,\mathrm{d}P$ (with $\mathbb{E}_Q[1-p_0]>0$ and $\mathrm{Var}_Q(p_0)>0$),
  \begin{align}\label{eq:sel_bias}
    \mathbb{E}[p_0\mid Y_1{=}1,Y_0{=}0]
    &= \mathbb{E}[p_0\mid Y_1{=}1] - \frac{\mathrm{Var}_Q(p_0)}{\mathbb{E}_Q[1-p_0]} \nonumber \\
    &< \mathbb{E}[p_0\mid Y_1{=}1].
  \end{align}
  The signed shift need not reduce absolute bias. Under $p_1\equiv p_0$ with $\mathbb{E}[p_0(1-p_0)]{>}0$, $\mathbb{E}[p_0\mid Y_1{=}1,Y_0{=}0]$ falls below $\mathbb{E}[p_0]$ iff $\mathrm{Cov}(p_0, p_0(1-p_0))<0$.
  \item \textbf{Tie utility and non-identifiability:} For $m$ paired probes per arm $C_b\sim\mathrm{Binomial}(m,p_b)$ and $w(p)=p^c(1-p)^{m-c}$, accepting on tie $C_1{=}C_0{=}c$ improves expected $K$-trial retention iff
  \begin{align}\label{eq:eb_tie}
    \Psi_{m,c,K} \triangleq \mathbb{E}\!\bigl[w(p_1)w(p_0)(p_1^K - p_0^K)\bigr] > 0.
  \end{align}
  For any $m\ge 1$ and $K>m$, $\mathrm{sgn}(\Psi_{m,c,K})$ is not identifiable from $(C_1,C_0)$ alone via shifted Legendre perturbations of degree $m+K$. Under uniform-sign shifts ($p_1\ge p_0$ or $p_1\le p_0$ a.s.), weak sign preservation holds with strict sign equality iff $\Pr(p_1{\ne}p_0){=}0$ or $\Pr(p_1{\ne}p_0\land w(p_1)w(p_0){>}0){>}0$. Appendix~\ref{app:proofs} gives the coupling proof, boundary counterexample, and $m{=}2$ heuristic $\Delta_2^{\rm hi} = 2\mathbb{E}[p_1p_0(p_1-p_0)]$ (not Bayes-optimal for $K>m$).
\end{enumerate}
\end{theorem}

\begin{algorithm}[!tb]
  \caption{PCA-Online and PCA-Online-Hi (diagnostic counterfactual tie-break, $O(1)$ state)}
  \label{alg:pca_online}
  \begin{algorithmic}[1]
    \STATE Initialize $N_+, N_- \leftarrow 0$ (and $N_+^{\rm hi}, N_-^{\rm hi} \leftarrow 0$ for $m{=}2$).
    \FOR{each newly solved task $x_t$ with candidate $\mu_t$}
      \STATE Draw $m$ empty-history probes per arm ($2m$ probes total): $C_{1,t}$ under $\mu_t$, $C_{0,t}$ under $\emptyset$.
      \IF{$C_{1,t} > C_{0,t}$} \STATE \textbf{accept} $\mu_t$
      \ELSIF{$C_{1,t} < C_{0,t}$} \STATE \textbf{abstain} ($\emptyset$)
      \ELSIF{$C_{1,t} = C_{0,t} > 0$}
        \IF{($N_+ > N_-$ for \textsc{PCA-Online}) or ($N_+^{\rm hi} > N_-^{\rm hi}$ for \textsc{PCA-Online-Hi}, $m{=}2$)}
          \STATE \textbf{accept} $\mu_t$
        \ELSE \STATE \textbf{abstain} ($\emptyset$)
        \ENDIF
      \ELSE \STATE \textbf{abstain} ($\emptyset$) \hfill\COMMENT{$0{=}0$ tie}
      \ENDIF
      \STATE Update after decision: $N_+ \mathrel{+}= \mathbb{I}[C_{1,t}>C_{0,t}]$, $N_- \mathrel{+}= \mathbb{I}[C_{0,t}>C_{1,t}]$; for $m{=}2$, also $N_+^{\rm hi} \mathrel{+}= \mathbb{I}[C_{1,t}{=}2,C_{0,t}{=}1]$ and $N_-^{\rm hi} \mathrel{+}= \mathbb{I}[C_{1,t}{=}1,C_{0,t}{=}2]$.
    \ENDFOR
  \end{algorithmic}
\end{algorithm}

\paragraph{Voting, tie-breaking, and fallback rules.}
Each five-trial checkpoint yields 5 ($m{=}1$: $1{\to}4/4$; 5,870) or 10 ($m{=}2$: $2{\to}3/3$; 11,740) folds from \texttt{keep}/\texttt{clear}. Probes and holdouts are disjoint within each fold but recur across folds. \texttt{1-Gate} accepts iff $Y_1{=}1$ and \texttt{1-G}$_2$ iff $C_1{=}2$; else $\emptyset$. \texttt{PCA-Strict} ($2m$ probes) accepts iff $C_1{>}C_0$, abstaining on $C_1{\le}C_0$. \textsc{PCA-Online} (\texttt{PO}$_1$, \texttt{PO}$_2$) accepts $C_1{>}C_0$, abstains on $C_1{<}C_0$ and $0{=}0$, and accepts positive ties ($1{=}1,2{=}2$) iff prior counts give $N_+{>}N_-$ (order-dependent; updated post-decision; $N_+{=}N_-$ abstains). \textsc{PCA-Online-Hi} (\texttt{PO}$_2^{\rm hi}$, $m{=}2$) uses $N_+^{\rm hi}{>}N_-^{\rm hi}$ from $(2,1)$ vs.\ $(1,2)$ (100 streams, seed \texttt{20261031}).

\section{Benchmark Design and Safeguards}
\label{sec:design}

\begin{table*}[t]
\centering
\caption{\textbf{Cross-model randomized replay replicates note-specific retention on Qwen4-35B-A3B and Code answer-cache gains across models, while narrowing Phi-4-mini's historical candidate-pair keep-versus-shuffle gap to non-significance.} Fresh length-matched four-branch trials at solved gated checkpoints for Phi-4-mini ($n{=}175$ originals, $118$ variants) and Qwen4-35B-A3B ($n{=}138$ originals, $29$ variants), complementing Qwen3-VL-8B in Table~\ref{tab:v4_controls}a. G/L counts gains/losses favoring keep; $p_2$ is exact two-sided and unadjusted (Holm families in Appendix~\ref{app:v4_provenance}).}
\label{tab:v5_cross_model_replay}
\footnotesize
\setlength{\tabcolsep}{3.6pt}
\renewcommand{\arraystretch}{0.96}
\resizebox{0.89\textwidth}{!}{%
\begin{tabular}{l r rrrr rr rr}
\toprule
\multicolumn{10}{l}{\textbf{(a) Fresh replay at matched Phi-4-mini checkpoints}}\\
\midrule
& & \multicolumn{4}{c}{Success rate ($\uparrow$)} & \multicolumn{2}{c}{Keep vs.\ clear} & \multicolumn{2}{c}{Keep vs.\ shuffle}\\
\cmidrule(lr){3-6}\cmidrule(lr){7-8}\cmidrule(lr){9-10}
Slice (endpoint) & $n$ & Clear & Shuffle & Keep & Answer & G/L & $p_2$ & G/L & $p_2$ \\
\midrule
Main Math (Orig.)          &  71 &  9.9\% &  4.2\% &  5.6\% &  8.5\% &  3/6 & 0.508  &  4/3 & 1.000 \\
Main Math (Var. 3/3)       &  57 &  7.0\% &  7.0\% &  8.8\% &  7.0\% &  3/2 & 1.000  &  3/2 & 1.000 \\
Candidate pairs (Orig.)    &  61 &  6.6\% & 19.7\% & 23.0\% &  9.8\% & 11/1 & 0.0063 &  8/6 & 0.791 \\
Candidate pairs (Var. 3/3) &  61 & 19.7\% & 23.0\% & 19.7\% & 19.7\% &  8/8 & 1.000  &  6/8 & 0.791 \\
Full-suite Code            &  43 & 14.0\% & 16.3\% & 23.3\% & 90.7\% &  7/3 & 0.344  &  6/3 & 0.508 \\
All math originals         & 132 &  8.3\% & 11.4\% & 13.6\% &  9.1\% & 14/7 & 0.189  & 12/9 & 0.664 \\
All originals (incl. Code) & 175 &  9.7\% & 12.6\% & 16.0\% & 29.1\% & 21/10 & 0.0708 & 18/12 & 0.362 \\
\midrule
\multicolumn{10}{l}{\textbf{(b) Fresh replay at matched Qwen4-35B-A3B checkpoints}}\\
\midrule
& & \multicolumn{4}{c}{Success rate ($\uparrow$)} & \multicolumn{2}{c}{Keep vs.\ clear} & \multicolumn{2}{c}{Keep vs.\ shuffle}\\
\cmidrule(lr){3-6}\cmidrule(lr){7-8}\cmidrule(lr){9-10}
Slice (endpoint) & $n$ & Clear & Shuffle & Keep & Answer & G/L & $p_2$ & G/L & $p_2$ \\
\midrule
Main Math (Orig.)          &  72 & 31.9\% & 26.4\% & 40.3\% & 51.4\% & 14/8 & 0.286  & 16/6 & 0.0525 \\
Main Math (Var. 3/3)       &  20 & 45.0\% & 60.0\% & 35.0\% & 25.0\% &  1/3 & 0.625  &  1/6 & 0.125 \\
Candidate pairs (Orig.)    &   9 & 22.2\% & 33.3\% & 44.4\% & 44.4\% &  2/0 & 0.500  &  2/1 & 1.000 \\
Candidate pairs (Var. 3/3) &   9 & 22.2\% & 11.1\% & 77.8\% & 33.3\% &  5/0 & 0.0625 &  6/0 & 0.0313 \\
Full-suite Code            &  57 & 22.8\% & 24.6\% & 40.4\% & 57.9\% & 15/5 & 0.0414 & 12/3 & 0.0352 \\
All math originals         &  81 & 30.9\% & 27.2\% & 40.7\% & 50.6\% & 16/8 & 0.152  & 18/7 & 0.0433 \\
All originals (incl. Code) & 138 & 27.5\% & 26.1\% & 40.6\% & 53.6\% & 31/13 & 0.0096 & 30/10 & 0.0022 \\
\bottomrule
\end{tabular}%
}
\end{table*}

To calibrate task difficulty, we probe each model with five stateless attempts and retain mixed-outcome tasks across low, middle, and high bins without reallocating shortages (Appendix~\ref{app:protocol}).
\textbf{Domains.} Our benchmark covers three verifiable reasoning domains. Competition math draws from AIME (1983--2025), MATH-Hard \citep{hendrycks2021math}, and MATH-Perturb Simple/Hard pairs \citep{huang2025mathperturb}, audited against a sealed holdout set. Competitive programming draws from \textsc{LiveCodeBench} (\texttt{release\_v5}+\,) \citep{jain2025livecodebench}: original historical runs used sampled private tests under \texttt{python -I} and resource limits without OS-level isolation, whereas all full-suite rescoring, fresh replay, shared-panel, and external-memory runs execute inside an unprivileged Linux sandbox combining Landlock ABI v4, seccomp-bpf, \nolinkurl{no_new_privs}, and resource limits against full archived suites (details and containment checks in Appendices~\ref{app:design_details} and~\ref{app:v4_provenance}). Logic puzzles draw from \textsc{ZebraLogic} \citep{lin2025zebralogic} with disjoint same-size variants. Separate candidate math pairs (\texttt{math\_iso}) combine GSM-Symbolic p2 \citep{mirzadeh2025gsmsymbolic}, Putnam-AXIOM \citep{gulati2025putnamaxiom}, and MATH-Perturb Level-5 pairs so that structural perturbations ($\CShard$) and novel logic twins ($\CSnov$) stay distinct.

\textbf{Policies and evaluation.} Our internal ladder compares five policies across three calibrated open-weight models: stateless \texttt{raw}, feedback-only \texttt{retry}, failure-note \texttt{fail\_mem}, recipe-storing \texttt{proc\_mem}, and validation-gated \texttt{gated\_mem}. In Section~\ref{sec:ext_mem_v6}, we add Reflexion \citep{shinn2023reflexion}, ExpeL \citep{zhao2024expel}, and A-MEM \citep{xu2025amem} under one unified \texttt{vLLM} runtime with full-suite sandboxed Code verification from round one. Paired binary comparisons use exact McNemar tests with Holm adjustment and paired bootstrap confidence intervals (full protocol and power analysis in Appendix~\ref{app:precision}).

\section{Full-Policy Results, Full-Suite Rescoring, and Checkpoint Replay}
\label{sec:v5_main}

Across the calibrated rosters for Phi-4-mini, Qwen3-VL-8B, and Qwen4-35B-A3B (Tables~\ref{tab:main_pooled}--\ref{tab:shared_models}, Appendix~\ref{app:full_main_results}), end-to-end policy gains depend strongly on both task mix and test strictness. Under our original sampled programming harness, Qwen3-VL-8B showed clear pooled gains for procedural and gated memory over stateless search. To test whether those gains depend on roster composition, we evaluated a six-model shared panel and observed large ordering shifts across domains. Rescoring the archived programming completions inside our unprivileged Linux sandbox with early stopping across complete suites (Figure~\ref{fig:fig5}a; Table~\ref{tab:v4_code_rescore}, Appendix~\ref{app:full_main_results}) confirms high agreement with the historical judge, yet stricter test suites trim \texttt{proc\_mem} retention on Qwen3-VL-8B and shift the programming-only gating contrast into sensitivity territory; without programming tasks, Qwen3's combined math and logic gains are no longer significant (Appendix~\ref{app:v4_provenance}). Because these runs remain end-to-end across distinct search trajectories, they cannot isolate whether saved notes cause repeatability gains.

\begin{figure*}[!t]
    \centering
    \includegraphics[width=\textwidth]{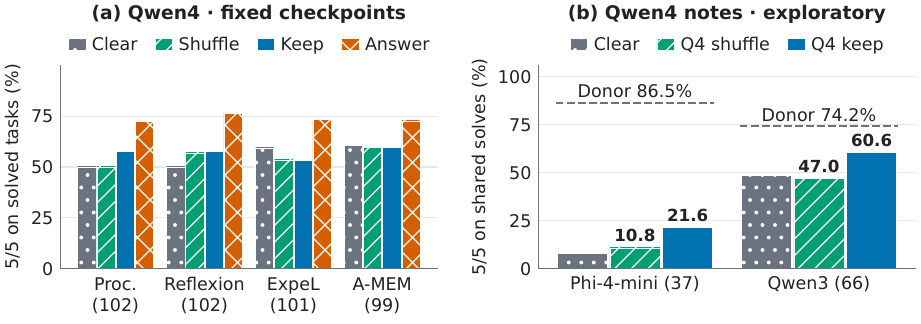}
    \caption{\textbf{Cached answers lead in Qwen4 replay. Matched Qwen4 notes have a directional advantage over shuffled Qwen4 notes on both recipients.} (a) Each policy uses its own solved subset of \texttt{shared120}. (b) Adjacent shuffle and keep bars hold recipient and author fixed on common solves. Neither contrast clears Holm correction. Dashed lines show Qwen4's own keep rates for context.}
    \label{fig:fig6_ext_mem}
\end{figure*}

\begin{table*}[!t]
\centering
\caption{\textbf{Qwen4 retains fewer tasks with ExpeL than with stateless search. Neither Qwen shows an adjusted keep advantage over shuffle for the three adaptations.} End-to-end (E2E) rates use all 120 tasks, with unsolved scored zero. $\Delta$ compares each policy with raw. Ret.\ lists 5/5 counts and rates. $P_k$ denotes $\passk{k}$. Tokens include amortized warm-up. Replay uses each policy's solved tasks ($n$). K, S and A denote keep, shuffle and answer. Differences are in pp with two-sided $p$ in parentheses. Holm families per model cover four E2E comparisons against raw and eight replay comparisons against clear or shuffle. A$-$K is unadjusted. Blind recovery uses nonempty notes only. $^\dagger$See Appendix~\ref{app:v4_provenance} for empty states.}
\label{tab:v6_ext_mem}\smallskip
\footnotesize
\setlength{\tabcolsep}{2.5pt}

\begin{tabular}{@{}l rrr rrr r rrrr rr r@{}}
\toprule
& \multicolumn{6}{c}{End-to-end on \texttt{shared120} (\%)} & \multicolumn{8}{c}{Replay (5/5, \%) and blind recovery (\%)}\\
\cmidrule(lr){2-7}\cmidrule(l){8-15}
Policy & Sol. & Ret. (\%) & $P_1$ & $P_3$ & Tok (k) & $\Delta$ ($p_{\rm H}$) & $n$ & Clr & Shf & Keep & Ans & K$-$S ($p_{\rm H}$) & A$-$K ($p_2$) & Blind\\
\midrule
\multicolumn{15}{l}{\textbf{(a) Qwen4-35B-A3B} (warm-up totals: ExpeL 267.6k, A-MEM 286.2k tokens)}\\
\texttt{raw}       & 105 & 60 (50.0) & 66.3 & 55.0 &  9.5 & ---                 & --- & ---  & ---  & ---  & ---  & ---              & ---               & ---\\
\texttt{proc\_mem} & 102 & 58 (48.3) & 65.0 & 53.3 & 11.8 & $-1.7$ (1.000)      & 102 & 50.0 & 50.0 & 57.8 & 72.5 & $+7.8$ (1.000)   & $+14.7$ (0.0059)  & 11.8\%\\
Reflexion$^\dagger$& 102 & 56 (46.7) & 63.2 & 51.9 & 11.6 & $-3.3$ (1.000)      & 102 & 50.0 & 56.9 & 57.8 & 76.5 & $+1.0$ (1.000)   & $+18.6$ (0.0002)  & 0.0\%\\
ExpeL              & 101 & 45 (37.5) & 60.7 & 45.4 & 13.9 & $-12.5$ (0.016)     & 101 & 59.4 & 53.5 & 53.5 & 73.3 & $+0.0$ (1.000)   & $+19.8$ (0.0002)  & 0.0\%\\
A-MEM              &  99 & 56 (46.7) & 64.5 & 52.6 & 15.8 & $-3.3$ (1.000)      &  99 & 60.6 & 59.6 & 59.6 & 72.7 & $+0.0$ (1.000)   & $+13.1$ (0.0072)  & 0.0\%\\
\midrule
\multicolumn{15}{l}{\textbf{(b) Qwen3-VL-8B} (warm-up totals: ExpeL 332.5k, A-MEM 360.1k tokens)}\\
\texttt{raw}       &  69 & 35 (29.2) & 41.8 & 32.5 &  8.7 & ---                 & --- & ---  & ---  & ---  & ---  & ---              & ---               & ---\\
\texttt{proc\_mem} &  66 & 38 (31.7) & 43.3 & 35.9 & 13.1 & $+2.5$ (1.000)      &  66 & 50.0 & 50.0 & 57.6 & 75.8 & $+7.6$ (1.000)   & $+18.2$ (0.0075)  & 12.1\%\\
Reflexion$^\dagger$&  64 & 34 (28.3) & 41.2 & 32.6 & 13.1 & $-0.8$ (1.000)      &  64 & 48.4 & 51.6 & 54.7 & 78.1 & $+3.1$ (1.000)   & $+23.4$ (0.0015)  & 0.0\%\\
ExpeL              &  62 & 33 (27.5) & 37.8 & 30.5 & 14.8 & $-1.7$ (1.000)      &  62 & 54.8 & 54.8 & 56.5 & 72.6 & $+1.6$ (1.000)   & $+16.1$ (0.0213)  & 0.0\%\\
A-MEM              &  64 & 38 (31.7) & 41.8 & 34.4 & 16.7 & $+2.5$ (1.000)      &  64 & 56.2 & 51.6 & 59.4 & 89.1 & $+7.8$ (1.000)   & $+29.7$ ($<$0.001)& 0.0\%\\
\bottomrule
\end{tabular}%

\end{table*}

\paragraph{Randomized four-branch checkpoint replay.}
At fixed first-success checkpoints, we randomize four arms (Table~\ref{tab:v5_cross_model_replay}, Figure~\ref{fig:fig5}b). Kept notes beat both controls after Holm correction on Qwen3-VL-8B and beat shuffle on Qwen4-35B-A3B. The Qwen4 contrast with clear misses the nine-test threshold. Both models gain on recoveries. On Phi-4-mini, pooled intervals span zero. Fresh replay narrows the candidate-original keep advantage over shuffle to non-significance, with trial order and resampling changing alongside length matching. Cached programs lead on full-suite Code (Holm on Phi and Qwen3, directional on Qwen4). On the six calibrated math variant cells, cache rates are at most those of keep. Appendix~\ref{app:full_main_results} reports recalibration and longer search, and Appendix~\ref{app:v4_provenance} details inference.

\begin{figure*}[!t]
    \centering
    \includegraphics[width=\textwidth]{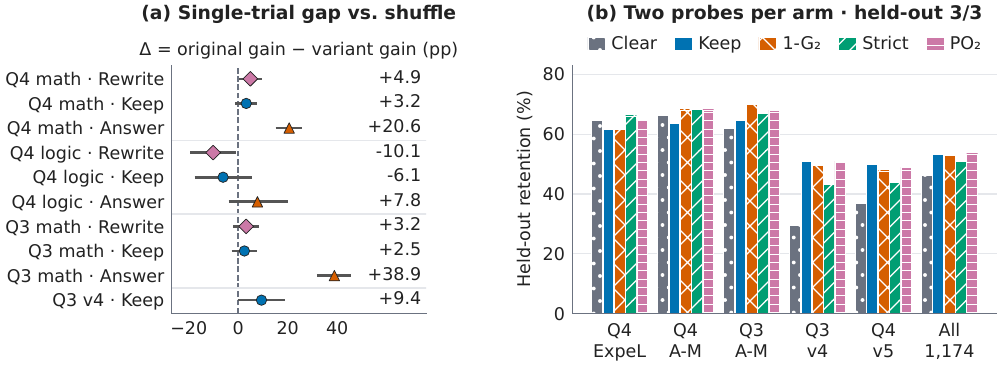}
    \caption{\textbf{Single-trial gains can differ between originals and variants. Gate performance depends on the comparator.} (a) Markers show $\Delta_{\rm QCB}^{(1)}$ with unadjusted task-level 95\% percentile intervals. Rewrite includes scrubbing. The last row uses historical Qwen3 math pairs. All other rows use solved v6 pairs. (b) Each of ten folds uses two probes per arm and three other trials for scoring. Trials recur across folds. A-M denotes A-MEM. Table~\ref{tab:v7a_ebpca} defines the rules.}
    \label{fig:fig8_theory_ebpca}
\end{figure*}

\begin{table*}[!t]
\centering
\caption{\textbf{Original minus variant gains (pp) at matched exponents.} O/V give original and variant rates, then gains against shuffle. Each gap uses shuffle (S) or clear (C). Parentheses give unadjusted two-sided paired $t$-test $p$ ($n{-}1$ df). $k{=}1$ targets mean per-trial gains and $k{=}3$ is exploratory. For rewritten and scrubbed Qwen4 math notes (first row), 95\% task percentile intervals are $[0.46,9.54]$ vs.\ S and $[0.79,8.83]$ vs.\ C at $k{=}1$ (component sensitivity in Table~\ref{tab:app_q4_math_design}). R denotes \texttt{abstract\_keep}.}
\label{tab:v7a_qcb}\smallskip
\footnotesize
\setlength{\tabcolsep}{3pt}

\begin{tabular}{@{}l r l c c c c c c@{}}
\toprule
Cohort / Slice & $n$ & Arm & O/V (\%) & $\Delta$O/$\Delta$V & $k{=}1$, S ($p$) & $k{=}1$, C ($p$) & $k{=}3$, S ($p$) & $k{=}3$, C ($p$)\\ 
\midrule
\multicolumn{9}{l}{\textbf{(a) Clean \texttt{variant\_cohort\_227} (5-arm randomized length-matched replay)}}\\
Q4 Math   & 160 & R & 94.1/82.7 & $+3.0/{-}1.9$ & $+4.9$ (0.0377) & $+4.8$ (0.0202) & $+10.9$ (0.0149) & $+9.2$ (0.0285)\\
Q4 Math   & 160 & Keep           & 93.1/83.3 & $+2.0/{-}1.2$ & $+3.2$ (0.1468) & $+3.2$ (0.1615) & $+9.1$ (0.0314)  & $+7.4$ (0.0851)\\
Q4 Math   & 160 & Answer  & 94.9/67.7 & $+3.8/{-}16.9$& $+20.6$ ($<$0.001)& $+20.6$ ($<$0.001)& $+34.0$ ($<$0.001)& $+32.4$ ($<$0.001)\\
Q4 GSM-Symb.\ P2 &  50 & R & 95.6/92.7 & $+4.4/{-}3.3$ & $+7.7$ (0.0352) & $-1.7$ (0.5570) & $+17.8$ (0.0458) & $-0.8$ (0.9185)\\
Q4 MATH-Perturb  & 110 & R & 93.5/78.2 & $+2.4/{-}1.2$ & $+3.6$ (0.2314) & $+7.8$ (0.0038) & $+7.7$ (0.1303)  & $+13.8$ (0.0059)\\
Q4 Logic twins   &  60 & R & 81.3/82.2 & $+1.0/{+}11.1$& $-10.1$ (0.0418)& $-4.4$ (0.3575) & $-18.2$ (0.0192) & $-10.0$ (0.2884)\\
Q4 Logic twins   &  60 & Keep           & 77.0/73.9 & $-3.3/{+}2.8$ & $-6.1$ (0.3061) & $-0.4$ (0.9334) & $-8.3$ (0.4007)  & $-0.2$ (0.9860)\\
Q3 Math   & 149 & R & 85.2/69.8 & $+3.9/{+}0.7$ & $+3.2$ (0.2338) & $+1.6$ (0.5156) & $+0.6$ (0.8663)  & $-4.4$ (0.2345)\\
Q3 Math   & 149 & Answer  & 87.1/36.0 & $+5.8/{-}33.1$& $+38.9$ ($<$0.001)& $+37.3$ ($<$0.001)& $+45.2$ ($<$0.001)& $+40.1$ ($<$0.001)\\
\midrule
\multicolumn{9}{l}{\textbf{(b) Exploratory comparison on historical v4/v5 math+iso variants (4-arm)}}\\
Qwen3 (v4)     &  68 & Keep           & 77.9/56.4 & $+9.4/{+}0.0$ & $+9.4$ (0.0582) & $+2.8$ (0.4537) & $+21.2$ (0.0057) & $+22.9$ (0.0011)\\
Qwen3 (v4)     &  68 & Answer  & 75.6/29.4 & $+7.1/{-}27.0$& $+34.0$ ($<$0.001)& $+27.4$ ($<$0.001)& $+38.2$ ($<$0.001)& $+40.0$ ($<$0.001)\\
Phi (v5)      & 118 & Keep           & 51.7/34.8 & $+0.3/{-}3.7$ & $+4.0$ (0.3515) & $+5.5$ (0.1918) & $+4.1$ (0.3834)  & $+7.0$ (0.1717)\\
Qwen4 (v5)   &  29 & Keep           & 72.4/66.7 & $+6.9/{-}1.2$ & $+8.1$ (0.4207) & $-1.4$ (0.8848) & $+3.1$ (0.8304)  & $-0.3$ (0.9797)\\
\bottomrule
\end{tabular}%

\end{table*}

\section{External Memory and Transfer}
\label{sec:ext_mem_v6}

We use full-suite Code verification from round one for all systems under the same \texttt{vLLM} runtime (Appendix~\ref{app:v4_provenance}).

\paragraph{External-memory baselines (\texttt{shared120}).}
On \texttt{shared120} (40 tasks per domain), Reflexion writes only after failure. ExpeL freezes episodes and rules from 60 disjoint warm-up tasks. A-MEM adds a within-task overlay to a frozen graph (Appendix~\ref{sec:v6_ext_mem_spec}). No adaptation shows a Holm-adjusted advantage over raw end-to-end or over shuffle in replay on either Qwen. ExpeL and A-MEM have the same observed rates as shuffle on Qwen4 and have positive point estimates on Qwen3. These tests establish neither equivalence nor inferiority. Across all eight policy-specific solved sets, the answer arm has the highest observed replay rate. Qwen4 ExpeL loses ground to raw end-to-end (Table~\ref{tab:v6_ext_mem}).

\paragraph{Cross-model note transfer.}
On common solves, matched Qwen4 notes lead shuffled Qwen4 notes directionally on both recipients (Figure~\ref{fig:fig6_ext_mem}b, Table~\ref{tab:v6_transfer}). Holding the author fixed tests task matching and leaves the effect of switching authors unresolved.

\paragraph{Rewriting and blind recovery.}
On \texttt{variant\_cohort\_227}, a greedy rewrite followed by rule-based scrubbing yields \texttt{abstract\_keep}. It operates on each solved original before variant testing. On Qwen4's solved math pairs, these notes outperform shuffle on original 5/5 before adjustment. The pooled variant 3/3 contrast shows no adjusted advantage. A blind probe still recovers some answers despite zero detector hits (Table~\ref{tab:v6_variant_leakage}, Figure~\ref{fig:fig7_variant_leakage}).

\begin{table*}[!t]
\centering
\caption{\textbf{Held-out retention (\%) under one or two probes per arm.} Probes and holdouts are disjoint within each split. Trials recur across the five or ten splits of a checkpoint. 1-G requires every keep probe to pass. Strict requires more keep than clear passes. PO uses Algorithm~\ref{alg:pca_online} (100 streams). Harm-proxy acceptance (\%) and signed selection bias (SB, pp) are shown as 1-G/Strict at $m{=}1$. Group rows weight cohort statistics by checkpoint count (Appendix~\ref{app:v4_provenance}). Q4 pair denotes the two selected Qwen4 cohorts, ExpeL and A-MEM.}
\label{tab:v7a_ebpca}\smallskip
\footnotesize
\setlength{\tabcolsep}{3.8pt}
\renewcommand{\arraystretch}{1.03}

\begin{tabular}{@{}l r rrrr rr r rrrrrr@{}}
\toprule
& & \multicolumn{7}{c}{$m{=}1$, held-out 4/4} & \multicolumn{6}{c}{$m{=}2$, held-out 3/3}\\
\cmidrule(lr){3-9}\cmidrule(l){10-15}
Cohort & $n$ & Clr & Keep & 1-G & Strict & PO$_1$ & Harm & SB & Clr & Keep & 1-G$_2$ & Strict & PO$_2$ & PO$_2^{\rm hi}$\\
\midrule
v4 Q3 gated   & 163 & 24.8 & 47.4 & 46.7 & 33.5 & 45.6 & 72.5/12.5 & $+12.3/{-}4.4$ & 29.6 & 50.9 & 49.6 & 43.1 & 50.9 & 50.8\\
v5 Phi gated   & 175 & 13.3 & 20.7 & 19.5 & 15.5 & 17.9 & 62.1/16.7 & $+9.0/{-}0.8$  & 19.1 & 27.3 & 24.3 & 22.6 & 25.7 & 25.7\\
v5 Q4 gated   & 138 & 31.4 & 44.5 & 43.9 & 36.7 & 42.8 & 78.8/9.1  & $+10.4/{-}12.9$& 36.8 & 49.8 & 47.8 & 43.8 & 49.0 & 48.4\\
v6 Phi proc. & 38 & 17.4 & 21.6 & 22.1 & 20.5 & 21.2 & 50.0/16.7 & $+9.1/{-}9.1$ & 22.9 & 26.6 & 26.8 & 27.6 & 27.8 & 27.5\\
v6 Q3 proc. & 66 & 53.3 & 60.3 & 61.2 & 56.7 & 58.9 & 70.4/11.1 & $+8.5/{-}23.4$& 57.7 & 64.1 & 65.0 & 62.9 & 64.4 & 64.5\\
v6 Q3 Reflexion   &  64 & 50.9 & 58.8 & 55.9 & 53.1 & 54.6 & 92.3/30.8 & $+11.9/{-}10.6$& 55.2 & 63.3 & 58.6 & 58.0 & 58.8 & 59.0\\
v6 Q3 ExpeL       &  62 & 56.8 & 58.4 & 57.7 & 56.5 & 56.8 & 87.5/18.8 & $+11.5/{-}26.1$& 59.8 & 61.5 & 60.8 & 59.8 & 60.0 & 59.6\\
v6 Q3 A-MEM       &  64 & 58.4 & 61.6 & 66.2 & 61.9 & 62.8 & 51.3/2.6  & $+7.1/{-}21.1$ & 62.0 & 64.5 & 69.8 & 67.0 & 67.9 & 68.7\\
v6 Q4 proc. & 102 & 54.1 & 60.0 & 60.6 & 56.1 & 58.4 & 73.7/18.4 & $+10.0/{-}21.9$& 58.8 & 63.0 & 64.0 & 60.8 & 62.1 & 62.1\\
v6 Q4 Reflexion   & 102 & 53.9 & 60.8 & 60.2 & 55.5 & 57.9 & 85.7/22.9 & $+11.7/{-}14.2$& 58.3 & 64.4 & 63.4 & 60.8 & 62.4 & 62.6\\
v6 Q4 ExpeL       & 101 & 61.6 & 57.4 & 57.2 & 62.6 & 61.0 & 89.8/5.1  & $+11.7/{-}20.1$& 64.6 & 61.7 & 61.5 & 66.1 & 65.0 & 64.2\\
v6 Q4 A-MEM       &  99 & 63.0 & 61.4 & 63.6 & 64.4 & 64.2 & 71.7/11.3 & $+10.6/{-}16.8$& 66.2 & 63.7 & 68.1 & 68.3 & 68.1 & 67.7\\
\midrule
Q4 pair & 200 & 62.3 & 59.4 & 60.4 & \textbf{63.5} & 62.6 & 80.9/\textbf{8.2} & $+11.2/{-}18.5$ & 65.4 & 62.7 & 64.8 & \textbf{67.2} & 66.5 & 66.0\\
Other 10    & 974 & 37.4 & 47.2 & 46.9 & 41.1 & 45.2 & 72.9/15.5 & $+10.3/{-}12.2$ & 42.2 & 51.5 & 50.5 & 47.6 & 50.7 & 50.6\\
\textbf{Pooled (all 12)}   & \textbf{1{,}174} & 41.6 & 49.2 & 49.2 & 44.9 & 48.2 & 74.2/\textbf{14.2} & $+10.5/{-}13.2$ & 46.1 & 53.4 & 53.0 & 50.9 & \textbf{53.4} & 53.3\\
\bottomrule
\end{tabular}%

\end{table*}

\section{Transfer Gaps and Gating Decisions}
\label{sec:v7a_synthesis}

Of the tasks Qwen4 retained under raw, ExpeL lost 20. It solved each during search and failed on subsequent repeats. On that post hoc subset, clear and keep replay each retain 55\%. The system-level loss cannot be attributed to reading the notes alone.

\paragraph{Single-trial gains.}
On 160 solved Qwen4 math pairs, rewritten and scrubbed notes show a larger mean gain on originals than variants against both controls at $k{=}1$ (Table~\ref{tab:v7a_qcb}, Figure~\ref{fig:fig8_theory_ebpca}a). These are exploratory task-level tests under the observed assignment. We have no documented advance choice of model, arm and slice. Neither contrast survives Holm adjustment over all 26 displayed $k{=}1$ tests. The clear comparison uses no donor. For shuffle we recovered four cross-domain assignments among 220 tasks. The pooled interval stays positive when we resample whole donor cycles (Table~\ref{tab:app_q4_math_design}). The two controls agree in aggregate, but the GSM and MATH-Perturb contrasts depend on the control. Qwen3 math is inconclusive. The gap could reflect query-specific hints or a procedure that applies better to the original. The present comparisons leave the mechanism and generality unresolved.

\paragraph{Stale-procedure fixation under rule invalidation.}
In a pre-registered 120-triplet stress-test with zero blind recovery, we randomized cleared, kept, and cross-family length-matched shuffled notes across paired rule-preserving and rule-inverting siblings (Appendix~\ref{app:pris}, Tables~\ref{tab:pris_primary}--\ref{tab:pris_rates}). On \textsc{Phi-4-mini}, kept notes raise exact stale-rule hits over clear and induce a rule-validity interaction after four-test Holm correction; the shuffle contrast and stronger-model pooled contrasts do not clear Holm as baseline accuracy nears ceiling. Verbatim override traces appear off ceiling (Table~\ref{tab:pris_traces}), while placebo hits on rule-preserving siblings stay lowest under kept notes on all three models.

\paragraph{When to clear memory.}
In this audit we choose between a frozen list and clear. This differs from approving a new recipe during search. At $m{=}1$, Ben labels folds where only keep passes every held-out trial. Harm labels the reverse. These outcome proxies cannot identify the sign of $p_1-p_0$. Strict lowers signed selection bias in every cohort, with larger absolute bias on Qwen3 procedural notes. It raises the fold-pooled Ben/Harm acceptance ratio while rejecting most Ben folds. The change in the acceptance-rate difference remains uncertain (Appendix~\ref{app:v4_provenance}).

At $m{=}2$, the online rule shows no reliable pooled gain over keep, though it improves on clear (Tables~\ref{tab:v7a_ebpca} and~\ref{tab:app_pca_effects}, Figure~\ref{fig:fig8_theory_ebpca}b). We treat Qwen4 ExpeL and A-MEM as a post hoc group. Only these cohorts have lower keep than clear retention on the same archived 3/3 trials. Strict and PO$_2$ both improve on keep in this group, yet both task-cluster intervals against clear include zero. At $m{=}1$, the selected group's intervals also include zero against keep. These intervals condition on the chosen groups and cannot predict which future tasks will benefit.

\paragraph{What the probes cost.}
Two probes on each arm add $+16.0\%$--$+45.9\%$ calls across the eight memory arms. For Qwen4 ExpeL the projected gain over keeping the same replay notes is about 2.8~pp across the roster, at the cost of 3.37 extra calls per task. The original policy run uses different repeats and is unsuitable as the gating baseline (Table~\ref{tab:app_ext_mem_spec}).

\section{Limitations and Conclusion}
\label{sec:conclusion}

At fixed checkpoints, task-specific notes beat shuffle on both Qwen models (Phi is inconclusive). Cached programs lead on Code (directionally on Qwen4) but never exceed keep across the six calibrated math variant cells. On \texttt{shared120}, no adaptation shows an adjusted gain over shuffle, and Qwen4 ExpeL lowers end-to-end retention. On pooled Qwen4 math pairs, $k{=}1$ comparisons favor originals over variants after rewriting and scrubbing. A pre-registered synthetic stress-test isolates stale-rule overrides on \textsc{Phi-4-mini} over clear, attenuating toward ceiling on stronger models (Appendix~\ref{app:pris}). Paired probes diagnose risk, but online gating adds calls without a reliable pooled gain over keep.

Both variant transfer and validation gating remain inconclusive on small slices; we did not test equivalence. Scope spans open-weight models up to 35B on Python, math, and logic at solver $T{=}0.7$ (aux temperatures in Appendices~\ref{app:design_details} and~\ref{app:v6_details}), with some Qwen4 Code truncations. Family overlap touches Phi-4-mini math, the historical runner lacked OS-level isolation, rescoring cannot rebuild alternate searches, historical caches lack per-result model/tokenizer digests, and Code answer notes were reconstructed from stored responses (Appendix~\ref{app:v4_provenance}). ExpeL and A-MEM freeze offline banks; warm-up calls are excluded from \texttt{shared120} totals; math and logic donors share \texttt{variant\_cohort\_227}. Task clusters omit some order dependence, blind recovery uses one greedy probe, \textsc{PCA-Online} uses archived folds, and PRIS-v3 uses synthetic triplets with partial \textsc{Phi-4-mini} admission and a Holm-adjusted shuffle contrast above 0.05.

Before deploying memory, compare keeping, clearing, and swapping notes at the same checkpoint and account for warm-up and probe costs. Future work could test within-domain shuffles, symbolic cues, and live gating.

\clearpage
\section*{AI Disclosure Statement}
Generative AI coding and writing assistants were used during project development to help draft and debug evaluation harnesses, sandboxed rescoring scripts, and statistical verification utilities, to assist with literature discovery, and to edit manuscript prose for clarity. The numerical supplement includes automated checks of archived observations, derived statistics and manuscript tables. Separately, the open-weight language models evaluated in this benchmark (\textsc{Phi-4-mini}, \textsc{Qwen3-VL-8B}, \textsc{Qwen4-35B-A3B}, and the shared-panel baselines) serve as the experimental subjects of this study and are fully specified in Section~\ref{sec:design} and Appendices~\ref{app:shared} and~\ref{app:v4_provenance}.

\section*{Impact Statement}
This paper introduces an evaluation protocol and zero-training counterfactual gating analysis intended to improve the scientific rigor and safety of memory-augmented language model agents. By exposing answer-caching artifacts, incomplete test-suite inflation, and harmful-memory admission under single-trial validation gating, RTS-Bench helps practitioners avoid deploying brittle or misleadingly reliable external-memory systems. All full-suite rescoring, fresh replay, shared-panel, and external-memory code evaluations run inside unprivileged Linux kernel isolation without personal data or external network access, whereas the earlier historical sampled runner lacked OS-level isolation and is disabled by default in our updated release (Appendix~\ref{app:design_details}).

% BEGIN main.bbl

% END main.bbl

\newpage
\appendix
\onecolumn
\section{Search Baseline and Paired Tests}
\label{app:proofs}
{\fontsize{8}{9.3}\selectfont\setlength{\parskip}{2pt}\setlength{\abovedisplayskip}{2.5pt}\setlength{\belowdisplayskip}{2pt}

\noindent\textbf{Retry bound.}
Write $q=1-(1-p)^R$. The chance of entering Phase~2 is $q$ under \texttt{raw} and $s$ under \texttt{retry}. In either case, conditional on reaching it and on any prior successful trajectory, the probability of passing all repeats is $p^K$. The expected joint indicators are $qp^K$ and $sp^K$. Subtract and use $s\le 1$. This argument never evaluates repeats for a task that failed search. For $0<p<1$ the log derivative of $(1-p)^Rp^K$ is $K/p-R/(1-p)$, strictly decreasing through zero at $K/(R+K)$. The boundary values vanish, giving the stated maximum.

\noindent\textbf{Task difficulty.}
The baseline difference is $q-qp^K=q(1-p^K)$. The first factor vanishes as $p\to0$ and the second as $p\to1$. For example, at fixed $p{=}0.5$, $R{=}10$, and $K{=}5$, solving within ten attempts occurs with probability $1-0.5^{10}{=}99.90\%$, whereas the \emph{joint} event of solving and passing five fresh repeats occurs only $q\,p^5{=}3.12\%$ of the time (conditional repeat rate given solved is $p^5{=}3.125\%$). This fixed-$p$ example separates joint from conditional rates, though it does not illustrate cross-policy task-selection shifts. A lift in repeat probability alone, with search fixed, changes joint success by $q[(p+\delta)^K-p^K]$. For $R=10$, $K=5$ and $\delta=0.05$, this is about 1.91 pp at $p=0.5$ and 18.33 pp at $p=0.9$. The screen is an empirical design choice.

\noindent\textbf{Power calculation.}
Under the paired null, each discordance favors either arm with equal probability. The one-sided exact tail for $w$ wins is $T_m(w)=2^{-m}\sum_{j=w}^m\binom{m}{j}$. For power assume independent, identically distributed pairs with discordance $d$ and net gain $\Delta$. The probabilities of a win and a loss are $(d+\Delta)/2$ and $(d-\Delta)/2$. Thus $M\sim\mathrm{Binomial}(N,d)$ and $W\mid M=m\sim\mathrm{Binomial}(m,(d+\Delta)/(2d))$. Summing $\Pr(M=m)\Pr(T_m(W)\le\alpha\mid M=m)$ over $m=1,\ldots,N$ at $d=0.25$ gives one-sided power. For a two-sided test sum both tails using $\alpha/2$ per tail (Appendix~\ref{app:precision}).

\noindent\textbf{Proof of Proposition~\ref{prop:qcb} (Matched-exponent $\Delta_{\mathrm{QCB}}^{(k)}$ test).}
For $k{=}1$, $O_\mu^{(1)} = C_{x,\mu}/5$ and $V_\mu^{(1)} = C'_{x',\mu}/3$ are unbiased estimators of the per-trial success probabilities $p_{x,\mu}$ and $p_{x',\mu}$. Hence $\Delta_{\mathrm{QCB}}^{(1)}(\mu; b) = \mathbb{E}[p_{x,\mu} - p_{x,b}] - \mathbb{E}[p_{x',\mu} - p_{x',b}]$, which vanishes identically under uniform per-trial additive transfer $\mathbb{E}[p_{x,\mu} - p_{x,b}] = \mathbb{E}[p_{x',\mu} - p_{x',b}]$ regardless of baseline difficulties $p_{x,b} \neq p_{x',b}$. For example, under mismatched all-success exponents ($K_O{=}5$ vs.\ $K_V{=}3$), $p_O{=}0.80, p_V{=}0.50$, and uniform shift $\delta{=}+0.10$ yield $(0.9^5 - 0.8^5) - (0.6^3 - 0.5^3) = 0.26281 - 0.09100 = +0.17181$ ($+17.18$~pp) from the joint effects of baseline and exponent. With the same baselines and increment but three trials on both sides, $(0.9^3-0.8^3)-(0.6^3-0.5^3)=0.126$, a $12.6$~pp gap from baseline differences alone. Even at $k{=}1$, $\Delta_{\mathrm{QCB}}^{(1)}(\mu;b) > 0$ with low blind note-only recovery only shows that $\mathbb{E}[p_{x,\mu}-p_{x,b}] > \mathbb{E}[p_{x',\mu}-p_{x',b}]$; this is consistent with query-conditional structural binding, differential procedural applicability, or donor interference when $b{=}\texttt{shuffle}$, so the population contrast does not identify a unique mechanism. Because the mean-zero null $\mathbb{E}[D_i]{=}0$ for $D_i = (O_{i,\mu}^{(1)}-O_{i,b}^{(1)}) - (V_{i,\mu}^{(1)}-V_{i,b}^{(1)})$ does \emph{not} imply distributional sign symmetry ($D_i \stackrel{d}{=} -D_i$), we test it with two-sided paired $t$-tests (cross-checked via 10,000-draw studentized paired bootstrap $p$-values, under task-level sampling, without assuming sign symmetry). For $k{=}3$, $\Delta_{\mathrm{QCB}}^{(3)}$ measures a nonlinear 3-trial stability contrast sensitive to baseline difficulty and is reported strictly as an exploratory secondary check, not an independent test of the additive per-trial null.

\noindent\textbf{Proof of Theorem~\ref{thm:pca} (Harmful-memory paradox, signed selection shift, and non-identifiability).}
(1) Conditioned on $(p_0, p_1)$ with empty fallback $\emptyset$ (or prior failure list $L$ under \texttt{gated\_mem} when $L{\ne}\emptyset$ and $p_0$ denotes $L$), \texttt{1-Gate} accepts $\mu$ with probability $p_1$ and retains the fallback with probability $1-p_1$, giving expected $K$-trial retention $p_1^{K+1} + (1-p_1)p_0^K = p_0^K - p_1(p_0^K - p_1^K)$ and strictly positive loss $p_1(p_0^K - p_1^K) > 0$ whenever $0 < p_1 < p_0$. At $p_0{=}0.95, p_1{=}0.80, K{=}5$, $0.80(0.95^5 - 0.80^5) = 0.80 \times 0.4461 = 0.3569$ ($35.7$~pp).
(2) Using conditional independence of $Y_1$ from $p_0$ given $(p_0, p_1)$ and $\mathbb{E}[p_1]{>}0$, $\mathbb{E}[p_0 \mid Y_1{=}1] - \mathbb{E}[p_0] = \mathbb{E}[p_0 p_1]/\mathbb{E}[p_1] - \mathbb{E}[p_0] = \mathrm{Cov}(p_0, p_1)/\mathbb{E}[p_1]$, which equals $\mathrm{Var}(p_0)/\mathbb{E}[p_0] > 0$ when $p_1 \equiv p_0$ and $p_0$ is non-degenerate.
(3) Under conditionally independent probes, $\Pr(Y_1{=}1 \land Y_0{=}0 \mid p_0,p_1) = p_1(1-p_0)$. Define the probability law $\mathrm{d}Q = (p_1/\mathbb{E}[p_1])\,\mathrm{d}P$, so $\mathbb{E}_Q[p_0] = \mathbb{E}[p_0 \mid Y_1{=}1]$. Then
\begin{align*}
 \mathbb{E}[p_0 \mid Y_1{=}1, Y_0{=}0]
 &= \frac{\mathbb{E}[p_0 p_1 (1-p_0)]}{\mathbb{E}[p_1 (1-p_0)]}
  = \frac{\mathbb{E}_Q[p_0] - \mathbb{E}_Q[p_0^2]}{\mathbb{E}_Q[1-p_0]} \\
 &= \mathbb{E}_Q[p_0] - \frac{\mathbb{E}_Q[p_0^2] - \mathbb{E}_Q[p_0]^2}{\mathbb{E}_Q[1-p_0]}
  = \mathbb{E}[p_0 \mid Y_1{=}1] - \frac{\mathrm{Var}_Q(p_0)}{\mathbb{E}_Q[1-p_0]}
  < \mathbb{E}[p_0 \mid Y_1{=}1]
\end{align*}
whenever $\mathbb{E}_Q[1-p_0] > 0$ and $\mathrm{Var}_Q(p_0) > 0$. Under $p_1 \equiv p_0$ with $\mathbb{E}[p_0(1-p_0)]{>}0$, acceptance weights by $p_0(1-p_0)$, so $\mathbb{E}[p_0 \mid Y_1{=}1,Y_0{=}0] - \mathbb{E}[p_0] = \mathrm{Cov}(p_0, p_0(1-p_0))/\mathbb{E}[p_0(1-p_0)]$, which is negative iff $\mathrm{Cov}(p_0, p_0(1-p_0)) < 0$ (e.g., it is positive if $p_0$ concentrates on $(0, 0.5)$).
(4) Posterior expected retention gain given $C_1{=}C_0{=}c$ has the exact sign of $\Psi_{m,c,K} = \mathbb{E}[w(p_1)w(p_0)(p_1^K - p_0^K)]$ where $w(p) = p^c(1-p)^{m-c}$. For any fixed $m \ge 1$ and $K > m$, let $P_{m+K}(2p-1)$ be the shifted Legendre polynomial of degree $m+K$, orthogonal to all polynomials of degree $\le m$ on $[0,1]$ and bounded by $|P_{m+K}| \le 1$. Consider densities $f_\varepsilon(p_1, p_0) = 1 + \varepsilon[P_{m+K}(2p_1-1) - P_{m+K}(2p_0-1)]$ on $[0,1]^2$ for $0 < |\varepsilon| < 1/2$. Because every probe probability $\binom{m}{a}\binom{m}{b} p_1^a(1-p_1)^{m-a} p_0^b(1-p_0)^{m-b}$ has individual degree $m < m+K$ in each variable, all $f_\varepsilon$ produce the \emph{exact same} joint distribution of $(C_1, C_0)$. Yet integrating against $w(p_1)w(p_0)(p_1^K - p_0^K)$ annihilates the $\deg m$ factors and leaves
\[\Psi_{m,c,K}(f_\varepsilon) = 2\varepsilon \Bigl(\int_0^1 w(p)\,dp\Bigr)\Bigl(\int_0^1 P_{m+K}(2p-1)\,p^{c+K}(1-p)^{m-c}\,dp\Bigr),\]
which is strictly nonzero because $p^{c+K}(1-p)^{m-c}$ has exact degree $m+K$ with nonzero leading coefficient $(-1)^{m-c}$. Flipping $\mathrm{sgn}(\varepsilon)$ flips $\mathrm{sgn}(\Psi_{m,c,K})$ without altering $(C_1, C_0)$, proving non-identifiability. Explicitly, $0.9\,\delta_{(0.2,0.1)} + 0.1\,\delta_{(0.8,0.9)}$ gives $\mathbb{E}[\mathbb{I}(C_1>C_0)-\mathbb{I}(C_0>C_1)] = 0.9(0.1) + 0.1(-0.1) = +0.08 > 0$, yet $\Psi_{1,1,5} = 0.9(0.02)(0.2^5-0.1^5) + 0.1(0.72)(0.8^5-0.9^5) = +0.00000558 - 0.01892232 = -0.01891674 < 0$ (normalized conditional expectation $-0.2102$), and $\Psi_{2,2,5} = -0.01362396$ ($-0.2610$). Under uniform-sign shifts ($p_1 \ge p_0$ a.s.\ or $p_1 \le p_0$ a.s.), fix $(p_1,p_0)$ with $0 \le p_0 < p_1 \le 1$ and couple independent $C_1 \sim \mathrm{Bin}(m,p_1)$ with an auxiliary $\tilde{C}_1 \sim \mathrm{Bin}(m,p_0)$ (independent of $C_0$) via $m$ i.i.d.\ $U_j \sim \mathrm{Uniform}(0,1)$: $\tilde{C}_1 = \sum_{j=1}^m \mathbb{I}[U_j \le p_0] \le \sum_{j=1}^m \mathbb{I}[U_j \le p_1] = C_1$. Because $\{C_1>C_0\} \supseteq \{\tilde{C}_1>C_0\} \cup \{\tilde{C}_1=C_0<C_1\}$ (disjoint), $\{C_0>C_1\} \subseteq \{C_0>\tilde{C}_1\}$, and $(\tilde{C}_1,C_0)$ are i.i.d., we get $\Pr(C_1>C_0)-\Pr(C_0>C_1) \ge \Pr(C_0{=}0)\Pr(\tilde{C}_1{=}0,C_1{\ge}1) = (1-p_0)^m[(1-p_0)^m-(1-p_1)^m] > 0$ (symmetrically for $p_1<p_0$). Since $w(p_1)w(p_0)\ge 0$ and $\mathrm{sgn}(p_1^K-p_0^K)=\mathrm{sgn}(p_1-p_0)$, weak sign preservation $\Psi_{m,c,K}(\Pr(C_1>C_0)-\Pr(C_0>C_1))\ge 0$ holds, with strict sign equality iff $\Pr(p_1{\ne}p_0){=}0$ or $\Pr(p_1{\ne}p_0 \land w(p_1)w(p_0){>}0){>}0$ (for $0{<}c{<}m$, positive mass on $\{p_1{\ne}p_0\}\cap(0,1)^2$). Boundary mixtures break strict equality: for $m{=}2, c{=}1$, $\frac{1}{2}\delta_{(1,0)}+\frac{1}{2}\delta_{(0.5,0.5)}$ has $p_1\ge p_0$ a.s., discordance $+0.5>0$, and $\Pr(C_1{=}C_0{=}1)=\binom{2}{1}^2\mathbb{E}[w(p_1)w(p_0)]=4\cdot\frac{1}{32}=\frac{1}{8}>0$, yet $\Psi_{2,1,5}=0$. For $m{=}2$, expanding $\Pr(C_1{=}2,C_0{=}1) - \Pr(C_1{=}1,C_0{=}2) = 2\mathbb{E}[p_1^2 p_0(1-p_0) - p_1(1-p_1)p_0^2] = 2\mathbb{E}[p_1 p_0(p_1 - p_0)] \triangleq \Delta_2^{\rm hi}$ yields $2[0.9(0.02)(0.1) + 0.1(0.72)(-0.1)] = -0.0108 < 0$ on the counterexample. Finally, spending $2m$ gate probes breaks even against allocating those $2m$ calls to extra stateless search only when expected retention lift exceeds $[(1-p_0)^R - (1-p_0)^{R+2m}] p_0^K$.

}

\clearpage

\section{Extended Main Results, Historical Replays, and External-Memory Details}
\label{app:full_main_results}
For complete reproducibility, this appendix preserves the full comparison matrix, calibrated three-model tables, six-model shared panel, historical replays, cost/hygiene audits, full-suite Code rescoring tables, cross-model transfer matrix, and five-arm rewritten and scrubbed variant/leakage tables summarized in Sections~\ref{sec:related}--\ref{sec:ext_mem_v6}.

\subsection{Benchmark Comparison Matrix}

\begin{table}[htbp]
\centering
\caption{\textbf{RTS-Bench swaps external memory at identical first-success checkpoints, separating it from streaming memory benchmarks and failed-trace replay debuggers.} Columns contrast state timing, whether interventions share a frozen checkpoint, and the denominator and outcome scored.}
\label{tab:benchmark_comparison}\smallskip
\footnotesize
\setlength{\tabcolsep}{5pt}
\renewcommand{\arraystretch}{1.14}
\resizebox{\textwidth}{!}{%
\begin{tabular}{@{}p{0.22\linewidth}p{0.27\linewidth}p{0.19\linewidth}p{0.29\linewidth}@{}}
\toprule
\textbf{Benchmark / Method} & \textbf{State saved \& timing} & \textbf{Same-checkpoint swap} & \textbf{Denominator \& scored outcome} \\
\midrule
$\tau$-bench\newline\citep{yao2025taubench}
 & \raggedright No cross-trial state freeze; independent service-task repeats.
 & \raggedright No (full trials).
 & \raggedright Task roster; database match across all $k$ trials ($\mathrm{pass}^k$). \tabularnewline
\addlinespace[3pt]
RefineBench\newline\citep{lee2026refinebench}
 & \raggedright Running response within one episode with or without feedback.
 & \raggedright No (serial edits).
 & \raggedright Evaluated prompts; checklist satisfaction over revisions. \tabularnewline
\addlinespace[3pt]
MemoryAgentBench\newline\citep{hu2026memoryagentbench}
 & \raggedright Incremental facts added over sequential dialogue turns.
 & \raggedright No (full streams).
 & \raggedright Query subsets; retrieval, test-time learning, and forgetting. \tabularnewline
\addlinespace[3pt]
Evo-Memory\newline\citep{wei2025evomemory}
 & \raggedright Memory bank $M_t \!\to\! M_{t+1}$ refined after each streamed task.
 & \raggedright No (full streams).
 & \raggedright Ten task streams; streaming accuracy, progress, and step efficiency. \tabularnewline
\addlinespace[3pt]
EvoMemBench\newline\citep{wang2026evomembench}
 & \raggedright In-episode and cross-episode memory across knowledge and execution tracks.
 & \raggedright No (end-to-end).
 & \raggedright Per-axis subsets; task accuracy comparing memory systems and long context. \tabularnewline
\addlinespace[3pt]
EvoHarnessBench\newline\citep{ke2026evoharnessbench}
 & \raggedright Tools, skills, and agents expand across staged deployment streams.
 & \raggedright No (staged runs).
 & \raggedright Stage task pools; retention on prior tasks and new-stage adaptation. \tabularnewline
\addlinespace[3pt]
\raggedright CAR / AgenTracer\newline\citep{shah2026car,zhang2025agentracer}
 & \raggedright Intermediate step inside a \emph{failed} trace, keeping prior history.
 & \raggedright Yes (step action or fault).
 & \raggedright Failed traces; outcome shift / Shapley credit or attribution accuracy. \tabularnewline
\addlinespace[3pt]
MATH-Perturb\newline\citep{huang2025mathperturb}
 & \raggedright None; simple or structural edits applied to each problem.
 & \raggedright No (static pairs).
 & \raggedright Perturbed problem sets; direct accuracy per perturbation type. \tabularnewline
\midrule
\textbf{RTS-Bench} (ours)
 & \raggedright External notes $\mu^\star$ frozen at first verified success ($R_{\max}{=}10$); history cleared.
 & \raggedright Yes (4 memory arms per checkpoint).
 & \raggedright Dual: full roster (unsolved $=0$) and solved checkpoints ($5/5$ orig., $3/3$ var.). \tabularnewline
\bottomrule
\end{tabular}%
}
\end{table}

\subsection{Extended Design, Harnesses, and Candidate-Pair Details}
\label{app:design_details}

\paragraph{Task Domains and Calibration.}
For each of the three original models and each domain, we ran five stateless probes per candidate (temperature $0.7$, at most 2,048 tokens) and kept candidates with mixed outcomes in low (1 pass), middle (2 or 3 passes), and high (4 passes) bins, excluding 0 and 5. Main rosters cap each bin at 30 tasks without reallocating shortages, prioritizing math problems that have a paired hard variant (Appendix~\ref{app:protocol} details ordering and randomization).
\begin{itemize}
    \item \textbf{Competition math.} Five hundred candidates span AIME (1983--2025), MATH-Hard \citep{hendrycks2021math}, and MATH-Perturb Simple problems paired with Hard variants \citep{huang2025mathperturb}. Normalized roster prompts have no verbatim match with our sealed 384-problem holdout; a later similarity audit flags related families for sensitivity checks (Appendix~\ref{app:protocol}).
    \item \textbf{Competitive programming.} We probed 328 Python problems from \textsc{LiveCodeBench} (\texttt{release\_v5}+) \citep{jain2025livecodebench}; multilingual extensions appear in \citet{ivanova2026multilcb}. After dropping test cases whose input or output exceeded 100,000 characters, we sorted the remaining private tests by input length and hash and sampled up to 15 evenly spaced cases per task (246 of 328 candidates reached the cap; per-model counts appear in Appendix~\ref{app:protocol}). Each program passed a static syntax check and ran in a temporary directory with an empty \texttt{PATH} under \texttt{python -I}, a 3.5-second wall-clock timeout, CPU limits of 2~s (soft) and 3~s (hard), 512~MiB address space, and 1~MiB file size. The original runner lacked OS-level isolation; our later release disables execution by default and blocks \texttt{io.FileIO}. Section~\ref{sec:v4_code} rescores saved programs in an unprivileged Linux sandbox with early stopping across the full archived suites.
    \item \textbf{Logic puzzles.} We probed 450 \textsc{ZebraLogic} grid puzzles \citep{lin2025zebralogic} sized $2\times3$ to $6\times6$, drawing same-size variants from a disjoint pool (multiple originals may share one variant), plus a supplementary slice of 120 puzzles with 6--8 cells.
\end{itemize}

\paragraph{Amended variant definitions.}
After auditing the problem sources, we split the original pooled variant endpoint into three distinct categories (Appendix~\ref{app:protocol}):
\begin{itemize}
    \item \textbf{Structural math ($\CShard$).} \textsc{MATH-P-Hard} modifies problem structure \citep{huang2025mathperturb}, testing transfer to harder structural perturbations.
    \item \textbf{Novel logic ($\CSnov$).} Same-size puzzles differ in clue graphs, testing transfer to a new instance of identical grid dimensions.
    \item \textbf{Candidate pairs ($\texttt{math\_iso}$, $\CSiso$).} Our 137 candidate pairs combine 50 \textsc{GSM-Symbolic p2} templates \citep{mirzadeh2025gsmsymbolic}, 14 pairs labeled as constant changes in \textsc{Putnam-AXIOM} \citep{gulati2025putnamaxiom}, and 73 Level-5 original--Simple pairs from \textsc{MATH-Perturb} training (\texttt{SequenceMatcher} ratio $\ge 0.85$, margin $\ge 0.12$). No normalized prompt matches the sealed holdout and neither Qwen roster shares a MATH-Perturb ID with this pool, whereas Phi-4-mini's main math roster shares 23 families with the pool and 17 with its evaluated subset (Appendix~\ref{app:math_iso_audit}).
\end{itemize}

\paragraph{Candidate-pair quality audit.}
Manual inspection flagged two defective \textsc{Putnam-AXIOM} items: \nolinkurl{putnam-1966-B1-const} specifies an erroneous reference bound (a valid inscribed square strictly exceeds the bound of 184; see Appendix~\ref{app:math_iso_audit}), and \nolinkurl{putnam-1992-A2-const} has an ambiguous exponent. Table~\ref{tab:math_iso} and Appendix~\ref{app:math_iso_audit} report both full and excluded subsets.

\paragraph{Harnesses and external state update.}
Each search round makes one solver call (temperature $0.7$, up to 2,048 tokens). Stateless \texttt{raw} clears history every round. In Phase~1, \texttt{retry} and the three memory policies pass summaries of failed attempts plus verifier feedback; only the memory policies maintain a per-problem note list distilled by the solver itself (temperature $0.3$, up to 256 tokens) without seeing the reference answer. The distiller reads the first 500 characters of the problem plus the last 1,000 characters of a failed attempt and its error reason, or the last 1,200 characters of a successful response.

\begin{center}
\begin{minipage}{.965\linewidth}
\hrule\smallskip
\small
\textbf{State update for the three distilled-memory policies}\\[2pt]
Start with an empty list $L$ and empty history. For each proposed solution $y$ to $x$, evaluate $V_x(y)$.\\
\hspace*{1em}\textbf{If $V_x(y)=0$}, append the summary and feedback to history, set $L\gets\mathrm{merge}(L,\mathrm{pitfall}(y))$ and retry within budget.\\
\hspace*{1em}\textbf{At first success}, keep $L$ for \texttt{fail\_mem}. For the other two policies, propose a recipe $u$.\\
\hspace*{2em}If $u$ is empty, keep $L$ and skip validation. Otherwise set $L'\gets\mathrm{merge}(L,u)$.\\
\hspace*{3em}For \texttt{proc\_mem}, set $L\gets L'$. For \texttt{gated\_mem}, set $L\gets L'$ only if a fresh trial with $L'$ passes. On failure keep $L$.\\
\hspace*{1em}Freeze $\mu^\star=L$ and stop search. Each repeat or variant reads $\mu^\star$ with empty history.\\
After ten failures, score zero and skip both sets of cold starts.
\smallskip\hrule
\end{minipage}
\end{center}

\noindent Before merging, we redact explicit answer lines, JSON grid objects, fenced code, and parsed math answers of at least two characters (audit limits in Appendix~\ref{app:hygiene}). We normalize whitespace, cap each entry at 360 characters, skip duplicates, append new entries, and evict oldest entries until the entire list fits within 600 characters including bullets and newlines. Nonempty lists carry a fixed heading before any history and problem text; empty lists omit the heading. Validation gating tests the candidate list in one fresh empty-history call \citep{cai2026theory} outside the five scored repeats, so a rejected recipe leaves earlier failure notes intact. A diagnostic raw-transcript arm instead retains truncated failure traces under a 4,500-character budget.

\paragraph{Controls and hypothesis families.}
We fork every solved \texttt{proc\_mem} or \texttt{gated\_mem} checkpoint into four branches: keep, clear, shuffle, and a domain-formatted answer branch (Section~\ref{sec:forks}). Separate standalone \texttt{answer\_cache} runs execute their own search (Section~\ref{sec:math_iso}). The original protocol tests \texttt{fail\_mem}, \texttt{proc\_mem}, and \texttt{gated\_mem} against \texttt{raw} ($H_1$--$H_3$) and \texttt{gated\_mem} against \texttt{proc\_mem} ($H_4$) using one-sided exact McNemar tests with within-model Holm correction across these four pooled contrasts. We test \texttt{retry} versus \texttt{raw} ($H_5$) with a separate two-sided test. Domain, subset, fork, and shared-panel comparisons are exploratory.

\subsubsection{Full Calibrated Policy Grid and Six-Model Shared Panel}
\label{app:full_grid}

\subsubsection{Within-Model Comparisons on Calibrated Tasks}
\label{sec:within_model}
Each model faces the same task IDs across its five harnesses, so Table~\ref{tab:main_pooled} supports within-model comparisons only. Section~\ref{sec:model_comparison} uses a separate common task panel to compare models directly.

\begin{table}[htbp]
\centering
\caption{\textbf{Only Qwen3-VL-8B exhibits Holm-significant pooled gains from procedural and gated memory under historical scoring.} $\CSex$ uses all $n$ tasks; $\Pcond$ and median RTS condition on solved tasks. Time sums call and verification durations per task, including auxiliary calls. Final columns compare each policy against \texttt{raw} using the one-sided Holm family ($H_1$--$H_4$); \texttt{retry} uses a separate two-sided test. Table~\ref{tab:pooled_pairs} reports paired counts.}
\label{tab:main_pooled}
\small
\setlength{\tabcolsep}{3pt}
\resizebox{\textwidth}{!}{%
\begin{tabular}{llrrrrrrrr}
\toprule
Model & Policy & $n$ & Solved $\uparrow$ & $\CSex$ $\uparrow$ & $\Pcond$ $\uparrow$ & Med.\ RTS $\downarrow$ & Tok/task $\downarrow$ & \shortstack{Mean summed\\time/task (s) $\downarrow$} & $\Delta$CS ($p$) \\
\midrule
\multirow{5}{*}{\textsc{Phi-4-mini} (3.8B)}
 & \texttt{raw}        & 166 & 81.3\% &  7.2\% &  8.9\% & 1.0 &  5.7k & 21.5 & --- \\
 & \texttt{retry}      & 166 & 73.5\% &  6.6\% &  9.0\% & 1.0 &  6.7k & 21.5 & $-0.6$\,pp ($p_2{=}1.000$) \\
 & \texttt{fail\_mem}  & 166 & 71.7\% &  9.6\% & 13.4\% & 1.0 &  9.7k & 24.6 & $+2.4$\,pp ($0.541$) \\
 & \texttt{proc\_mem}  & 166 & 72.9\% & 10.8\% & 14.9\% & 1.0 & 10.2k & 15.2 & $+3.6$\,pp ($0.395$) \\
 & \texttt{gated\_mem} & 166 & 75.3\% & 12.0\% & 16.0\% & 2.0 & 10.4k & 17.6 & $+4.8$\,pp ($0.370$) \\
\midrule
\multirow{5}{*}{\textsc{Qwen3-VL-8B} (8B)}
 & \texttt{raw}        & 162 & 88.9\% & 18.5\% & 20.8\% & 1.0 & 13.7k & 216.1 & --- \\
 & \texttt{retry}      & 162 & 88.9\% & 19.1\% & 21.5\% & 1.0 & 13.9k & 212.4 & $+0.6$\,pp ($p_2{=}1.000$) \\
 & \texttt{fail\_mem}  & 162 & 84.6\% & 19.8\% & 23.4\% & 1.0 & 15.8k & 213.4 & $+1.2$\,pp ($0.441$) \\
 & \texttt{proc\_mem}  & 162 & 88.3\% & \textbf{37.0\%} & 42.0\% & 1.0 & 15.4k & 181.4 & \textbf{+18.5\,pp ($7.8{\times}10^{-5}$)} \\
 & \texttt{gated\_mem} & 162 & 90.1\% & \textbf{40.7\%} & 45.2\% & 1.0 & 16.7k & 209.5 & \textbf{+22.2\,pp ($1.4{\times}10^{-5}$)} \\
\midrule
\multirow{5}{*}{\textsc{Qwen4-35B-A3B} (MoE)}
 & \texttt{raw}        & 229 & 93.0\% & 21.4\% & 23.0\% & 1.0 & 17.1k & 380.7 & --- \\
 & \texttt{retry}      & 229 & 93.4\% & 21.8\% & 23.4\% & 1.0 & 18.0k & 410.4 & $+0.4$\,pp ($p_2{=}1.000$) \\
 & \texttt{fail\_mem}  & 229 & 94.8\% & 23.1\% & 24.4\% & 1.0 & 18.6k & 444.0 & $+1.7$\,pp ($0.672$) \\
 & \texttt{proc\_mem}  & 229 & 96.5\% & 27.1\% & 28.1\% & 1.0 & 19.7k & 407.9 & $+5.7$\,pp ($0.167$) \\
 & \texttt{gated\_mem} & 229 & 90.8\% & 28.4\% & 31.2\% & 1.0 & 21.4k & 428.5 & $+7.0$\,pp ($0.088^\dagger$) \\
\bottomrule
\end{tabular}%
}
\vspace{2pt}
{\footnotesize $^\dagger$On Qwen4 Math and Code alone ($n=149$), retention is 19.5\% for \texttt{raw}, 30.2\% for \texttt{proc\_mem} and 33.6\% for \texttt{gated\_mem} (exploratory Holm $p=0.0208$ and $0.0015$ against raw, Appendix~\ref{app:paired_counts}). The pooled $H_4$ tests comparing gated with procedural memory give Holm $p=0.441$--$0.672$ across the three models.}
\end{table}

\begin{figure}[htbp]
    \centering
    \includegraphics[width=\textwidth]{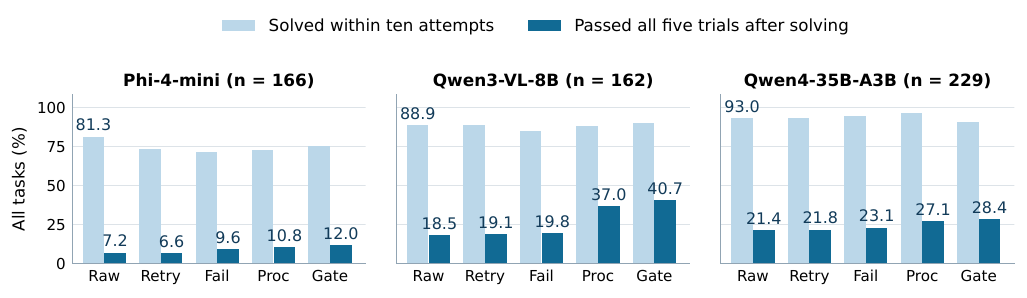}
    \caption{\textbf{First success far exceeds five-repeat retention across all three models and five policies.} Both bars use all calibrated tasks as the denominator; labels show the stateless solve rate and each policy's exact retention rate. Fail, Proc, and Gate denote failure-only, procedural, and gated memory. Table~\ref{tab:main_pooled} lists rates among solved tasks.}
    \label{fig:fig1}
\end{figure}

\paragraph{First success versus five-repeat retention.}
Across all three calibrated rosters, stateless exact retention remains far below first-success solving (Table~\ref{tab:main_pooled}, Figure~\ref{fig:fig1}). On Qwen3-VL-8B, 70.1\% of solved tasks under \texttt{raw} produced mixed pass/fail outcomes across the five cold-start repeats. Because task selection and repeat variance both shape these gaps (Appendix~\ref{app:precision}), the solve-minus-retain difference alone cannot identify learning or forgetting.
\par\smallskip\noindent\textbf{How search weights tasks.} Because a search stops at first success, harder tasks generate more search attempts and fewer repeat trials. Under stateless Qwen3-VL-8B evaluation, 29.4\% of search attempts passed versus 58.3\% of repeats on solved tasks; moreover, 27.6\% of first-attempt successes later passed all five repeats compared with 10.5\% of tasks solved on rounds 2--10. Even without state changes, the two metrics weight task difficulty differently.\par
Adding feedback without persistent notes (\texttt{retry}) shifted retention by at most one task per model relative to \texttt{raw}, yielding $p_2=1.000$ on every $H_5$ test. Although a one-task difference exceeds the asymptotic expectation bound in Eq.~(\ref{eq:retry_ceiling}), the paired 95\% confidence intervals ($[-5.42,4.22]$, $[-6.79,7.41]$, and $[-5.24,6.11]$~pp for Phi, Qwen3, and Qwen4) are too wide to resolve effects of that size.

\paragraph{Memory policies and sensitivity to Code scoring.}
Failure-only notes produced small, non-significant shifts across all three models (all Holm $p\ge 0.44$), consistent with the fact that first-round successes record no failure notes. Under the original test family, only Qwen3-VL-8B achieved Holm-significant pooled gains for procedural and gated memory over \texttt{raw}, with 95\% confidence intervals of $[9.88,27.16]$ and $[12.96,30.86]$~pp (paired counts in Table~\ref{tab:pooled_pairs}). Most of those net gains came from programming tasks: on Qwen3-VL-8B's 100 math and logic tasks alone, retention was 24.0\% for \texttt{raw}, 33.0\% for procedural memory, and 34.0\% for gated memory (both Holm-adjusted $p=0.2429$, Appendix~\ref{app:paired_counts}). Rescoring archived programs on the full test suites lowers Qwen3-VL-8B's procedural-memory gain over \texttt{raw} to $+12.3$~pp and leaves the incremental value of gating unresolved (Section~\ref{sec:v4_code}).
\par\smallskip\noindent\textbf{Restricting to joint successes.} Under historical scoring, Qwen3-VL-8B solved 132 tasks jointly under \texttt{raw} and procedural memory (net $+32$ retained, 42 gains and 10 losses) and 132 tasks jointly under \texttt{raw} and gated memory (net $+37$, 49 gains and 12 losses), with 128 tasks shared across both intersections. Differences in solved sets therefore cannot fully explain the pooled gains. However, each policy still ran its own search trajectory; Section~\ref{sec:v4_controls} removes this confound by holding checkpoints fixed.
\begin{table}[htbp]
\centering
\caption{\textbf{Programming drives the largest within-domain retention gains, whereas variant transfer remains flat or underpowered.} Top: original 5/5 retention (sampled Code tests) and pp gains over \texttt{raw} (Holm $p$ for $H_1$--$H_4$ per model and domain). Bottom: variant 3/3 rates; all five policies scored zero on Phi and Qwen3 logic pairs. Direct counts distinct variants.}
\label{tab:per_domain}
\small
\setlength{\tabcolsep}{3pt}
\resizebox{\textwidth}{!}{%
\begin{tabular}{ll r rr rrr rr}
\toprule
Model & Domain & $n$ & Raw $\uparrow$ & Retry $\uparrow$ & Fail $\uparrow$ & Proc $\uparrow$ & Gate $\uparrow$ & $\Delta$Proc ($p$) & $\Delta$Gate ($p$) \\
\midrule
\multirow{3}{*}{\textsc{Phi-4-mini}}
 & Code  & 60 &  5.0\% & 10.0\% & 16.7\% & \textbf{20.0\%} & \textbf{25.0\%} & $+15.0$ (\textbf{0.0078}) & $+20.0$ (\textbf{0.0113}) \\
 & Math ($\CSex$) & 80 & 11.2\% & 6.2\% & 7.5\% & 7.5\% & 5.0\% & $-3.8$ (1.000) & $-6.2$ (1.000) \\
 & Logic ($\CSex$) & 26 & 0.0\% & 0.0\% & 0.0\% & 0.0\% & 3.8\% & $0.0$ (1.000) & $+3.8$ (1.000) \\
\midrule
\multirow{3}{*}{\textsc{Qwen3-VL-8B}}
 & Code  & 62 &  9.7\% & 14.5\% & 19.4\% & \textbf{43.5\%} & \textbf{51.6\%} & $+33.9$ (\textbf{7.4e-5}) & $+41.9$ (\textbf{1.7e-6}) \\
 & Math ($\CSex$) & 86 & 23.3\% & 23.3\% & 23.3\% & 36.0\% & 37.2\% & $+12.8$ (0.0694) & $+14.0$ (0.0694) \\
 & Logic ($\CSex$) & 14 & 28.6\% & 14.3\% & 0.0\% & 14.3\% & 14.3\% & $-14.3$ (1.000) & $-14.3$ (1.000) \\
\midrule
\multirow{3}{*}{\textsc{Qwen4-35B-A3B}}
 & Code  & 64 & 18.8\% & 17.2\% & 17.2\% & 32.8\% & 32.8\% & $+14.1$ (0.0736) & $+14.1$ (0.0703) \\
 & Math ($\CSex$) & 85 & 20.0\% & 22.4\% & 28.2\% & 28.2\% & \textbf{34.1\%} & $+8.2$ (0.215) & $+14.1$ (\textbf{0.0338}) \\
 & Logic ($\CSex$) & 80 & 25.0\% & 25.0\% & 22.5\% & 21.2\% & 18.8\% & $-3.8$ (1.000) & $-6.2$ (1.000) \\
\midrule
\multicolumn{10}{l}{\textit{Variant success on paired tasks (3/3). The last column reports direct solving.}}\\
\multicolumn{2}{l}{\textsc{Phi-4-mini} Math $\CShard$ ($n{=}63$)} & 63 & 7.9\% & 7.9\% & 6.3\% & 6.3\% & 6.3\% & \multicolumn{2}{r}{(direct: $7.9\%$)} \\
\multicolumn{2}{l}{\textsc{Qwen3-VL-8B} Math $\CShard$ ($n{=}46$)} & 46 & 23.9\% & 28.3\% & 19.6\% & 28.3\% & 23.9\% & \multicolumn{2}{r}{(direct: $23.9\%$)} \\
\multicolumn{2}{l}{\textsc{Qwen4-35B-A3B} Math $\CShard$ ($n{=}23$)} & 23 & 39.1\% & 34.8\% & 30.4\% & 39.1\% & 39.1\% & \multicolumn{2}{r}{(direct: $39.1\%$)} \\
\multicolumn{2}{l}{\textsc{Qwen4-35B-A3B} Logic $\CSnov$ ($n{=}80$)} & 80 & 41.2\% & 38.8\% & 38.8\% & 33.8\% & 36.2\% & \multicolumn{2}{r}{(direct, $n{=}71$: $31.0\%$)} \\
\bottomrule
\end{tabular}%
}
\end{table}

\paragraph{Exploratory domain results.}
Disaggregating by domain (Table~\ref{tab:per_domain}) shows that gated memory raised programming retention across all three models, reaching Holm significance on Phi-4-mini and Qwen3-VL-8B under sampled tests. Math trends split by roster: Phi-4-mini retained fewer main originals under gated memory but more candidate originals (Section~\ref{sec:math_iso}), whereas both Qwen models improved on main math. On logic puzzles, only 14 Qwen3 tasks met the mixed-outcome screen, and Qwen4 retention edged downward under memory policies. Because model capacity, puzzle size, scoring strictness, and task mix co-vary across these rosters, Section~\ref{sec:model_comparison} moves to a shared panel.

\subsubsection{Model Comparison}
\label{sec:model_comparison}

\paragraph{Why the task set matters.}
Across the three calibrated rosters, only two math tasks, one programming task, and zero logic puzzles overlap; logic comprises 8.6\% of Qwen3's roster but 34.9\% of Qwen4's. Pooled scores therefore confound model capability with task mix. Prior to selection, baseline probe pass rates on the 1,278 shared candidate IDs already separated the three models sharply (Table~\ref{tab:common_calibration}, Appendix~\ref{app:shared}).

\paragraph{Shared 60-task panel.}
To evaluate models on identical problems, we added Gemma-3-4B-IT \citep{gemma2025gemma3it}, Llama-3.2-3B-Instruct \citep{meta2024llama32}, and DeepSeek-R1-Distill-Llama-8B \citep{deepseek2025distillllama8} (distilled from reasoning traces onto Llama-3.1-8B). From the union of the original rosters minus flagged math families, we kept the three universally shared tasks and filled each domain to 20 problems using seeded hash order (Appendix~\ref{app:shared}). All six models ran from scratch under \texttt{raw} and \texttt{proc\_mem}, using full archived Code tests throughout search and repeats. Unsolved tasks contribute zero to exact retention. This panel covers original tasks only; Appendix~\ref{app:hist_analysis} analyzes paired variants on the three original models.

\begin{table}[htbp]
\centering
\caption{\textbf{On identical tasks under full verification, Qwen4 leads Qwen3 under procedural memory, while no within-model gain survives Holm correction.} Solved requires one verified solution within ten rounds; Retained requires five passing repeats. Parentheses report percentages of all 60 tasks. Circles and squares plot retained counts for \texttt{raw} and \texttt{proc\_mem}. Gains count tasks retained only under \texttt{proc\_mem} and losses only under \texttt{raw}; $p_{\rm Holm}$ adjusts six two-sided exact McNemar tests.}
\label{tab:shared_models}\smallskip
\small
\setlength{\tabcolsep}{1.85pt}
\renewcommand{\arraystretch}{1.16}
\resizebox{\textwidth}{!}{%
\begin{tabular}{@{}lrrrrcrrr@{}}
\toprule
 & \multicolumn{2}{c}{\rawDot\ \texttt{raw}} & \multicolumn{2}{c}{\procDot\ \texttt{proc\_mem}} & Retained tasks & \multicolumn{3}{c}{Change in retention}\\
\cmidrule(lr){2-3}\cmidrule(lr){4-5}\cmidrule(lr){6-6}\cmidrule(l){7-9}
Model & Solved, $n$ (\%) $\uparrow$ & Retained, $n$ (\%) $\uparrow$ & Solved, $n$ (\%) $\uparrow$ & Retained, $n$ (\%) $\uparrow$ & \pairTicks & Gain/loss & $\Delta$ (pp) & $p_{\rm Holm}$\\
\midrule
% BEGIN shared/main-rows.tex
Phi-4-mini & 19 (31.7) & 0 (0.0) & 20 (33.3) & 2 (3.3) & \retainedPair{0}{2} & 2/0 & $+3.3$ & 1.000 \\
Qwen3-VL-8B & 33 (55.0) & 15 (25.0) & 31 (51.7) & 18 (30.0) & \retainedPair{15}{18} & 6/3 & $+5.0$ & 1.000 \\
Qwen4-35B-A3B & 54 (90.0) & 26 (43.3) & 57 (95.0) & 33 (55.0) & \retainedPair{26}{33} & 12/5 & $+11.7$ & 0.861 \\
Llama-3.2-3B-Instruct & 14 (23.3) & 0 (0.0) & 15 (25.0) & 0 (0.0) & \retainedPair{0}{0} & 0/0 & $0.0$ & 1.000 \\
Gemma-3-4B-IT & 19 (31.7) & 6 (10.0) & 20 (33.3) & 7 (11.7) & \retainedPair{6}{7} & 4/3 & $+1.7$ & 1.000 \\
DeepSeek-R1-Distill-Llama-8B & 20 (33.3) & 0 (0.0) & 24 (40.0) & 3 (5.0) & \retainedPair{0}{3} & 3/0 & $+5.0$ & 1.000 \\
% END shared/main-rows.tex
\bottomrule
\end{tabular}%
}
\end{table}

\paragraph{Solving versus retaining on identical problems.}
Matching solve rates under \texttt{raw} do not imply matching repeatability (Table~\ref{tab:shared_models}): Phi-4-mini and Gemma-3-4B-IT solved the same number of tasks, yet only Gemma retained any. Llama-3.2-3B-Instruct illustrates the same gap at the repeat level: its five-trial distribution (Table~\ref{tab:shared_diagnostic}) corresponds to a single-repeat rate of 6.7\% over the full panel and 28.6\% among solved tasks, with two tasks passing four of five trials and none passing all five.

\paragraph{Between-model versus within-model comparisons.}
Under procedural memory, Qwen4-35B-A3B significantly outperformed Qwen3-VL-8B (17 tasks retained by both, 16 only by Qwen4, and one only by Qwen3; Table~\ref{tab:shared_pairs}), whereas the stateless gap was smaller and did not survive Holm correction across 30 pairwise model contrasts. These contrasts compare models at a fixed policy rather than testing differences in memory gains. Within models, Qwen4 posted the largest net shift, yet none of the six exploratory within-model contrasts survived Holm correction (Table~\ref{tab:shared_models}). Because two-sided power at $N=60$ for a 15~pp gain under 25\% discordance is low at the first Holm cutoff (Table~\ref{tab:power}), this panel cannot establish equivalence. Notably, Qwen3's procedural-memory advantage narrowed markedly from its calibrated roster (Table~\ref{tab:main_pooled}) to this shared panel (Table~\ref{tab:shared_models}) as both task mix and Code verification changed (Appendix~\ref{app:shared}).
\begin{table}[htbp]
\centering
\caption{\textbf{Stricter repetition thresholds widen the advantage of procedural memory on Qwen3's calibrated roster, whereas the shared panel flattens at $k=1$.} Entries report $\passk{k}$ (\%) estimated from five cold starts over all $N$ tasks, scoring unsolved problems as zero. Top: model-specific rosters with historical Code scoring. Bottom: shared 60-task panel with full Code suites throughout.}
\label{tab:thresholds}
\small
\setlength{\tabcolsep}{6.5pt}
\begin{tabular}{lr rrr rrr}
\toprule
& & \multicolumn{3}{c}{\texttt{raw} $\uparrow$} & \multicolumn{3}{c}{\texttt{proc\_mem} $\uparrow$}\\
\cmidrule(lr){3-5}\cmidrule(lr){6-8}
Model & $N$ & $k=1$ & $k=3$ & $k=5$ & $k=1$ & $k=3$ & $k=5$\\
\midrule
% BEGIN revision/thresholds.tex
Phi-4-mini & 166 & 37.1 & 14.8 & 7.2 & 36.9 & 17.2 & 10.8 \\
Qwen3-VL-8B & 162 & 51.9 & 27.2 & 18.5 & 58.9 & 43.0 & 37.0 \\
Qwen4-35B-A3B & 229 & 56.1 & 30.9 & 21.4 & 63.2 & 38.2 & 27.1 \\
\midrule
Phi-4-mini & 60 & 7.3 & 1.2 & 0.0 & 12.3 & 5.7 & 3.3 \\
Qwen3-VL-8B & 60 & 39.0 & 28.7 & 25.0 & 38.7 & 32.3 & 30.0 \\
Qwen4-35B-A3B & 60 & 69.7 & 51.7 & 43.3 & 75.0 & 60.8 & 55.0 \\
Llama-3.2-3B-Instruct & 60 & 6.7 & 1.5 & 0.0 & 4.0 & 0.0 & 0.0 \\
Gemma-3-4B-IT & 60 & 20.0 & 13.7 & 10.0 & 19.3 & 13.8 & 11.7 \\
DeepSeek-R1-Distill-Llama-8B & 60 & 12.3 & 3.2 & 0.0 & 18.7 & 8.3 & 5.0 \\
% END revision/thresholds.tex
\bottomrule
\end{tabular}
\end{table}

\paragraph{Sensitivity to the repetition threshold.}
Evaluating joint success across $k=1,3,5$ reveals where procedural memory shifts repeatability (Table~\ref{tab:thresholds}). On the shared panel, Qwen3-VL-8B performed nearly identically at $k=1$ across both policies, with its modest advantage appearing only at stricter thresholds ($k=3,5$). On its calibrated roster, by contrast, procedural memory lifted estimates across all three thresholds (full histograms and solved-task denominators appear in Appendix~\ref{app:distribution}).

\subsubsection{Historical Replays, Paired Variants, Cost, and Memory Content}
\label{app:hist_analysis}

\subsubsection{Historical Replays at First Success}
\label{sec:forks}

\begin{figure}[htbp]
    \centering
    \includegraphics[width=\textwidth]{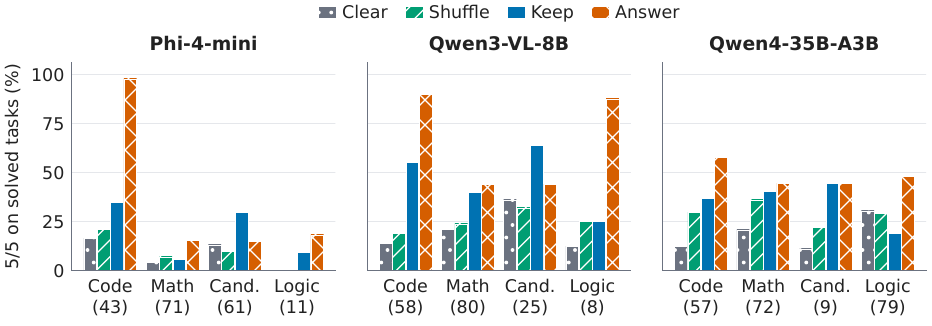}
    \caption{\textbf{Historical replay suggests strong note-specific retention on Code, but sequential execution prevents causal isolation.} Parentheses give solved counts; Bars follow the legend order. Cand.\ denotes candidate originals. Because keep reuses historical trials while other branches ran sequentially without length-matched shuffling, Section~\ref{sec:v4_controls} (Tables~\ref{tab:v4_controls}a and~\ref{tab:v5_cross_model_replay}) provides randomized fresh comparisons for all three models.}
    \label{fig:fig3}
\end{figure}

\begin{table}[htbp]
\centering
\caption{\textbf{At historical gated checkpoints, kept notes outperform cleared and unmatched shuffled states on Code across all three models, while diverging on Math and Logic.} Entries are original 5/5 rates among the $n_{\rm sol}$ solved tasks. Unadjusted one-sided exact McNemar tests compare keep against clear ($p_{\rm clr}$) and shuffle ($p_{\rm shf}$). Table~\ref{tab:app_proc_forks} reports the corresponding \texttt{proc\_mem} forks.}
\label{tab:forks}
\small
\setlength{\tabcolsep}{4.5pt}
\resizebox{\textwidth}{!}{%
\begin{tabular}{ll r rrrr rr}
\toprule
Model & Slice (\texttt{gated\_mem}) & $n_{\mathrm{sol}}$ & $\texttt{clear}$ (\%) & $\texttt{shuffled}$ (\%) & $\texttt{keep}$ (\%) & $\texttt{answer}$ (\%) & $p_{\mathrm{clr}}$ & $p_{\mathrm{shf}}$ \\
\midrule
\multirow{4}{*}{\textsc{Phi-4-mini}}
 & Code        & 43 & 16.3\% & 20.9\% & \textbf{34.9\%} & 97.7\% & 0.0193 & 0.0730 \\
 & Math (Main) & 71 &  4.2\% &  7.0\% &  5.6\% & 15.5\% & 0.5000 & 0.7734 \\
 & Candidate pairs & 61 & 13.1\% & 9.8\% & \textbf{29.5\%} & 14.8\% & 0.0065 & 0.0021 \\
 & Logic       & 11 &  0.0\% &  0.0\% &  9.1\% & 18.2\% & 0.5000 & 0.5000 \\
\midrule
\multirow{4}{*}{\textsc{Qwen3-VL-8B}}
 & Code        & 58 & 13.8\% & 19.0\% & \textbf{55.2\%} & 89.7\% & $4.0{\times}10^{-7}$ & $2.5{\times}10^{-5}$ \\
 & Math (Main) & 80 & 21.2\% & 23.8\% & \textbf{40.0\%} & 43.8\% & 0.0030 & 0.0121 \\
 & Candidate pairs & 25 & 36.0\% & 32.0\% & \textbf{64.0\%} & 44.0\% & 0.0327 & 0.0287 \\
 & Logic       &  8 & 12.5\% & 25.0\% & 25.0\% & 87.5\% & 0.5000 & 0.7500 \\
\midrule
\multirow{4}{*}{\textsc{Qwen4-35B-A3B}}
 & Code        & 57 & 12.3\% & 17.5\% & \textbf{36.8\%} & 57.9\% & 0.0003 & 0.0037 \\
 & Math (Main) & 72 & 20.8\% & 36.1\% & \textbf{40.3\%} & 44.4\% & 0.0033 & 0.3506 \\
 & Candidate pairs &  9 & 11.1\% & 22.2\% & \textbf{44.4\%} & 44.4\% & 0.1250 & 0.2500 \\
 & Logic       & 79 & 30.4\% & 29.1\% & 19.0\% & 48.1\% & 0.9867 & 0.9738 \\
\bottomrule
\end{tabular}%
}
\end{table}

Figure~\ref{fig:fig3} and Table~\ref{tab:forks} restrict evaluation to tasks solved under \texttt{gated\_mem}. Keep reuses the original repeat trials, clear removes all saved notes, and the answer branch inserts the first accepted response in a domain-specific format. In this historical replay, nonempty lists were shuffled within each subset without length matching: we sorted solved IDs, shuffled donor IDs of the $m$ nonempty tasks up to 100 times (seed 20261031) with cyclic fallback to avoid self-matches, and assigned empty targets at index $i$ to donor $i\bmod m$, which permits donor reuse. Sequential execution and reused keep trials prevent attributing differences solely to note content. Across all three models, keep outperformed shuffled notes on Code, while math and logic diverged sharply: Qwen3-VL-8B led shuffle across Code and both math slices (Table~\ref{tab:forks}), Phi-4-mini improved on candidate originals under both gated and procedural checkpoints (whose distinct solved subsets preclude isolating the gate), and Qwen4-35B-A3B showed no clear separation from shuffle on main math and trailed clear on Logic. Section~\ref{sec:v4_controls} eliminates sequential and length-mismatch confounds across all three calibrated models.

\subsubsection{Transfer to Candidate Pairs and Structural Variants}
\label{sec:math_iso}

\begin{figure}[p]
    \centering
    \includegraphics[width=\textwidth]{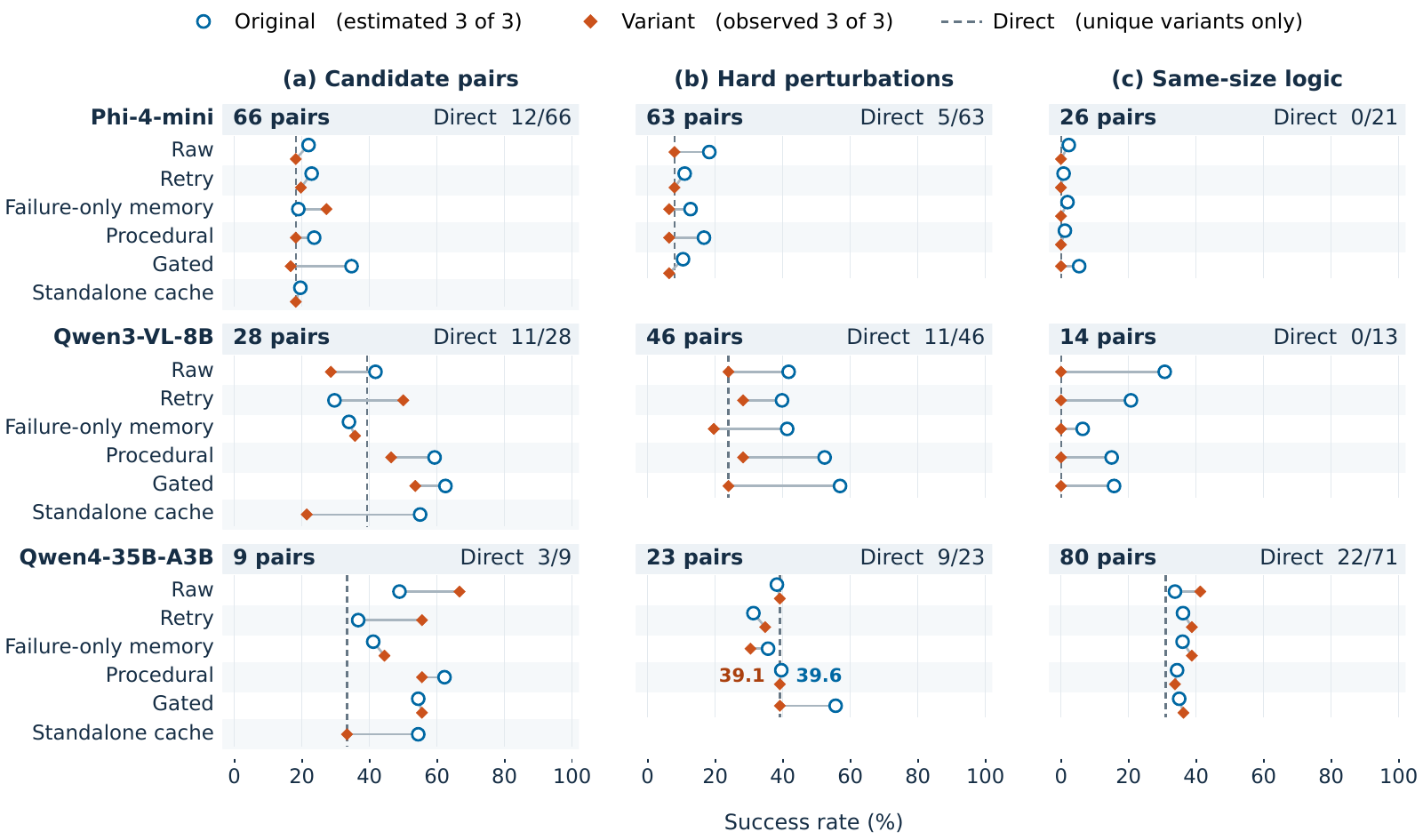}
    \caption{\textbf{Original three-trial repeatability and paired-variant transfer diverge across policies and math subsets.} Circles estimate the joint probability of solving the original and passing three repeats, averaged across all ten triples of five trials; diamonds show observed 3/3 variant transfer. Unsolved originals score zero for both. Dashed lines show direct 3/3 rates per distinct variant. Only (a) includes standalone caching; Table~\ref{tab:histogram}b lists counts behind each circle, and Table~\ref{tab:v4_controls}a reports fresh Qwen3 replay on originals and variants.}
    \label{fig:fig2}
\end{figure}

\begin{table}[p]
\centering
\caption{\textbf{Candidate math pair outcomes shift with reference model, family overlap, and comparator policy.} Each policy cell reports original 5/5 (left) and variant 3/3 (right) counts out of $n$ pairs, scoring unsolved originals as zero. Direct reports 3/3 success on variants without original search. Figure~\ref{fig:fig2}a plots three-trial estimates for the originals.}
\label{tab:math_iso}
\small
\setlength{\tabcolsep}{4pt}
\renewcommand{\arraystretch}{1.29}
\resizebox{\textwidth}{!}{%
\begin{tabular}{ll r rrrrrr r}
\toprule
Model & Subset & $n$ & Raw & Retry & Failure & Procedural & Gated & Cache & Direct \\
\midrule
\multirow{4}{*}{\textsc{Phi-4-mini}}
 & All & 66 & 9 / 12 & 8 / 13 & 8 / 18 & 9 / 12 & \textbf{18 / 11} & 6 / 12 & 12 \\
 & Strict & 55 & 8 / 11 & 6 / 11 & 7 / 16 & 9 / 9 & \textbf{17 / 10} & 5 / 10 & 11 \\
 & All, filtered & 49 & 7 / 10 & 5 / 12 & 7 / 14 & 6 / 11 & \textbf{11 / 7} & 4 / 10 & 9 \\
 & Strict, filtered & 40 & 6 / 9 & 3 / 10 & 6 / 12 & 6 / 8 & \textbf{10 / 6} & 3 / 8 & 8 \\
\midrule
\multirow{2}{*}{\textsc{Qwen3-VL-8B}}
 & All & 28 & 9 / 8 & 5 / 14 & 6 / 10 & 15 / 13 & \textbf{16 / 15} & 14 / 6 & 11 \\
 & Strict & 24 & 8 / 7 & 4 / 12 & 6 / 9 & 13 / 12 & \textbf{13 / 13} & 11 / 6 & 9 \\
\midrule
\multirow{2}{*}{\textsc{Qwen4-35B-A3B}}
 & All & 9 & 4 / 6 & 3 / 5 & 3 / 4 & 5 / 5 & \textbf{4 / 5} & 4 / 3 & 3 \\
 & Strict & 4 & 2 / 3 & 1 / 2 & 1 / 1 & 3 / 3 & \textbf{2 / 3} & 2 / 1 & 2 \\
\bottomrule
\end{tabular}%
}
\par\smallskip
\begin{minipage}{\linewidth}\small
Strict excludes structural changes and, for Qwen4, the mislabeled 1966-B1 pair. Filtered removes the 17 families shared with Phi's main math sample. Failure uses failure notes only. Cache runs its own search. Bold marks the gated policy discussed in the text. Appendix~\ref{app:math_iso_audit} (p.~\pageref{tab:math_iso_more}) gives 11 further subsets, selected paired counts and overlap IDs. Subset tests are exploratory (unadjusted one-sided McNemar $p_1$).
\end{minipage}
\end{table}

\paragraph{Full policies, conditional branches, and direct solving.}
Every two-phase policy in Table~\ref{tab:math_iso} runs its own search. Standalone \texttt{answer\_cache} uses the same compact failure history as \texttt{retry} without failure notes, then passes the parsed number from first success to every repeat and variant; on Qwen3-VL-8B it solved 96.4\% of candidate originals and retained half of them, yet lagged memory policies on variants. Conditional answer branches inside the replays instead inherit the parent policy's first accepted answer. Direct \texttt{raw\_variants} bypasses original search and runs three trials on each distinct variant.

\paragraph{Qwen3 candidate pairs.}
On Qwen3-VL-8B's candidate pairs (Table~\ref{tab:math_iso}), gated memory beat two-phase \texttt{raw} on variants (seven gains, zero losses; one-sided exact $p_1=0.0078$, with matching direction on Strict and Programmatic subsets in Appendix~\ref{app:math_iso_audit}). However, the comparison flips or weakens against stronger references: \texttt{retry} differed by only one net variant ($p_1=0.500$), and direct solving differed by four ($p_1=0.1445$). Because two-phase scores confound original solve rate with variant execution, fresh replay fixes the solved checkpoints (Table~\ref{tab:v4_controls}a). At $N=25$, two-sided power for a 15~pp gain under 25\% discordance is very low (Table~\ref{tab:power}), leaving candidate-pair transfer uncertain.

\paragraph{Other rosters and variant types.}
Across the other two models, family overlap and sample size dominate candidate-pair interpretation (Table~\ref{tab:math_iso}). On Phi-4-mini, gated memory doubled original retention over \texttt{raw} on the full pool, but removing the 17 families shared with its main math roster narrowed the gated-versus-\texttt{raw} gap to a non-significant margin ($p_1=0.194$; Table~\ref{tab:math_iso}), and variant transfer trailed two-phase \texttt{raw}; Qwen4-35B-A3B yielded only nine qualifying pairs.

On structural math perturbations, Qwen3-VL-8B's observed variant transfer lagged far behind its estimated three-trial original repeatability (Figure~\ref{fig:fig2}b; Table~\ref{tab:histogram}b). In fresh replay over 43 hard variants, keep and clear matched exactly with seven passing tasks in common, where two-sided power for a 15~pp gain remains low (Table~\ref{tab:power}; Appendix~\ref{app:precision}). Recalibrating Qwen3-VL-8B produced a stronger procedural-memory gap over \texttt{raw} on hard variants (Section~\ref{sec:v4_controls}), showing sensitivity to task selection. Logic transfer hit a floor of zero for Phi-4-mini and Qwen3-VL-8B across all five policies, whereas Qwen4-35B-A3B achieved moderate transfer on its larger grids (Appendix~\ref{app:dependence}).

\FloatBarrier
\subsubsection{Cost and Memory Content}
\label{sec:cost_hygiene}

\begin{figure}[htbp]
    \centering
    \includegraphics[width=\textwidth]{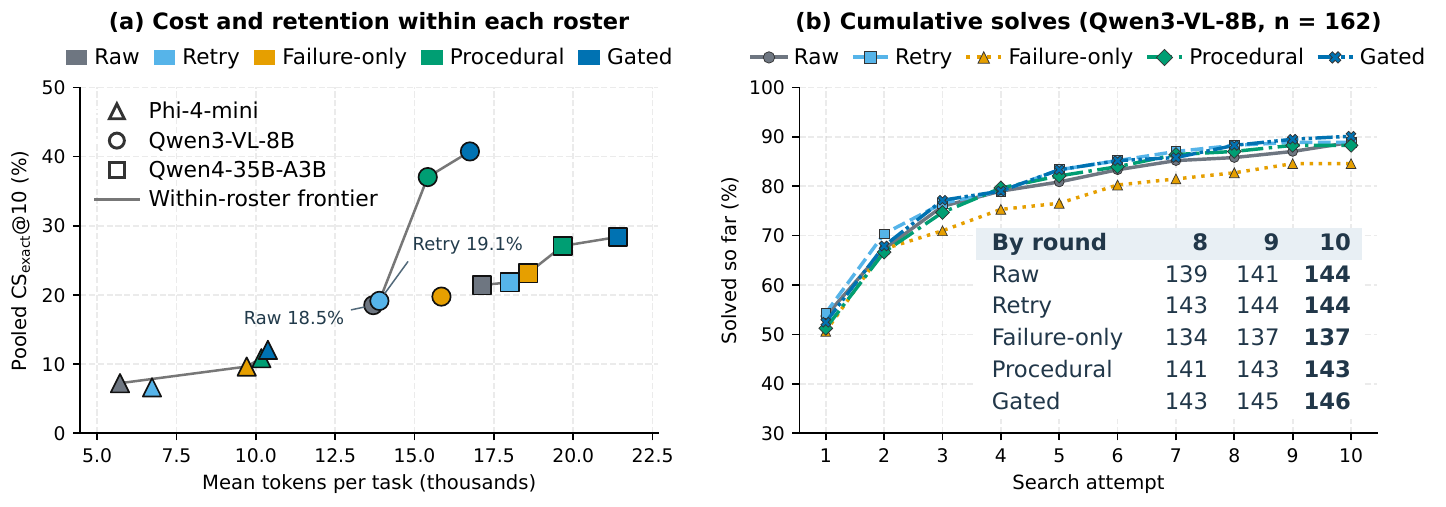}
    \caption{\textbf{Procedural memory sits on the Pareto frontier on Qwen3, while stateless search and retry converge to equal cumulative solve rates.} (a) Shapes identify models and lines connect nondominated policies within each roster; on Qwen3, procedural memory used fewer tokens than failure-only memory while raising exact retention by 17.3~pp (Table~\ref{tab:main_pooled}). (b) Cumulative percentage of Qwen3 tasks solved by each round; the inset details rounds 8--10, where \texttt{raw} and \texttt{retry} converge to the same final solve rate (Table~\ref{tab:main_pooled}) with 136 tasks in common.}
    \label{fig:fig4}
\end{figure}

\begin{table}[htbp]
\centering
\caption{\textbf{Distilled memory adds modest auxiliary overhead relative to raw failure transcripts, while validation gating rejects 30\%--49\% of proposals.} (a) Per-task token means (thousands) across disjoint search, repeat, variant, and auxiliary calls; Accepted gives approvals per nonempty proposal (all 479 solved gated checkpoints proposed a nonempty update). (b) Complete math policy means; Prompt counts input tokens and Total sums input and output tokens.}
\label{tab:cost_rawdump}
\footnotesize
\setlength{\tabcolsep}{6pt}
\begin{tabular}{ll rrrrr}
\toprule
\multicolumn{7}{l}{\textbf{(a) All three domains, per-task means}}\\
\midrule
Model & Arm & Ph1 & Ph2-ex & Ph2-var & Aux & Accepted \\
\midrule
\multirow{3}{*}{\textsc{Phi-4-mini}}
 & \texttt{raw}        & 2.7k & 2.2k & 0.9k & 0.0k & ---     \\
 & \texttt{proc\_mem}  & 4.6k & 2.4k & 0.9k & 2.2k & ---     \\
 & \texttt{gated\_mem} & 4.3k & 2.5k & 1.0k & 2.6k & 64/125  \\
\midrule
\multirow{3}{*}{\textsc{Qwen3-VL-8B}}
 & \texttt{raw}        & 5.3k & 6.8k & 1.6k & 0.0k & ---     \\
 & \texttt{proc\_mem}  & 5.6k & 6.3k & 1.6k & 1.9k & ---     \\
 & \texttt{gated\_mem} & 5.7k & 6.4k & 1.5k & 3.2k & 102/146 \\
\midrule
\multirow{3}{*}{\textsc{Qwen4-35B-A3B}}
 & \texttt{raw}        & 5.8k & 8.9k & 2.4k & 0.0k & ---     \\
 & \texttt{proc\_mem}  & 5.6k & 9.3k & 2.7k & 2.1k & ---     \\
 & \texttt{gated\_mem} & 6.3k & 8.5k & 2.5k & 4.1k & 134/208 \\
\bottomrule
\end{tabular}

\vspace{6pt}
\setlength{\tabcolsep}{4.8pt}
\begin{tabular}{ll rrrrr}
\toprule
\multicolumn{7}{l}{\textbf{(b) Math, per-task means for complete policies}}\\
\midrule
Model ($n$) & Math Arm & Solved (\%) & $\CSex$ (\%) & $\CShard$ (\%) & Prompt (k) & Total (k) \\
\midrule
\multirow{4}{*}{\textsc{Phi-4-mini} ($n{=}80$)}
 & \texttt{raw}        & 85.0\% & 11.2\% & 7.9\% & 1.1k & 5.7k \\
 & \texttt{rawdump}    & 56.2\% &  5.0\% & 4.8\% & 8.6k & 13.3k \\
 & \texttt{proc\_mem}  & 87.5\% & 7.5\% & 6.3\% & 4.3k & 9.3k \\
 & \texttt{gated\_mem} & 88.8\% & 5.0\% & 6.3\% & 4.3k & 9.9k \\
\midrule
\multirow{4}{*}{\textsc{Qwen3-VL-8B} ($n{=}86$)}
 & \texttt{raw}        & 87.2\% & 23.3\% & 23.9\% & 1.2k & 15.9k \\
 & \texttt{rawdump}    & 87.2\% & 32.6\% & 26.1\% & 8.1k & 20.8k \\
 & \texttt{proc\_mem}  & 93.0\% & 36.0\% & 28.3\% & 4.3k & 18.2k \\
 & \texttt{gated\_mem} & 93.0\% & 37.2\% & 23.9\% & 4.6k & 19.9k \\
\midrule
\multirow{4}{*}{\textsc{Qwen4-35B-A3B} ($n{=}85$)}
 & \texttt{raw}        & 90.6\% & 20.0\% & 39.1\% & 1.5k & 15.6k \\
 & \texttt{rawdump}    & 96.5\% & 32.9\% & 34.8\% & 8.6k & 22.2k \\
 & \texttt{proc\_mem}  & 95.3\% & 28.2\% & 39.1\% & 4.4k & 18.6k \\
 & \texttt{gated\_mem} & 84.7\% & 34.1\% & 39.1\% & 5.4k & 21.1k \\
\bottomrule
\end{tabular}
\end{table}

\paragraph{Calls and tokens.}
Adding distillation and validation raises total call counts and token use relative to \texttt{raw} across all three calibrated models (Figure~\ref{fig:fig4}, Table~\ref{tab:cost_rawdump}a). Mean calls per task increased from 9.09 to 14.47 on Phi-4-mini, 8.50 to 12.18 on Qwen3-VL-8B, and 8.59 to 11.93 on Qwen4-35B-A3B. Compared with \texttt{proc\_mem}, validation gating added 0.35k--2.03k auxiliary tokens per task and rejected 48.8\% of proposals on Phi-4-mini, 30.1\% on Qwen3-VL-8B, and 35.6\% on Qwen4-35B-A3B (every first success triggered one validation call; only failed validations counted as rejections). Because API calls executed concurrently, summed call-and-verification durations (Table~\ref{tab:main_pooled}) cannot establish wall-clock speedups.

\paragraph{Storing failure transcripts.}
On math tasks, retaining raw failure transcripts (\texttt{rawdump}) consumed 1.88--1.99 times as many prompt tokens as distilled procedural memory (Table~\ref{tab:cost_rawdump}b). Despite nearly doubling input tokens, \texttt{rawdump} did not outperform \texttt{gated\_mem} in exact retention on any model and degraded Phi-4-mini's math solve rate sharply.

\paragraph{What the stored lists reveal.}
Every one of the 1,574 distilled note lists respected the 600-character limit. Our initial automated screen, which excluded single-digit math answers, flagged 1.8\% of files for manual inspection; a secondary single-digit check matched the reference digit in 17.8\% of the 157 single-digit math lists, although digits also occur naturally in intermediate derivations (Appendix~\ref{app:hygiene}). Text screening alone therefore cannot rule out indirect hints. Separately, the fallback math parser can misread unformatted scientific notation (e.g., parsing \texttt{1e3} as 3), though no standalone scientific-notation answers appeared, and five Phi-4-mini control trials failed at Python's 4,300-digit conversion limit.

\subsubsection{Full-Suite Code Rescoring and Qwen3 Checkpoint Replays}
\label{app:v4_full_details}

To test whether the historical findings survive stricter programming verification and randomized checkpoint controls, we rescore all archived code outputs on the full suites and run fresh trials at saved checkpoints. All 2,455 follow-up result rows record model and tokenizer digests; Appendix~\ref{app:ledger} documents the row-to-trial conversion (each math record covers multiple trials, whereas each Code record holds one response), and Appendix~\ref{app:v4_provenance} documents sandbox provenance.

\subsubsection{Rescoring Archived Programs on the Full Test Suites}
\label{sec:v4_code}

Full-suite rescoring requires the first accepted program and all five recorded repeats to pass every test case. If the stricter verifier rejects the first accepted program, we cannot reconstruct how search or distilled notes would have diverged; only the shared panel (Section~\ref{sec:model_comparison}) and the unified external-memory studies (Section~\ref{sec:ext_mem_v6}) applied full tests during search. Process isolation, archived script digests, and cache provenance limits appear in Appendix~\ref{app:v4_provenance}.

Across 153 distinct programming tasks (422 public and 4,352 private tests, including 1,987 sampled and 457 oversized private cases), deduplicating 11,807 historical rounds and 1,160 fresh replay completions yielded 8,835 unique task--code keys (89 empty, 241 statically blocked), with execution stopping at the first failure and zero setup errors remaining in the final cache after retries. On the original sampled subsets, the sandbox agreed with 99.72\% of historical verdicts; all 33 disagreements were timeouts (four historical passes timed out at the 5-second limit, and 29 historical timeouts passed within it).

\begin{table}[htbp]
\centering
\caption{\textbf{Most historical programming retentions survive full-suite rescoring, and Qwen3's pooled memory gains remain significant.} (a) Strict retention requires both the first accepted program and all five repeats to pass; the final column lists historical passes still passing the full suite (for Qwen3 \texttt{raw}, all six survived plus one new pass). (b) One-sided Holm $p$-values for $H_2$ / $H_3$ adjusted over $H_1$--$H_4$; Sib-Excl removes flagged math families. Table~\ref{tab:pooled_pairs} gives paired counts.}
\label{tab:v4_code_rescore}
\scriptsize
\setlength{\tabcolsep}{4.5pt}
\resizebox{\textwidth}{!}{%
\begin{tabular}{ll rrrr r}
\toprule
\multicolumn{7}{l}{\textbf{(a) Programming retention ($\CSex$ $\uparrow$) by test suite}}\\
\midrule
Model ($n$) & Arm & Hist $\le 15$ & Kernel $\le 15$ & Kernel $\le 100\text{k}$ & Kernel Full & \shortstack{Still passing /\\historical passes} \\
\midrule
\multirow{5}{*}{\textsc{Phi-4-mini} ($n{=}60$)}
 & \texttt{raw}        &  5.0\% &  5.0\% &  5.0\% &  5.0\% & 3/3 \\
 & \texttt{retry}      & 10.0\% & 10.0\% & 10.0\% & 10.0\% & 6/6 \\
 & \texttt{fail\_mem}  & 16.7\% & 16.7\% & 16.7\% & 15.0\% & 9/10 \\
 & \texttt{proc\_mem}  & 20.0\% & 20.0\% & 20.0\% & 20.0\% & 12/12 \\
 & \texttt{gated\_mem} & 25.0\% & 25.0\% & 23.3\% & 21.7\% & 13/15 \\
\midrule
\multirow{5}{*}{\textsc{Qwen3-VL-8B} ($n{=}62$)}
 & \texttt{raw}        &  9.7\% & 11.3\% & 11.3\% & 11.3\% & 6/6 \\
 & \texttt{retry}      & 14.5\% & 14.5\% & 12.9\% &  9.7\% & 6/9 \\
 & \texttt{fail\_mem}  & 19.4\% & 21.0\% & 19.4\% & 14.5\% & 8/12 \\
 & \texttt{proc\_mem}  & 43.5\% & 41.9\% & 41.9\% & 29.0\% & 18/27 \\
 & \texttt{gated\_mem} & 51.6\% & 51.6\% & 50.0\% & \textbf{43.5\%} & \textbf{27/32} \\
\midrule
\multirow{5}{*}{\textsc{Qwen4-35B-A3B} ($n{=}64$)}
 & \texttt{raw}        & 18.8\% & 18.8\% & 18.8\% & 18.8\% & 12/12 \\
 & \texttt{retry}      & 17.2\% & 17.2\% & 17.2\% & 17.2\% & 11/11 \\
 & \texttt{fail\_mem}  & 17.2\% & 17.2\% & 17.2\% & 17.2\% & 11/11 \\
 & \texttt{proc\_mem}  & 32.8\% & 32.8\% & 32.8\% & 32.8\% & 21/21 \\
 & \texttt{gated\_mem} & 32.8\% & 32.8\% & 32.8\% & 32.8\% & 21/21 \\
\bottomrule
\end{tabular}%
}

\vspace{5pt}
\resizebox{\textwidth}{!}{%
\begin{tabular}{ll cccc}
\toprule
\multicolumn{6}{l}{\textbf{(b) Pooled Holm $p$-values ($H_2$ / $H_3$) using rescored programs and historical math and logic results}}\\
\midrule
Model & Math Roster ($N$) & Hist $\le 15$ & Kernel $\le 15$ & Kernel $\le 100\text{k}$ & Kernel Full \\
\midrule
\multirow{2}{*}{\textsc{Phi-4-mini}}
 & Full Math ($166$)     & $0.395$ / $0.370$ & $0.395$ / $0.370$ & $0.496$ / $0.496$ & $0.526$ / $0.526$ \\
 & Sib-Excl ($154$)      & $0.539$ / $0.370$ & $0.539$ / $0.370$ & $0.539$ / $0.496$ & $0.654$ / $0.654$ \\
\midrule
\multirow{2}{*}{\textsc{Qwen3-VL-8B}}
 & Full Math ($162$)     & \textbf{7.8e-5 / 1.4e-5} & \textbf{1.9e-4 / 2.2e-5} & \textbf{1.9e-4 / 3.5e-5} & \textbf{0.0055 / 2.0e-4} \\
 & Sib-Excl ($153$)      & \textbf{2.2e-5 / 1.6e-5} & \textbf{5.8e-5 / 2.6e-5} & \textbf{5.8e-5 / 4.2e-5} & \textbf{0.0022 / 2.6e-4} \\
\midrule
\multirow{2}{*}{\textsc{Qwen4-35B-A3B}}
 & Full Math ($229$)     & $0.167$ / $0.088$ & $0.167$ / $0.088$ & $0.167$ / $0.088$ & $0.167$ / $0.088$ \\
 & Sib-Excl ($225$)      & $0.157$ / $0.116$ & $0.157$ / $0.116$ & $0.157$ / $0.116$ & $0.157$ / $0.116$ \\
\bottomrule
\end{tabular}%
}
\end{table}

% fig:fig5 appears as Main Body Figure 2

Expanding from the sampled subset to all size-bounded private tests (up to 100,000 characters) reduced retention by a single task in only four of the 15 model--policy combinations and left the remaining 11 unchanged (Table~\ref{tab:v4_code_rescore}a). Most test-suite attrition arose from oversized cases, which caused 184 first-failure timeouts beyond the sampled tests. Even under full-suite scoring, Phi-4-mini and Qwen4-35B-A3B stayed largely intact, while Qwen3-VL-8B retained the majority of its historically passing programming solutions (Figure~\ref{fig:fig5}a).

\paragraph{Pooled gains under stricter verification.}
Combining full-suite Code outcomes with unchanged Math and Logic scores reduced Qwen3-VL-8B's pooled gains over \texttt{raw} to $+12.3$~pp for procedural memory and $+18.5$~pp for gated memory, yet both stayed Holm-significant on the full roster and after removing nine flagged math families (Table~\ref{tab:v4_code_rescore}b, Table~\ref{tab:pooled_pairs}). Pooled $H_4$ (gated versus procedural memory) remained inconclusive under both rosters (adjusted $p=0.1325$ and $0.2962$). Isolating the 62 Code tasks in a post hoc $H_4$ test gave Holm $p=0.0352$ within four hypotheses, $0.0703$ across scoring rules, and $0.1406$ across all 16 tests (Appendix~\ref{app:paired_counts}; historical versus fresh comparisons appear in Appendix~\ref{app:precision}).

\subsubsection{Replays, Recalibration and Longer Search}
\label{sec:v4_controls}

\begin{table}[htbp]
\centering
\caption{\textbf{Randomized replay confirms large original-task gains for kept notes, while variant transfer, recalibration, and longer-search comparisons remain mixed.} (a) Exploratory Qwen3 replay; G/L counts gains/losses favoring keep. Exact $p_2$ values are two-sided and unadjusted (power in Table~\ref{tab:power}). (b) Recalibrated B2b/B1 cohorts compare against ten-round \texttt{raw} ($p_1$, one-sided); B3.2 compares against 16-round \texttt{raw} ($p_2$, two-sided). Tokens (millions) include auxiliary calls; Holm families appear in Appendix~\ref{app:ledger}.}
\label{tab:v4_controls}
\footnotesize
\setlength{\tabcolsep}{4pt}
\resizebox{\textwidth}{!}{%
\begin{tabular}{l r rrrr rr rr}
\toprule
\multicolumn{10}{l}{\textbf{(a) Fresh replay at matched Qwen3-VL-8B checkpoints}}\\
\midrule
& & \multicolumn{4}{c}{Success rate ($\uparrow$)} & \multicolumn{2}{c}{Keep vs.\ clear} & \multicolumn{2}{c}{Keep vs.\ shuffle}\\
\cmidrule(lr){3-6}\cmidrule(lr){7-8}\cmidrule(lr){9-10}
Slice (endpoint) & $n$ & Clear & Shuffle & Keep & Answer & G/L & $p_2$ & G/L & $p_2$ \\
\midrule
Main Math (Orig.)         &  80 & 27.5\% & 21.2\% & 45.0\% & 41.2\% & 18/4 & 0.0043 & 20/1 & 2.1e-5 \\
Main Math (Var. 3/3)  &  43 & 25.6\% & 34.9\% & 25.6\% &  9.3\% & 4/4 & 1.000 & 2/6 & 0.289 \\
Candidate pairs (Orig.) &  25 & 20.0\% & 40.0\% & 56.0\% & 52.0\% & 10/1 & 0.0117 & 7/3 & 0.344 \\
Candidate pairs (Var. 3/3) & 25 & 44.0\% & 48.0\% & 56.0\% & 24.0\% & 3/0 & 0.250 & 4/2 & 0.688 \\
Full-suite Code   &  58 & 13.8\% & 15.5\% & 39.7\% & 75.9\% & 17/2 & 7.3e-4 & 17/3 & 0.0026 \\
All math originals & 105 & 25.7\% & 25.7\% & 47.6\% & 43.8\% & 28/5 & 6.6e-5 & 27/4 & 3.4e-5 \\
All originals (incl. Code) & 163 & 21.5\% & 22.1\% & 44.8\% & 55.2\% & 45/7 & 7.0e-8 & 44/7 & 1.2e-7 \\
\bottomrule
\end{tabular}%
}

\vspace{5pt}\setlength{\tabcolsep}{5.5pt}
\resizebox{\textwidth}{!}{%
\begin{tabular}{l r rrr l}
\toprule
\multicolumn{6}{l}{\textbf{(b) Recalibration and 16-round search on Qwen3 (8B) and Phi-4-mini}}\\
\midrule
Cohort (endpoint) & $n$ & Raw / r16 & Procedural & Gated & $p$ (procedural / gated) \\
\midrule
B2b 8B Math (Orig.)     & 75 & 16.0\% & 32.0\% & 32.0\% & 3-test Holm $p_1$ 0.0227 / 0.0113 \\
B2b 8B Math (Var.)      & 28 & 10.7\% & 39.3\% & 32.1\% & 6-test Holm $p_1$ 0.0226 / 0.1055 \\
B1 Phi Candidate pairs (Orig.) & 44 & 11.4\% & 18.2\% & 20.5\% & 4-test Holm $p_1$ 0.762 / 0.688 \\
B1 Phi Candidate pairs (Var.)  & 44 & 22.7\% & 15.9\% & 29.5\% & Unadjusted $p_1$ 0.867 / 0.274 \\
B3.2 8B Math (\texttt{r16} vs.\ hist) & 86 & 25.6\% ($1.48$M) & 36.0\% ($1.56$M) & 37.2\% ($1.71$M) & Unadjusted $p_2$ 0.108 / 0.099 \\
B3.2 8B Candidate pairs Orig.      & 28 & 21.4\% ($0.42$M) & 53.6\% ($0.40$M) & 57.1\% ($0.45$M) & Unadjusted $p_2$ 0.0039 / 0.0063 \\
B3.2 8B Candidate pairs Var.       & 28 & 39.3\% & 46.4\% & 53.6\% & Unadjusted $p_2$ 0.500 / 0.219 \\
\bottomrule
\end{tabular}%
}
\end{table}

\begin{table}[htbp]
\centering
\caption{\textbf{Kept notes retain substantially more recovered tasks than cleared or shuffled controls across state-type strata.} Columns 3--5 partition checkpoints into approved updates, failure-only notes, and empty lists. Pair columns report keep-only gains over comparator-only losses.}
\label{tab:states}
\small
\setlength{\tabcolsep}{3.1pt}
\begin{tabular}{@{}l r rrr rrrr rrr@{}}
\toprule
& & \multicolumn{3}{c}{Saved state} & \multicolumn{4}{c}{Retained} & \multicolumn{3}{c}{Gains/losses for keep}\\
\cmidrule(lr){3-5}\cmidrule(lr){6-9}\cmidrule(lr){10-12}
Qwen3 subset & $n$ & Accepted & Failure & Empty & Keep & Clear & Shuffle & Answer & vs.\ clear & vs.\ shuffle & vs.\ answer\\
\midrule
% BEGIN revision/strata.tex
Main Math & 80 & 52 & 18 & 10 & 36 & 22 & 17 & 33 & 18/4 & 20/1 & 13/10 \\
Candidate pairs & 25 & 21 & 3 & 1 & 14 & 5 & 10 & 13 & 10/1 & 7/3 & 5/4 \\
Code & 58 & 46 & 6 & 6 & 23 & 8 & 9 & 44 & 17/2 & 17/3 & 1/22 \\
All checkpoints & 163 & 119 & 27 & 17 & 73 & 35 & 36 & 90 & 45/7 & 44/7 & 19/36 \\
\quad First round & 97 & 80 & 0 & 17 & 55 & 30 & 32 & 65 & 30/5 & 30/7 & 13/23 \\
\quad After a failure & 66 & 39 & 27 & 0 & 18 & 5 & 4 & 25 & 15/2 & 14/0 & 6/13 \\
Nonempty state & 146 & 119 & 27 & 0 & 69 & 34 & 35 & 80 & 42/7 & 40/6 & 18/29 \\
% END revision/strata.tex
\bottomrule
\end{tabular}
\par\smallskip
\begin{minipage}{0.97\linewidth}\footnotesize
Across 66 recoveries, keep gained 19.70 pp over clear ($[9.09,30.30]$) and 21.21 pp over shuffle ($[12.12,31.82]$). Intervals use unadjusted 95\% paired bootstraps with fixed donor assignments. Against clear, shuffle and answer, unadjusted $p_2$ values were 0.00235, 0.000122 and 0.1671. Holm over 42 tests gives 0.0611, 0.00388 and 1.000 (Appendix~\ref{app:precision}).
\end{minipage}
\end{table}

\paragraph{Replaying a fixed checkpoint.}
Under \texttt{gated\_mem}, Qwen3-VL-8B solved 90.1\% of its calibrated roster (Table~\ref{tab:main_pooled}). Replacing the logic slice with candidate math originals produced 163 solved checkpoints with 119 gate approvals. Only solved tasks entered replay, where we randomized branch order within each checkpoint and ran every branch fresh. Note that deduplication can leave an approved list unchanged.

\paragraph{Donor matching.}
Shuffle kept the 17 empty lists blank and matched the remaining lists one-to-one without self-matches. Mean length gaps were 4.46, 6.50, and 3.69 characters across 70 main math, 24 candidate math, and 52 Code lists, respectively. Task hashes uniquely identify all 94 math donors; length and logged token counts narrow Code ambiguity to two recipients (Appendix~\ref{app:dependence}).

\paragraph{Solution-cache control.}
Only the answer branch receives the prior solution directly. Among the 58 accepted programs, 98.3\% passed size-limited tests and 82.8\% passed the full suite. We extracted the last fenced \texttt{python} block from the first accepted response, trimmed outer whitespace, and truncated the formatted note to 3,800 characters (leaving 3,725 code characters after the 75-character label and fence in the eight truncated notes). With complete code, the answer branch retained 82.0\% of tasks (versus 86.0\% source passing and 44.0\% with kept notes, gaining 19 tasks over keep with zero losses); with truncated code, it retained 37.5\% (versus 62.5\% source passing and 12.5\% with kept notes). Every 5/5 success in any branch came from a task whose original program passed the full suite, though complete and truncated groups may differ in intrinsic difficulty.

\paragraph{Original-task results.}
Across all 163 solved originals (Table~\ref{tab:v4_controls}a), kept notes led both cleared memory and length-matched shuffled notes; linked-component resampling across 55 connected components preserves both the direction and width of the task-level 95\% bootstrap intervals (Table~\ref{tab:blocks}, Appendix~\ref{app:dependence}). On Code, Holm $p_2$ values were 0.0022 and 0.0052 over four tests (0.0036 and 0.0103 over 12); across all 105 math originals, they were 0.0012 and 0.00065 over 20 tests.

Overall, the answer branch outperformed kept notes by 10.43~pp (unadjusted $p_2=0.0300$, Holm $0.0901$ over nine tests and $0.6006$ over 42), but this aggregate masks an opposite domain split (Table~\ref{tab:v4_controls}a, Table~\ref{tab:states}): the answer branch dominated on Code (four-test Holm $p_2=2.3\times10^{-5}$; four of its 22 wins over keep also passed under clear, shuffle, or both), yet trailed kept notes on math originals (unadjusted $p_2=0.597$).

Stratifying by saved state clarifies this pattern (Table~\ref{tab:states}). On the 17 empty states, keep, clear, and shuffle received identical blank inputs yet varied slightly due to sampling, whereas the answer branch retained 58.8\%. On the 146 nonempty states, kept notes retained 47.3\% versus 23.3\% cleared and 24.0\% shuffled; the answer branch retained 54.8\% overall (unadjusted $p_2=0.1439$ against keep), gaining 16 Code tasks (73.1\% versus 42.3\%) while losing five math tasks (44.7\% versus 50.0\%). Restricting to the 46 programming tasks with both complete code and nonempty notes widened the Code gap further (80.4\% versus 45.7\%, 16 gains and zero losses). We did not test domain interactions.

\paragraph{Recovery after initial failure.}
Qwen3-VL-8B recovered on 83.5\% of its 79 initial failures within ten rounds (Table~\ref{tab:states}). Kept notes retained 27.3\% of recoveries (22.8\% counting unsolved failures as zero), spanning 27.8\% of main math, 0.0\% of candidate math, and 33.3\% of Code recoveries. Of the 18 retained recoveries, 13 failed under both clear and shuffle; the answer branch also retained eight of those 13, leaving five unique to kept notes (Appendix~\ref{app:trace}). Splitting by gate outcome, kept notes retained 41.0\% of the 39 recoveries with approved updates (versus 10.3\% clear, 7.7\% shuffle, and 51.3\% answer) compared with 7.4\% of the 27 recoveries holding failure notes alone (versus 3.7\% clear or shuffle and 18.5\% answer). Because gate approval can correlate with task ease, checkpoint replay cannot isolate the gate itself from task difficulty.

\paragraph{Variants at the same checkpoints.}
On paired variants (Table~\ref{tab:v4_controls}a), the answer branch lagged sharply behind kept notes on both candidate and structural pairs (keep versus answer on candidate variants: $p_2=0.0215$, Holm $0.0859$ over four tests and $0.3008$ over 20). Meanwhile, conservative 95\% paired intervals for keep versus clear on both variant sets span both benefit and harm (Appendices~\ref{app:precision}--\ref{app:dependence}).

% tab:v5_cross_model_replay appears as Main Body Table 1

\paragraph{Cross-model and cross-family replay replication.}
Repeating the identical randomized, length-matched four-branch replay on Phi-4-mini and Qwen4-35B-A3B tests whether Qwen3-VL-8B's checkpoint findings generalize across model family, parameter scale, and dense versus MoE architecture (Table~\ref{tab:v5_cross_model_replay}; Appendix~\ref{app:v4_provenance} reports exact donor gaps, runtime hashes, and Holm adjustments). Across all solved Qwen4-35B-A3B originals, kept notes replicated the advantage over length-matched shuffled notes after nine-test Holm correction ($+14.49$~pp, component CI $[5.19,23.61]$~pp, Holm $p_2=0.0200$), while the positive margin over cleared memory sat slightly above threshold ($+13.04$~pp, component CI $[4.93,21.01]$~pp, Holm $p_2=0.0669$). On Qwen4-35B-A3B's 121 nonempty states, kept notes also beat shuffled notes after Holm correction (43.0\% versus 28.9\%, nine-test Holm $p_2=0.0479$). On the 56 tasks Qwen4-35B-A3B recovered after an initial failure (out of 76), kept notes retained 28.6\% versus 10.7\% cleared ($14/4$, $p_2=0.0309$) and 12.5\% shuffled ($11/2$, $p_2=0.0225$); gains concentrated in approved updates (41.9\% versus 12.9\% clear and 16.1\% shuffle, $n=31$) rather than failure-only lists (12.0\% versus 8.0\%, $n=25$).

On its calibrated roster, Phi-4-mini diverges sharply from the two Qwen models---a contrast that Section~\ref{sec:ext_mem_v6} examines on common solves without isolating authorship or execution capacity. Across all solved Phi-4-mini originals (Table~\ref{tab:v5_cross_model_replay}a), kept notes showed small, non-significant margins over cleared memory ($+6.29$~pp, component CI $[-0.54,12.85]$~pp, nine-test Holm $p_2=0.3538$) and length-matched shuffled notes ($+3.43$~pp, component CI $[-2.29,8.89]$~pp, nine-test Holm $p_2=0.5781$). Notably, moving from historical sequential replay (Table~\ref{tab:forks}) to fresh randomized length-matched replay (Table~\ref{tab:v5_cross_model_replay}a)---which changes trial order and resampling alongside length matching---narrowed Phi-4-mini's candidate-pair keep-versus-shuffle gap to non-significance, although kept notes still exceeded cleared memory on that slice. Among Phi-4-mini's 86 recovered tasks (out of 117 initial failures), kept notes retained 10.5\% overall versus 3.5\% cleared and 5.8\% shuffled (both non-significant); approved-update recoveries reached 20.9\% versus 7.0\% shuffled ($6/0$, unadjusted $p_2=0.0313$, $n=43$), whereas failure-only recoveries retained 0.0\% ($n=43$).

By contrast, the programming answer-branch advantage replicated directionally across all three models under fresh full-suite verification (Tables~\ref{tab:v4_controls}a and~\ref{tab:v5_cross_model_replay}): on Code, the answer branch beat kept notes by 67.44~pp on Phi-4-mini (four-test Holm $p_2=1.2\times10^{-7}$; 91.6\% (197/215) exact code matches, 93.0\% (40/43) source programs passing full suite, zero truncated), by 36.21~pp on Qwen3-VL-8B (four-test Holm $p_2=2.3\times10^{-5}$), and by 17.54~pp on Qwen4-35B-A3B (unadjusted $p_2=0.0309$, four-test Holm $p_2=0.1235$; 41.1\% (117/285) exact code matches, 96.5\% (55/57) source programs passing full suite, zero truncated). On math originals, the answer branch trailed kept notes on Phi-4-mini and Qwen3-VL-8B and edged modestly higher without reaching significance on Qwen4-35B-A3B (Tables~\ref{tab:v4_controls}a and~\ref{tab:v5_cross_model_replay}). On paired math variants, the answer branch was at or below keep in all six displayed calibrated model--slice cells, and transfer remained low-power overall: Qwen4-35B-A3B showed opposite unadjusted directions on structural (trailing shuffle) and candidate (leading shuffle, 20-test Holm $0.625$) pairs, while Phi-4-mini stayed flat across both variant sets.

\paragraph{Recalibration and longer search.}
In recalibrated Qwen3-VL-8B screening (B2b, 25 of 75 tasks shared with the original math set; Table~\ref{tab:v4_controls}b), both memory policies doubled retention over \texttt{raw}, and procedural memory lifted hard-variant transfer (six-test Holm $p_1=0.0226$, $p_2=0.0452$; eight gains and zero losses). Recalibrated Phi-4-mini screening (B1, 29 of 44 pairs shared with the original 66) yielded no significant policy gain; across 36 gated checkpoints, keep--clear on originals (25.0\% versus 8.3\%) and keep--shuffle on variants (36.1\% versus 16.7\%) gave eight-test Holm $p_1=0.1250$ and $0.2290$. Neither recalibration is an independent holdout. Finally, extending stateless Qwen3-VL-8B search to 16 rounds (B3.2) solved 94.2\% of main math and 96.4\% of candidate originals, yet still trailed historical memory policies on candidate originals (nine-test Holm $p_2=0.0352$ procedural, $0.0508$ gated) while consuming roughly comparable total tokens (Table~\ref{tab:v4_controls}b, Table~\ref{tab:cost_rawdump}b).

\FloatBarrier

\subsection{Unified Three-Model Transfer, Rewritten and Scrubbed Variants, and Blind Leakage Meter}
\label{app:v6_details}

\subsubsection{External-Memory Adaptation, Retrieval, Update, and Call-Counting Specification}
\label{sec:v6_ext_mem_spec}

All external-memory baselines in Table~\ref{tab:v6_ext_mem} run inside \texttt{run\_v6\_route\_b.py} on \texttt{shared120} (40 tasks/domain; SHA prefix \texttt{6d457edcc8d046d4}, nesting all 60 \texttt{shared60} tasks) with offline warm-up for ExpeL and A-MEM on \texttt{warmup60\_disjoint} (20 tasks/domain; SHA prefix \texttt{936632ca84b1de0b}, zero overlap with \texttt{shared120}; seed \texttt{20261031}). The shared solver uses $T{=}0.7$, $\text{top\_p}{=}0.95$, \texttt{max\_tokens}${=}2{,}048$, and up to 10 rounds (\texttt{raw} clears history every round; all memory policies include failed-round history), injecting nonempty memory under the heading \texttt{"Reusable memory/notes from prior runs:"} before history and problem text; auxiliary distillation and note-writing calls use $T{=}0.3$. At first verified pass, $\mu^\star$ freezes and five empty-history cold repeats run. Crucially, offline warm-up tokens are measured and amortized into Table~\ref{tab:v6_ext_mem} (also listed in Table~\ref{tab:app_ext_mem_spec}b), whereas offline warm-up API calls are \emph{excluded} from the \texttt{shared120} per-task call totals (\texttt{s/r/a/Total}). Incremental probe calls equal $2m\,n_{\rm sol}/120$ per task; probe token columns (\texttt{Est.\ k}) are \emph{estimates} computed with final-step rounding from archived repeat-token summaries ($2m\,T_{\rm repeat}/(5{\cdot}120{\cdot}1000)$) rather than newly measured runs (unarchived raw repeat totals are bounded only to rounding intervals, not guessed). The $+16.0\%$--$+45.9\%$ ($m{=}2$) range covers the eight memory arms (four policies $\times$ two models), whereas \texttt{raw} rows show hypothetical probe counts (up to $+49.2\%$) with no \texttt{PO}$_2$ projection; \texttt{E2E} $\passk{3}$ is empirically measured on all 120 tasks (unsolved $=0$), whereas \texttt{Proj.\ PO}$_2$ arithmetically scales archived conditional \texttt{PO}$_2$ retention from \texttt{v7a1\_audit.json} by $n_{\rm sol}/120$.

\paragraph{Comparing projections on the same trials.}
For both replay columns in Table~\ref{tab:app_ext_mem_spec}b we weight the conditional 3/3 rate by the same solved fraction. For Qwen4 ExpeL, the one-decimal rates in Table~\ref{tab:v7a_ebpca} give $101(65.0-61.7)/120\approx2.78$~pp. Using the archived two-decimal rates gives $101(65.03-61.68)/120\approx2.82$~pp. The empirical E2E column uses the original trajectory's five repeats, so subtracting it from the online projection mixes a change of trials with gating. The projected cost adds $4(101/120)$ calls per task, retaining the five evaluation calls per solve. This is a budget calculation for a hypothetical run with new probes. The audit itself partitions the five archived trials.

\begin{table}[htbp]
\centering
\caption{\textbf{External-memory implementations and calls per task.} (a) Search rules freeze at first success. (b) Search, repeat and auxiliary calls (s/r/a) exclude offline warm-up. Each probe block lists extra calls, relative increase and estimated extra tokens (k). Empirical E2E $\passk{3}$ uses the original run. Keep and PO$_2$ scale two rules on the same replay to all 120 tasks. $^\ddagger$Raw probe costs are hypothetical.}
\label{tab:app_ext_mem_spec}\smallskip
\footnotesize
\setlength{\tabcolsep}{3.0pt}
\renewcommand{\arraystretch}{1.08}
\resizebox{\textwidth}{!}{%
\begin{tabular}{@{}l p{0.19\linewidth}p{0.25\linewidth}p{0.26\linewidth}p{0.15\linewidth}@{}}
\toprule
\multicolumn{5}{l}{\textbf{(a) Adaptation, retrieval, update, and cap rules (frozen during Phase~2 cold starts)}}\\
\midrule
Policy & Warm-up pool & Retrieval at \texttt{shared120} & Online update rule & Budget / cap \\
\midrule
\texttt{raw} & None & None (history cleared) & None & 0 aux calls \\
\texttt{proc\_mem} & None & Task-scoped list $L$ & Pitfall on fail + recipe on first pass & 360/entry; 600 tot \\
Reflexion & None & Last 3 reflections & Reflection (\texttt{max\_tokens}${=}160$) only on fail & $\le$300 chars each \\
ExpeL & \texttt{warmup60\_disjoint} (6-rd) & Top-2 TF-IDF episodes (excl.\ self) + $\le$8 domain rules & Frozen during \texttt{shared120} (no online edits) & 1,400 chars; 0 aux \\
A-MEM & \texttt{warmup60\_disjoint} graph & Top-2 TF-IDF + 1-hop link ($\le$3) + online overlay & Episode note (\texttt{max\_tokens}${=}180$) every rd (fail/pass) & 1,400 chars total \\
\bottomrule
\end{tabular}%
}
\par\medskip
\resizebox{\textwidth}{!}{%
\begin{tabular}{@{}l l r rrrr rrr rrr rrr r@{}}
\toprule
\multicolumn{7}{l}{\textbf{(b) Calls per task}} & \multicolumn{3}{c}{$m{=}1$} & \multicolumn{3}{c}{$m{=}2$} & Observed & \multicolumn{2}{c}{Projected} & Warm-up\\
\midrule
Model & Policy & Sol. & s & r & a & Total & Add & \% & Est.\ k & Add & \% & Est.\ k & E2E & Keep & PO$_2$ & Tokens\\
\midrule
Qwen4 & \texttt{raw}$^\ddagger$ & 105 & 2.73 & 4.38 & 0.00 &  7.11 & 1.75 & $+24.6$ & 2.08 & 3.50 & $+49.2$ & 4.16 & 55.0\% & --- & ---    & 0 \\
Qwen4 & \texttt{proc\_mem}& 102 & 2.90 & 4.25 & 2.90 & 10.05 & 1.70 & $+16.9$ & 1.98 & 3.40 & $+33.8$ & 3.95 & 53.3\% & 53.6\% & 52.8\% & 0 \\
Qwen4 & Reflexion         & 102 & 3.21 & 4.25 & 2.36 &  9.82 & 1.70 & $+17.3$ & 1.89 & 3.40 & $+34.6$ & 3.77 & 51.9\% & 54.7\% & 53.0\% & 0 \\
Qwen4 & ExpeL             & 101 & 3.12 & 4.21 & 0.00 &  7.33 & 1.68 & $+23.0$ & 2.36 & 3.37 & $+45.9$ & 4.71 & 45.4\% & 51.9\% & 54.7\% & 267,585 \\
Qwen4 & A-MEM             &  99 & 3.20 & 4.12 & 3.20 & 10.53 & 1.65 & $+15.7$ & 2.27 & 3.30 & $+31.4$ & 4.53 & 52.6\% & 52.6\% & 56.2\% & 286,169 \\
\midrule
Qwen3 & \texttt{raw}$^\ddagger$ &  69 & 5.38 & 2.88 & 0.00 &  8.25 & 1.15 & $+13.9$ & 1.24 & 2.30 & $+27.9$ & 2.48 & 32.5\% & --- & ---    & 0 \\
Qwen3 & \texttt{proc\_mem}&  66 & 5.28 & 2.75 & 5.28 & 13.30 & 1.10 & $+8.3$  & 1.15 & 2.20 & $+16.5$ & 2.30 & 35.9\% & 35.2\% & 35.4\% & 0 \\
Qwen3 & Reflexion         &  64 & 5.44 & 2.67 & 4.91 & 13.02 & 1.07 & $+8.2$  & 1.17 & 2.13 & $+16.4$ & 2.33 & 32.6\% & 33.7\% & 31.4\% & 0 \\
Qwen3 & ExpeL             &  62 & 5.61 & 2.58 & 0.00 &  8.19 & 1.03 & $+12.6$ & 1.37 & 2.07 & $+25.2$ & 2.74 & 30.5\% & 31.7\% & 31.0\% & 332,519 \\
Qwen3 & A-MEM             &  64 & 5.34 & 2.67 & 5.34 & 13.35 & 1.07 & $+8.0$  & 1.22 & 2.13 & $+16.0$ & 2.45 & 34.4\% & 34.4\% & 36.2\% & 360,106 \\
\bottomrule
\end{tabular}%
}
\end{table}

\subsubsection{Unified Three-Model Comparison and Cross-Model Note Transfer}
\label{sec:v6_transfer}

To examine the gap between Phi-4-mini and the two Qwen models observed on separate rosters (Table~\ref{tab:v5_cross_model_replay}), we run Phi-4-mini under the identical \texttt{vLLM bfloat16} backend and full-suite verifier on \texttt{shared120}, align exact common-solved intersections across all three models, and test \emph{cross-model note transfer}: holding each recipient's model weights fixed on mutually solved tasks, we compare \texttt{clear}, length-matched \texttt{shuffle\_qwen4}, and \texttt{keep\_qwen4} (Qwen4-35B-A3B's own saved \texttt{proc\_mem} notes; Table~\ref{tab:v6_transfer}, Figure~\ref{fig:fig6_ext_mem}b).

\begin{table}[htbp]
\centering
\caption{\textbf{On shared solves, matched and shuffled Qwen4 notes differ directionally for both recipients.} Top: unified \texttt{vLLM bfloat16} \texttt{shared120} outcomes and exact intersections using each model's own \texttt{proc\_mem} checkpoints. Bottom: randomized three-arm cross-model transfer feeding Qwen4-35B-A3B's \texttt{proc\_mem} notes into weaker recipients on mutually solved tasks (two-test Holm $p_2$ adjusts \texttt{keep\_qwen4} vs.\ \texttt{clear} and \texttt{shuffle\_qwen4}).}
\label{tab:v6_transfer}\smallskip
\footnotesize
\setlength{\tabcolsep}{4.0pt}
\renewcommand{\arraystretch}{1.10}
\resizebox{\textwidth}{!}{%
\begin{tabular}{@{}l r rrrr rr r@{}}
\toprule
\multicolumn{9}{l}{\textbf{(a) Unified \texttt{shared120} endpoints and exact common-solved intersections (own notes)}}\\
\midrule
Cohort / Model & $n$ & Clr (\%) & Shf (\%) & Keep (\%) & Ans (\%) & Raw E2E, $n$ (\%) & Proc E2E, $n$ (\%) & Note \\
\midrule
Phi-4-mini (all solved)    &  38 & 13.2 &  7.9 & 18.4 & 44.7 &  5 (4.2\%) &  9 (7.5\%) & Code Ans 93.3\%\\
Qwen3-VL-8B (all solved)   &  66 & 50.0 & 50.0 & 57.6 & 75.8 & 35 (29.2\%)& 38 (31.7\%)& Code Ans 90.0\%\\
Qwen4-35B-A3B (all solved) & 102 & 50.0 & 50.0 & 57.8 & 72.5 & 60 (50.0\%)& 58 (48.3\%)& Code Ans 93.8\%\\
\addlinespace[2pt]
3-way: Phi-4-mini          &  34 & 14.7 &  8.8 & 20.6 & 50.0 & \multicolumn{3}{l}{K$-$S $+11.8$ pp ($p_2{=}0.125$); A$-$K $+29.4$ pp ($p_2{=}0.0063$)}\\
3-way: Qwen3-VL-8B         &  34 & 70.6 & 73.5 & 73.5 & 91.2 & \multicolumn{3}{l}{K$-$S $+0.0$ pp ($p_2{=}1.000$); A$-$K $+17.7$ pp ($p_2{=}0.0703$)}\\
3-way: Qwen4-35B-A3B       &  34 & 82.4 & 85.3 & 85.3 & 94.1 & \multicolumn{3}{l}{K$-$S $+0.0$ pp ($p_2{=}1.000$); A$-$K $+8.8$ pp ($p_2{=}0.4531$)}\\
\bottomrule
\end{tabular}%
}
\par\medskip
\resizebox{\textwidth}{!}{%
\begin{tabular}{@{}l r rrr rr r@{}}
\toprule
\multicolumn{8}{l}{\textbf{(b) Cross-model note transfer: Qwen4-35B-A3B's \texttt{proc\_mem} notes $\to$ weaker recipients}}\\
\midrule
Recipient (slice) & $n$ & Clr (\%) & Shf$_{\rm Q4}$ (\%) & Keep$_{\rm Q4}$ (\%) & K$_{\rm Q4}-$Clr, pp ($p_{\rm Holm}$) & K$_{\rm Q4}-$Shf$_{\rm Q4}$, pp ($p_{\rm Holm}$) & 95\% CI (K$-$S, pp)\\
\midrule
Phi-4-mini $\leftarrow$ Qwen4  & 37 &  8.1 & 10.8 & 21.6 & $+13.5$ (0.250) & $+10.8$ (0.250) & $[0.0, 24.3]$\\
Qwen3-VL-8B $\leftarrow$ Qwen4 & 66 & 48.5 & 47.0 & 60.6 & $+12.1$ (0.127) & $+13.6$ (0.127) & $[1.5, 25.8]$\\
\bottomrule
\end{tabular}%
}
\end{table}

On three-way common solves, both Qwen models have substantially higher clear rates than Phi, leaving less headroom. The recipient comparisons in Table~\ref{tab:v6_transfer}b instead use pairwise intersections. Qwen3 has 14 gains and five losses against shuffled Qwen4 notes (unadjusted $p_2=0.0636$), with a larger contrast in Math. Phi has five gains and one loss ($p_2=0.2188$). Neither clears two-test Holm correction. Both arms use Qwen4 as author. Differences in recipient performance, task mix and headroom remain possible explanations for the cross-model pattern. For context, the recipients' separate own-note runs on these pairwise intersections give keep/shuffle rates of 18.9/8.1\% for Phi and 57.6/50.0\% for Qwen3. Comparing these rates with the three-arm transfer runs would also change the replay trials.

\subsubsection{Rewritten and Scrubbed Variant Replay and Blind Leakage Meter (\texttt{variant\_cohort\_227})}
\label{sec:v6_variant_leakage}

To raise variant-transfer power and test whether subtle answer literals drive retained gains, we assemble \texttt{variant\_cohort\_227}: 117 sealed-disjoint MATH-Perturb pairs (excluding 29 sealed-holdout overlaps), 50 unique-template GSM-Symbolic P2 pairs (one clean task per template), and 60 ZebraLogic twin pairs (15 each of $2{\times}5$, $3{\times}3$, $3{\times}4$, $3{\times}5$). After \texttt{proc\_mem} search, every solved checkpoint adds a fifth arm, \texttt{abstract\_keep}: a temperature-0.0 rewrite instructed to contain only general procedural steps, passed through a programmatic scrubber that strips all multi-digit integers, fractions, single-digit math targets, and ZebraLogic entity strings (achieving $220/220$ and $154/154$ notes with zero detector hits on Qwen4-35B-A3B and Qwen3-VL-8B). All five arms run in randomized order on both originals ($5/5$) and paired variants ($3/3$). We also apply a \textbf{Blind Note-Only Answer-Recovery Meter} (temperature $0.0$, note only with \emph{no} problem statement) to \texttt{abstract\_keep}, \texttt{keep}, and \texttt{answer\_cache}, plus all Study~1 memory lists.

\begin{table}[htbp]
\centering
\caption{\textbf{Rewritten and scrubbed Qwen4 notes show an unadjusted original math advantage over shuffle. The corresponding variant contrast is inconclusive.} Rates are percentages, differences are pp. Perturb denotes MATH-Perturb and GSM denotes GSM-Symbolic. A, S and K denote abstract (rewritten and scrubbed), shuffle and keep. Parentheses give unadjusted two-sided $p_2$ followed, where shown, by Holm $p$ for variant 3/3 (20 tests per model, four contrasts across five slices). Donor matching uses original keep lengths (mean gaps 0.373 and 1.545 characters for Qwen4 and Qwen3).}
\label{tab:v6_variant_leakage}\smallskip
\footnotesize
\setlength{\tabcolsep}{2.7pt}
\renewcommand{\arraystretch}{1.08}

\begin{tabular}{@{}l r rrrrr rrrr@{}}
\toprule
\multicolumn{2}{l}{Slice and $n$} & Clr & Shf & Abs & Keep & Ans & A$-$S & K$-$A & K$-$S & Ans$-$K\\
\midrule
\multicolumn{11}{l}{\textbf{(a) Original-task replay ($5/5$, unadjusted $p_2$)}}\\
Q4, All       & 220 & 70.9 & 69.5 & 75.5 & 73.2 & 82.3 & $+5.9$ (0.105) & $-2.3$ (0.560) & $+3.6$ (0.291) & $+9.1$ (0.0091)\\
Q4, Math      & 160 & 79.4 & 76.9 & 86.2 & 85.6 & 87.5 & $+9.4$ (0.011) & $-0.6$ (1.000) & $+8.8$ (0.013) & $+1.9$ (0.678)\\
Q4, Perturb     & 110 & 77.3 & 76.4 & 85.5 & 82.7 & 82.7 & $+9.1$ (0.021) & $-2.7$ (0.629) & $+6.4$ (0.143) & $+0.0$ (1.000)\\
Q4, GSM P2    &  50 & 84.0 & 78.0 & 88.0 & 92.0 & 98.0 & $+10.0$ (0.302)& $+4.0$ (0.727) & $+14.0$ (0.065)& $+6.0$ (0.375)\\
Q4, Logic      &  60 & 48.3 & 50.0 & 46.7 & 40.0 & 68.3 & $-3.3$ (0.839) & $-6.7$ (0.523) & $-10.0$ (0.210)& $+28.3$ (0.0033)\\
Q3, All       & 154 & 69.5 & 67.5 & 68.2 & 70.8 & 76.6 & $+0.7$ (1.000) & $+2.6$ (0.541) & $+3.2$ (0.424) & $+5.8$ (0.150)\\
\midrule
\multicolumn{11}{l}{\textbf{(b) Paired-variant replay ($3/3$, 20-test Holm $p_{\rm H}$ per model)}}\\
Q4, All       & 220 & 69.5 & 67.3 & 68.6 & 65.0 & 48.6 & $+1.4$ (0.775/1.000) & $-3.6$ (0.341) & $-2.3$ (0.597/1.000) & $-16.4$ ($<$0.001/0.001)\\
Q4, Math      & 160 & 75.6 & 75.0 & 71.2 & 71.9 & 48.8 & $-3.8$ (0.377/1.000) & $+0.6$ (1.000) & $-3.1$ (0.487/1.000) & $-23.1$ ($<$0.001/$<$0.001)\\
Q4, Perturb     & 110 & 72.7 & 66.4 & 65.5 & 63.6 & 44.5 & $-0.9$ (1.000/1.000) & $-1.8$ (0.845) & $-2.7$ (0.701/1.000) & $-19.1$ (0.001/0.018)\\
Q4, GSM P2    &  50 & 82.0 & 94.0 & 84.0 & 90.0 & 58.0 & $-10.0$ (0.125/1.000)& $+6.0$ (0.508) & $-4.0$ (0.688/1.000) & $-32.0$ ($<$0.001/0.007)\\
Q4, Logic      &  60 & 53.3 & 46.7 & 61.7 & 46.7 & 48.3 & $+15.0$ (0.049/0.785)& $-15.0$ (0.064)& $+0.0$ (1.000/1.000) & $+1.7$ (1.000/1.000)\\
Q3, All       & 154 & 52.0 & 54.5 & 56.5 & 57.1 & 17.5 & $+1.9$ (0.664/1.000) & $+0.7$ (1.000) & $+2.6$ (0.541/1.000) & $-39.6$ ($<$0.001/$<$0.001)\\
Q3, Perturb     & 101 & 42.6 & 46.5 & 49.5 & 46.5 &  9.9 & $+3.0$ (0.607/1.000) & $-3.0$ (0.629) & $+0.0$ (1.000/1.000) & $-36.6$ ($<$0.001/$<$0.001)\\
Q3, GSM P2    &  48 & 75.0 & 75.0 & 75.0 & 83.3 & 33.3 & $+0.0$ (1.000/1.000) & $+8.3$ (0.125) & $+8.3$ (0.289/1.000) & $-50.0$ ($<$0.001/$<$0.001)\\
\midrule
\multicolumn{11}{l}{\textbf{(c) Blind Note-Only Leakage Meter (nonempty notes, zero problem statement)}}\\
\multicolumn{11}{l}{Qwen4 ($n{=}220$) \quad Rewrite 1.8\% ($4/220$) \quad Keep 1.8\% ($4/220$) \quad Answer 99.5\% ($219/220$)}\\
\multicolumn{11}{l}{Qwen3 ($n{=}154$) \quad Rewrite 0.0\% ($0/154$) \quad Keep 4.5\% ($7/154$) \quad Answer 100.0\% ($154/154$)}\\
\multicolumn{11}{l}{Literal hits (Rewrite/Keep/Answer, \%): Q4 0/1.8/98.2, Q3 0/4.5/98.1. Rewrite numeric and entity hits average zero.}\\
\bottomrule
\end{tabular}%

\end{table}

\begin{figure}[htbp]
    \centering
    \includegraphics[width=\linewidth]{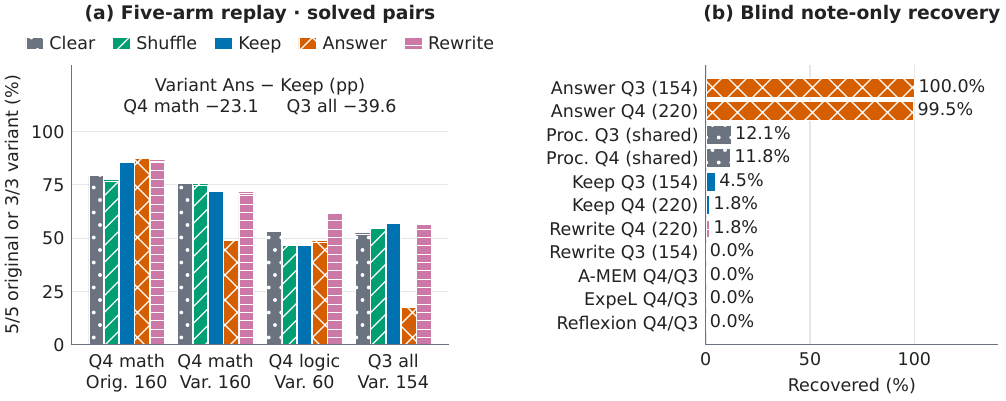}
    \caption{\textbf{Zero detector hits coexist with nonzero blind recovery.} (a) Ans minus Keep compares variant 3/3 on Qwen4 math and Qwen3 all-domain solves, respectively. (b) A single greedy probe receives the nonempty note alone. Shared rows use \texttt{shared120}, other keep and rewrite rows use solved pairs (Tables~\ref{tab:v6_ext_mem} and~\ref{tab:v6_variant_leakage}).}
    \label{fig:fig7_variant_leakage}
\end{figure}

On Qwen4 math, the rewritten arm gains 23 original 5/5 outcomes and loses eight against shuffle (unadjusted exact $p_2=0.0107$). This comparison changes note generation and cleaning together. Shuffle uses another task's ordinary keep note, matched in length to the original keep note. It does not match the rewritten length by construction. A comparison with keep does not establish equivalence. The detector misses possible symbolic hints, spelled numbers and answers recoverable with the problem statement. The exploratory Qwen4 logic advantage on variants (13 gains, four losses) does not survive Holm correction. Few Qwen3 logic solves limit replication.

\paragraph{Qwen4-35B-A3B math comparison scope (v5 vs.\ \texttt{variant\_cohort\_227}).}
The calibrated and uncalibrated samples in Table~\ref{tab:app_q4_math_design} answer different questions. In v6 the greedy rewrite precedes removal of \texttt{ANSWER:} lines, JSON grids, fenced code, fractions, multi-digit integers, single-digit math gold and logic entities. The blind probe uses $T{=}0$, top-$p=1$, and at most 256 tokens for math or logic and 1,024 for Code. Its recovery rate is separate from replay accuracy.

\paragraph{Inference for the additive contrast.}
The estimand motivates $k{=}1$. We highlight the pooled solved Qwen4 math rewrite because it combines both math sources under the same treatment in the larger solved math sample. This is a retrospective focus. Table~\ref{tab:v7a_qcb} reports nominal tests across arms, models and overlapping slices. Restricting Holm to just the two highlighted controls would give $p=0.0403$ for both using the six-decimal test results. Using all 26 displayed $k{=}1$ contrasts in Table~\ref{tab:v7a_qcb} instead gives 0.641 against shuffle and 0.383 against clear. Neither family was designated in advance. These sensitivity calculations illustrate how the choice of family changes the inference. The 20-test adjustment in Table~\ref{tab:v6_variant_leakage} applies only to binary variant outcomes.

For Qwen4 we verified every shuffled donor ID against both replay targets. Matching the ordinary keep notes over the joint math and logic roster yields 107 two-cycles and two three-cycles. No donor repeats, but outcomes within a cycle may be dependent. We formed components before restricting to math, then drew 81 math-bearing components with replacement 10,000 times (NumPy PCG64, seed 20261031). Each draw averages all included math contrasts, weighting by eligible tasks, with 79 components contributing two math tasks each and two contributing one. Percentiles condition on the observed mapping and assume independence across components. The clear contrast uses no donor and provides a check without shuffle interference. Its grouped interval applies the same partition solely for comparison.

\begin{table}[!htb]
\centering
\caption{\textbf{Qwen4-35B-A3B math design comparison: calibrated v5 replay versus uncalibrated \texttt{variant\_cohort\_227}.} Calibrated v5 paired $5/5$ / $3/3$ replay, uncalibrated v6 per-trial $\Delta_{\mathrm{QCB}}^{(1)}$ (Table~\ref{tab:v7a_qcb}), and blind recovery / scrubber hit metrics are distinct estimators. Sources: \texttt{v5\_cross\_model\_replay\_summary.json}, \texttt{v6\_cohorts\_manifest.json}, \texttt{v6\_route\_b\_summary.json}, and \texttt{v7a1\_r2\_stats.json}.}
\label{tab:app_q4_math_design}\smallskip
\footnotesize
\setlength{\tabcolsep}{4pt}
\renewcommand{\arraystretch}{1.10}
\resizebox{\textwidth}{!}{%
\begin{tabular}{@{}p{0.18\linewidth}p{0.39\linewidth}p{0.39\linewidth}@{}}
\toprule
Dimension & Calibrated v5 Qwen4 math & \texttt{variant\_cohort\_227} (v6) Qwen4 math \\
\midrule
Paired indexing & Composite key \texttt{domain:task\_id} (\texttt{compute\_v7a1\_r2\_stats.py}) & Direct pair IDs across 167 math + 60 logic pairs \\
Selection \& solved $n$ & Calibrated 85 main + 9 candidate (per \texttt{costs.csv}/\texttt{transfer.csv}; E2E not convertible to replay) $\to$ 72+9=81 orig.\ (5/5), 20+9=29 var.\ (3/3; distinct from Table~\ref{tab:v7a_qcb} $\mathrm{pass}^1$) & Uncalibrated: 117 MATH-Perturb (excl.\ 29 sealed) + 50 GSM-Symb.\ P2 (excl.\ 87 flagged/non-GSM \texttt{math\_iso\_slice} items; separate flagged-math union $=91$) + 60 twins (\texttt{twin.gold}$\ne$\texttt{orig.gold}); solved 110+50=160 math, 60 logic \\
Donor reuse \& pooling & Within-slice 1-to-1 derangements (0 reuse; 0.00 char gap on 62/9 nonempty lists; word gaps 8.03/3.33) & Exact 1D 2/3-cycle DP pooled over all 220 math+logic pairs (0 reuse; 0.373 mean, 41 max char gap; two math recipients with logic donors and two logic recipients with math donors) \\
Clustering \& CIs & Linked-component 10,000-draw bootstrap (\texttt{ci95\_component\_pp}, distinct from \texttt{ci95\_task\_pp}): \texttt{math\_orig} ($n{=}72$, 40 comp.) K$-$C $+8.33$ $[-3.85,20.29]$, K$-$S $+13.89$ $[1.32,26.76]$; \texttt{all\_math\_orig} ($n{=}81$, 44 comp.) K$-$C $+9.88$ $[-1.22,20.99]$, K$-$S $+13.58$ $[1.20,26.74]$; \texttt{all\_orig} ($n{=}138$, 75 comp.) & Rewritten math, $k{=}1$ (pp). Against shuffle, $+4.88$, task CI $[0.46,9.54]$, cycle CI $[0.50,9.40]$. Against clear, $+4.83$, task CI $[0.79,8.83]$, same grouping $[0.90,9.11]$. All are unadjusted 95\% percentile intervals. \\
Blind meter \& scrubber & Not run on v5 checkpoints & 1 greedy note-only call ($T{=}0.0$, distinct from replay and from scrubber hit metrics): \texttt{abstract\_keep} Math 2.5\% (4/160; scrubber 0.0\% lit., 0.000 num/ent), Logic 0.0\% (0/60), All 1.8\% (4/220); \texttt{keep} Math 2.5\% (4/160), Logic 0.0\% (0/60); \texttt{answer\_cache} Math 100.0\% (160/160), Logic 98.3\% (59/60), All 99.5\% (219/220) \\
\bottomrule
\end{tabular}%
}
\end{table}

\subsection{Difficulty Mixing and Statistical Power Notes}
\paragraph{Difficulty mixing and probe screening.}
Under \texttt{raw}, writing $q_x=1-(1-p_x)^R$ gives a solve-minus-retain gap of $q_x(1-p_x^K)$, which vanishes at both $p_x \to 0$ and $p_x \to 1$. Across tasks, the joint rate averages $q_x p_x^K$, so substituting a pooled success rate for individual $p_x$ values distorts the estimate. We therefore screen for mixed outcomes using five stateless probes. Even an easy task with $p=0.9$ passes this screen with probability $1-0.9^5-0.1^5=40.95\%$, so the screen still admits some easy tasks.

\paragraph{Paired exact tests and statistical power.}
Because tasks are paired across policies on fixed rosters, we evaluate binary retention differences with exact McNemar tests rather than asymptotic normal approximations. Under i.i.d.\ pairs with discordance $d=0.25$ and a true 15~pp gain, a one-sided test at $\alpha=0.0125$ (the first Holm cutoff for four tests) achieves 94.8\% power at $N=160$, whereas small subsets leave power too low to establish equivalence (Table~\ref{tab:power} and Appendix~\ref{app:precision} report full one-sided, two-sided, and family-corrected scenarios). Our paired bootstrap intervals resample 10,000 task draws and can degenerate when discordant counts are small.

\section{Protocol Amendment, Calibration Details, and Sealed Assets}
\label{app:protocol}

\paragraph{What the original protocol specified.}
Hashes verify file integrity but provide no independent timestamp. The original protocol specified the pooled $H_1$--$H_4$ rule and listed \texttt{qwen3\_8b}, \texttt{qwen4} and three models absent from the final grid (\texttt{qwen}, \texttt{gemma}, \texttt{qwen\_think}). We added Phi after amending the protocol to separate variant types. The six-model panel with Gemma-3-4B-IT is exploratory. Historical requests used no per-request seed. The observed server startup seed was zero.

\paragraph{How the original rosters were frozen.}
For each model and domain, we initialized Python's \texttt{random.Random} with seed 20261031. We sorted task IDs alphabetically before shuffling. For Math, we used the same generator to shuffle 146 IDs with hard variants and then 1,361 without. We appended the unpaired IDs to the paired IDs and scanned the first 500 entries. For Code, we shuffled the easy, medium, hard and residual lists in order. We cycled through the first three, skipping exhausted lists, then appended the residuals and scanned all 328 tasks. For Logic, we shuffled 600 IDs and scanned 450.

After probing, we reset the generator once per model and domain. We processed the low (one pass), middle (two or three) and high (four) bins in order. Within each bin, we sorted and shuffled IDs separately for Code and Logic. For Math, we repeated the paired-first procedure. We took up to 30 tasks per bin and sorted the combined roster (yielding 86 tasks for Qwen3 Math and 80 for Qwen4 Logic). The candidate and small logic slices included all qualifying tasks. The supplement reconstructs all nine main rosters from \texttt{revision/calibration.csv}. Appendix~\ref{app:shared} gives the shared panel rule.

\paragraph{Overlap and calibration counts.}
The 384 holdout problems share no normalized prompt with the main rosters or the candidate slice. The prompt-hash list lacks an upstream source digest. We verified the archived files by SHA-256.
\par\noindent{\small\texttt{mathhard/test.jsonl}\texttt{\phantom{0}}\quad\nolinkurl{34840b39a7a1143109b26710a5f6a3eff0f1d1f5817f8bdf67e615719a25ada3}\\
\texttt{math\_iso\_slice.jsonl}\quad\nolinkurl{950a33f1c064fe55618125c28ee2bf92bf2568208d49385d7ff7beeb0a4a4e70}}

\paragraph{Two screens for related math problems.}
The narrower check considered 58 Simple pairs from the test split of \textsc{MATH-Perturb}. For each original we compared the lowercased, whitespace-normalized text to holdout questions in the same subject. We flagged 22 IDs with a \texttt{SequenceMatcher} ratio of at least 0.90 and a lead of at least 0.12 over the next match. The resulting counts on the Phi, Qwen3 and Qwen4 rosters were 8, 7 and 2.

A broader audit flagged 50 of 1,507 IDs, including all 22 above. Scores averaged Jaccard and sequence similarity (range 0.7026 to 1). We used the archived flags because the original tokenization and threshold are unavailable. Matching IDs (\texttt{revision/family\_flags.csv}) adds 4, 2 and 2 exclusions, giving 12, 9 and 4 (Appendix~\ref{app:v4_provenance}). For Qwen3, the additional IDs are \texttt{mp-simple-569} and \texttt{mp-simple-759}. The 25 roster occurrences represent 21 distinct IDs among 209 in the union. The shared panel draws from the 188 unflagged math IDs. A similarity flag need not imply semantic identity.

\paragraph{Qwen3 recalibration (B2b).}
We removed the 50 flagged IDs and applied the same paired-first shuffle to the remaining 1,457 candidates (117 paired). We ran five new stateless probes per task in batches of 32 tasks, stopping once each bin had at least 25 qualifying tasks or the scan reached 400. At 352 tasks the bins held 24, 26 and 29. We stopped at 384 tasks with 90 qualifying (29 low, 28 middle, 33 high). Of the rest, 143 passed no probes and 151 passed all five. We reset the generator as above, shuffled paired and unpaired IDs separately and took 25 per bin, paired first. The 75 tasks included 6, 9 and 13 hard pairs by bin, giving the 28 variants in Table~\ref{tab:v4_controls}b.

\paragraph{Phi recalibration (B1).}
Of 137 candidate pairs, 23 shared a family with Phi's main roster, 17 had structural or reference concerns and six carried holdout similarity flags. Five pairs met two criteria each and are deducted once, yielding 41 exclusions. We ran five new probes on each of the remaining 96 and kept all 44 qualifying pairs (10, 22 and 12 by bin). See flags, probes and selections for both runs (\texttt{revision/recalibration.csv}).

\begin{center}
\small\setlength{\tabcolsep}{4.8pt}
\begin{tabular}{@{}l rrr rr@{}}
\toprule
Model & Math (500) & Code (328) & Logic (450) & Candidate (137) & Small logic (120) \\
\midrule
Phi-4-mini & $142\,[53,69,20]\to80$ & $60\,[23,26,11]\to60$ & $26\,[17,8,1]\to26$ & 66 & ---\\
Qwen3-VL-8B & $123\,[26,58,39]\to86$ & $62\,[19,23,20]\to62$ & $14\,[6,4,4]\to14$ & 28 & 11\\
Qwen4-35B-A3B & $138\,[25,55,58]\to85$ & $66\,[17,32,17]\to64$ & $151\,[20,59,72]\to80$ & 9 & ---\\
\bottomrule
\end{tabular}
\end{center}
\noindent \textbf{Original calibration.} Headers give scan sizes. Main domains show qualifying [low, middle, high] $\to$ selected. The last columns give selections. On Qwen3 small puzzles, 71 failed all probes and 38 passed all five. The corresponding counts for Qwen4 candidate originals were 22 and 106.

\section{Candidate Math Pairs and Sensitivity Analyses}
\label{app:math_iso_audit}

We defined the Strict subset by reviewing individual pairs and the Programmatic subset by dataset source. See \texttt{candidate\_sets.csv} and \texttt{candidate\_counts.csv} for all 19 rows.
\begin{table}[htbp]
\centering
\phantomsection\label{tab:math_iso_more}
\noindent\textbf{Table~\ref{tab:math_iso} (continued). Additional candidate subsets.}\par
\smallskip
\small
\setlength{\tabcolsep}{4pt}
\renewcommand{\arraystretch}{1.14}
\resizebox{\textwidth}{!}{%
\begin{tabular}{ll r rrrrrr r}
\toprule
Model & Subset & $n$ & Raw & Retry & Failure & Procedural & Gated & Cache & Direct \\
\midrule
\multirow{5}{*}{\textsc{Phi-4-mini}}
 & Programmatic & 29 & 4 / 6 & 2 / 6 & 2 / 8 & 3 / 7 & 9 / 4 & 1 / 6 & 6 \\
 & All excl. 1966-B1 & 65 & 9 / 12 & 8 / 13 & 8 / 18 & 9 / 12 & 17 / 11 & 6 / 12 & 12 \\
 & Strict excl. 1966-B1 & 54 & 8 / 11 & 6 / 11 & 7 / 16 & 9 / 9 & 16 / 10 & 5 / 10 & 11 \\
 & Prog. excl. 1966-B1 & 28 & 4 / 6 & 2 / 6 & 2 / 8 & 3 / 7 & 8 / 4 & 1 / 6 & 6 \\
 & Strict, filtered excl. 1966-B1 & 39 & 6 / 9 & 3 / 10 & 6 / 12 & 6 / 8 & 9 / 6 & 3 / 8 & 8 \\
\midrule
\multirow{4}{*}{\textsc{Qwen3-VL-8B}}
 & Programmatic & 19 & 6 / 4 & 3 / 8 & 5 / 6 & 10 / 8 & 11 / 10 & 9 / 5 & 5 \\
 & All excl. 1992-A2 & 27 & 9 / 8 & 5 / 14 & 6 / 10 & 14 / 13 & 15 / 15 & 14 / 6 & 11 \\
 & Strict excl. 1992-A2 & 23 & 8 / 7 & 4 / 12 & 6 / 9 & 12 / 12 & 12 / 13 & 11 / 6 & 9 \\
 & Prog. excl. 1992-A2 & 18 & 6 / 4 & 3 / 8 & 5 / 6 & 9 / 8 & 10 / 10 & 9 / 5 & 5 \\
\midrule
\multirow{2}{*}{\textsc{Qwen4-35B-A3B}}
 & Programmatic & 6 & 2 / 3 & 1 / 2 & 1 / 1 & 4 / 3 & 2 / 3 & 2 / 1 & 2 \\
 & Strict excl. 1992-A2 & 3 & 1 / 2 & 0 / 1 & 0 / 1 & 2 / 2 & 1 / 2 & 1 / 0 & 2 \\
\bottomrule
\end{tabular}%
}
\par\smallskip
\begin{minipage}{\linewidth}\footnotesize
Cells give original 5/5 and variant 3/3 counts out of $n$. Direct gives only the latter. Programmatic (Prog.) counts all GSM-Symbolic and Putnam-AXIOM pairs, including flagged pairs. Source counts are $26+3$ pairs for Phi, $13+6$ for Qwen3 and $1+5$ for Qwen4. Of these Programmatic pairs, 29 of 29 for Phi, 19 of 19 for Qwen3 and 4 of 6 for Qwen4 met the Strict criteria. Across all sources, the Strict totals were 55, 24 and 4. Qwen4's Strict subset excludes 1966-B1 (incorrect reference) and 2014-A4 (changed target). Phi's filtered rows omit 17 shared families.
\end{minipage}
\end{table}
\begin{itemize}
    \item \textbf{Incorrect reference answer.} Phi and Qwen4 both saw \texttt{math:putnam-1966-B1}. Scaling the enclosing square from side 1 to 46 multiplies the maximum sum of squared side lengths by $46^2$, giving $4\times46^2=8{,}464$. A square of side 45 alone gives $4\times45^2=8{,}100$, ruling out 184. Both models failed every variant trial under all six policies. Phi also failed under direct solving and all six historical forks. Only gated Phi and procedural Qwen4 retained the original. Without 1966-B1, Phi retained 13.8\% under raw and 26.2\% under gated memory on 65 pairs ($p_1=0.0384$), and 14.8\% and 29.6\% on 54 strict pairs ($p_1=0.0287$).
    \item \textbf{Ambiguous exponent.} In \texttt{math:putnam-1992-A2} (both Qwen sets), \texttt{\textasciicircum 19416} superscripts only the first digit. Without this pair, gated Qwen3 scored 55.6\% on both endpoints over 27 pairs (Table~\ref{tab:math_iso}, continued).
    \item \textbf{Phi-4-mini family overlap.} We screened against the two Qwen rosters before adding Phi. Phi shared 23 families with the pool and 17 with the 66 selected pairs. Separate directories prevented note sharing. The shared \texttt{mp-orig-} suffixes are 8, 256, 259, 270, 283, 325, 366, 497, 1213, 1219, 2110, 2176, 2414, 2422, 2684, 2685 and 3173. After exclusion we report raw-only/gated-only successes and unadjusted one-sided $p_1$ for improvement (counts in Table~\ref{tab:math_iso} and continued). On 49 pairs, originals gave ($4/8$, $p_1=0.1938$) and variants gave ($7/4$, $p_1=0.8867$). On 40 strict pairs, originals gave ($3/7$, $p_1=0.1719$). Excluding 1966-B1 left 39 pairs with originals at ($3/6$, $p_1=0.2539$). On both strict subsets, variants gave ($7/4$, $p_1=0.8867$).
    \item \textbf{Changes in problem structure or target quantity.} In \textsc{MATH-Perturb} Simple, the following IDs omit the prefix \texttt{mp-orig-}. The target changes from $\tan C$ to $\tan A$ (2180), $k$ to $k^2$ (2414), $m+n$ to $m\cdot n$ (2178), sum to maximum (509) or $p(1)+q(1)$ to $p(0)+q(0)$ (626). Other changes affect predicates or exclusions (741, 980), symmetry or pivot choice (2185, 974, 2196), category or root multiplicity (1961, 2188, 1219) and the output ($+1$ on 2439 for Qwen4). In \texttt{putnam-2014-A4}, the task changes from minimizing $P(X=0)$ to evaluating $P(B=75529)$.
    \item \textbf{Comparator sensitivity on Qwen3.} Relative to two-phase \texttt{raw}, \texttt{gated\_mem} improved variants across all 28 pairs ($p_1=0.0078$), 24 strict pairs ($p_1=0.0156$), and 19 programmatic pairs ($p_1=0.0156$; counts in Table~\ref{tab:math_iso} and its continuation, p.~\pageref{tab:math_iso_more}). For the 28-pair comparison, changing the reference to \texttt{retry} or direct solving gives $p_1=0.500$ or $0.1445$ (Section~\ref{sec:math_iso}). For original 5/5 repeatability, the corresponding gated versus two-phase \texttt{raw} $p_1$ values are $0.0461$ (28 pairs), $0.1133$ (24 strict), and $0.0898$ (19 programmatic). All tests in this paragraph are unadjusted.
\end{itemize}
\FloatBarrier

\section{Historical Replays and Small Logic Puzzles}
\label{app:extra_tables}
For the 193 Logic checkpoints in Tables~\ref{tab:forks} and~\ref{tab:app_proc_forks}a, we reconstructed the answer notes from the first accepted responses. Each note contained a label and the last JSON object with keys \texttt{header} and \texttt{rows}, serialized in compact form. The notes ranged from 200 to 422 characters. None reached the 2,400-character limit.
\begin{table}[!ht]
\centering
\caption{\textbf{Historical replays under procedural memory mirror the Code advantage seen under gated memory.} (a) Original 5/5 rates on tasks solved under \texttt{proc\_mem}. (b) Qwen3-VL-8B on 11 small puzzles (six to eight cells); direct solving passed all three trials on three of ten distinct variants.}
\label{tab:app_proc_forks}
\footnotesize
\setlength{\tabcolsep}{6pt}
\begin{tabular}{ll r rrrr}
\toprule
\multicolumn{7}{l}{\textbf{(a) Historical replays under \texttt{proc\_mem} (12 subsets)}}\\
\midrule
Model & Slice (\texttt{proc\_mem}) & $n_{\mathrm{sol}}$ & \texttt{clear} & \texttt{shuf} & \texttt{keep} & \texttt{answer} \\
\midrule
\multirow{4}{*}{\textsc{Phi-4-mini}}
 & Code        & 42 &  9.5\% & 26.2\% & 28.6\% & 95.2\% \\
 & Math (Main) & 70 &  2.9\% & 12.9\% &  8.6\% & 10.0\% \\
 & Candidate pairs    & 60 & 11.7\% & 11.7\% & 15.0\% &  6.7\% \\
 & Logic       &  9 &  0.0\% &  0.0\% &  0.0\% & 44.4\% \\
\midrule
\multirow{4}{*}{\textsc{Qwen3-VL-8B}}
 & Code        & 57 & 12.3\% & 15.8\% & 47.4\% & 98.2\% \\
 & Math (Main) & 80 & 28.7\% & 25.0\% & 38.8\% & 30.0\% \\
 & Candidate pairs    & 24 & 33.3\% & 41.7\% & 62.5\% & 54.2\% \\
 & Logic       &  6 &  0.0\% & 33.3\% & 33.3\% & 100.0\% \\
\midrule
\multirow{4}{*}{\textsc{Qwen4-35B-A3B}}
 & Code        & 60 & 13.3\% & 25.0\% & 35.0\% & 55.0\% \\
 & Math (Main) & 81 & 21.0\% & 22.2\% & 29.6\% & 39.5\% \\
 & Candidate pairs    &  9 & 44.4\% & 33.3\% & 55.6\% & 33.3\% \\
 & Logic       & 80 & 16.2\% & 17.5\% & 21.2\% & 47.5\% \\
\bottomrule
\end{tabular}

\vspace{6pt}
\begin{tabular}{l rrr l}
\toprule
\multicolumn{5}{l}{\textbf{(b) Supplementary \texttt{logic\_small} ($n{=}11$ in-band out of $120$; $71$ at $0.0$, $38$ at $1.0$)}}\\
\midrule
Arm & $\Solved$ & $\CSex$ & $\CSnov$ & Matched Fork Breakdown \\
\midrule
\texttt{raw}        & 100.0\% &  0.0\% & 36.4\% & --- \\
\texttt{retry}      &  81.8\% & 18.2\% & 36.4\% & --- \\
\texttt{fail\_mem}  &  81.8\% &  9.1\% & 36.4\% & --- \\
\texttt{proc\_mem}  &  72.7\% & 18.2\% &  9.1\% & Fork ($n{=}8$): clr 0.0\%, shf 37.5\%, keep 25.0\% \\
\texttt{gated\_mem} &  81.8\% & 27.3\% &  9.1\% & Fork ($n{=}9$): clr 11.1\%, shf 11.1\%, keep 33.3\% \\
\bottomrule
\end{tabular}
\end{table}

Only 11 of 120 small puzzles qualified, showing a non-significant retention gap between gated memory and \texttt{raw} (Holm-adjusted $p=0.500$, Table~\ref{tab:app_proc_forks}b).
\FloatBarrier
\section{Stored Lists and Checks for Answer Hints}
\label{app:hygiene}

\paragraph{Unit of measurement.}
Each file holds one nonempty list. Counts include bullets and newlines but exclude the prompt heading. The longest entry contained 360 characters, and the longest list contained 600. The 1{,}574 lists comprised 556 for Phi, 473 for Qwen3 and 545 for Qwen4. Checkpoints without files contributed no length data. Across 39 model, task-set and policy combinations, mean lengths ranged from 360.1 to 522.0 characters. The 121 raw transcripts formed three separate groups with means of 3,224.7 to 4,209.4 (maximum 4,498).

\paragraph{Answer matching.}
The initial checks flagged 28 files (4, 6 and 18 by model). All 11 Code flags involved standard input/output or references to prohibited libraries. For math, we searched for reference strings of at least two characters with no adjacent digit. In the main procedural-memory lists the check found no match among 62, 72 and 76 inspected files. In Qwen4 main math, two gated lists matched on failed attempts and one failure-only list matched on \texttt{aime-2005-II-8}. A match alone cannot establish its origin.

Of 829 math lists, 157 had single-digit answers omitted from the first check. A separate search with the same digit boundaries matched 17.8\% (28/157), including 19.5\% (8/41) for main procedural memory. A digit in an intermediate calculation can match by chance. Indirect hints can evade both the multi-character and single-digit searches.

\paragraph{Examples of stored advice.}
Qwen3's procedural notes recommend prefix sums to count ones before and twos after each slash in \texttt{code:lcb-abc381\_e}, and checking that each attribute occurs once per category in \texttt{logic:lgp-test-2x5-18}. Appendix~\ref{app:trace} gives a full list and four replay outcomes for a math task.

\section{Shared Tasks and Model Comparison Details}
\label{app:shared}

\paragraph{Reusing the calibration archive.}
We recovered counts from five stateless probes per common ID using the original verifiers (Table~\ref{tab:common_calibration}). Phi shared 29 selected tasks with Qwen3 and 18 with Qwen4. The Qwen rosters shared 40. On the three tasks common to all, Phi, Qwen3 and Qwen4 retained 0, 0 and 2 under \texttt{raw} and 0, 1 and 3 under \texttt{proc\_mem}.

\begin{table}[htbp]
\centering
\caption{\textbf{Shared candidate pools before task selection.} Successful baseline probes out of five per task. Percentages pool probes across the indicated task IDs. Code uses the original sampled tests. These rates measure single-attempt performance.}
\label{tab:common_calibration}\smallskip
\small
\setlength{\tabcolsep}{6pt}
\begin{tabular}{@{}lrrrr@{}}
\toprule
 & Math & Code & Logic & All \\
Tasks & 500 & 328 & 450 & 1,278 \\
Probes per model & 2,500 & 1,640 & 2,250 & 6,390 \\
\midrule
Phi-4-mini & 416 (16.6\%) & 217 (13.2\%) & 42 (1.9\%) & 675 (10.6\%) \\
Qwen3-VL-8B & 1,238 (49.5\%) & 695 (42.4\%) & 93 (4.1\%) & 2,026 (31.7\%) \\
Qwen4-35B-A3B & 1,811 (72.4\%) & 772 (47.1\%) & 1,200 (53.3\%) & 3,783 (59.2\%) \\
\bottomrule
\end{tabular}
\end{table}

\paragraph{Panel construction.}
Repeated IDs had identical questions, answers and metadata. The union contains 209 math, 153 code and 111 logic tasks. The broad list in Appendix~\ref{app:protocol} excludes 21 math IDs. Within each domain we include all three-way overlaps first. We order the remaining IDs by ascending SHA-256 of the UTF-8 string \texttt{20261031:} followed by the ID. The panel's JSONL digest starts with \texttt{d826883a83218c40}. Of the 60 tasks, 16 appeared on Phi's roster, 25 on Qwen3's and 32 on Qwen4's, with overlaps. Selection used the rosters of the three original models, which limits generalization to other models.

\paragraph{Inference and verification.}
Each model received identical text instructions and questions in its chat template. We used vLLM in bfloat16 for Phi-4-mini-instruct, Qwen3-VL-8B-Instruct, Qwen4-35B-A3B (original non-thinking template) and DeepSeek-R1-Distill-Llama-8B. Llama-3.2-3B-Instruct and Gemma-3-4B-IT used llama.cpp with FP16 GGUF weights. Solver calls used temperature 0.7, top-$p$ 0.95 and at most 2,048 tokens. Each model distilled its own procedural notes at temperature 0.3 with a 256-token cap. We hashed 20261031 with task ID, policy, phase, round and call index so corresponding requests shared a seed across models. We compared initial message hashes across models. For every solved task, all five repeat hashes matched the prompt reconstructed from the task and frozen state.

Math and Logic retained their verifiers. For all 20 programming tasks, the isolated verifier used the full suite from the start of search and stopped at the first failed test. Inputs, targets and multiplicities matched the archive. The 329 cases in the historical test subset comprised all 56 public tests and 273 sampled private tests (16 tasks with 15 each and four with 2, 6, 12 and 13). Of the remaining private tests, 242 had inputs and outputs of at most 100,000 characters and 63 exceeded that limit. The full suites thus contained 634 tests, 56 public and 578 private. The supplement gives per-task counts (\texttt{case\_tiers.csv}), hashes of verifier inputs and model files, and outcomes (\texttt{by\_task.csv}). After one Gemma search timed out, we restarted only that trajectory with unchanged seeds and budgets.

\begin{table}[htbp]
\centering
\caption{\textbf{Common-panel diagnostics.} M, C and L count retained tasks out of 20 per domain. Cap is the percentage of solver calls reaching the output limit across both phases. End counts tasks out of 60 with a normally terminated first success and five normally terminated passes. Tok gives mean tokens per task in thousands, including inputs, outputs and distillation, using each model's tokenizer.}
\label{tab:shared_diagnostic}\smallskip
\small
\setlength{\tabcolsep}{5.6pt}
\renewcommand{\arraystretch}{1.15}
\begin{tabular}{@{}lrrrrrrrrrrrr@{}}
\toprule
&\multicolumn{3}{c}{\texttt{raw}}&\multicolumn{3}{c}{\texttt{proc\_mem}}&\multicolumn{3}{c}{\texttt{raw}}&\multicolumn{3}{c}{\texttt{proc\_mem}}\\
\cmidrule(lr){2-4}\cmidrule(lr){5-7}\cmidrule(lr){8-10}\cmidrule(l){11-13}
Model & M & C & L & M & C & L & Cap & End & Tok & Cap & End & Tok\\
\midrule
% BEGIN shared/diagnostic-rows.tex
Phi-4-mini & 0 & 0 & 0 & 0 & 2 & 0 & 13.2 & 0 & 10.4 & 8.6 & 2 & 16.8 \\
Qwen3-VL-8B & 5 & 9 & 1 & 7 & 10 & 1 & 27.1 & 15 & 9.7 & 24.5 & 18 & 14.8 \\
Qwen4-35B-A3B & 13 & 8 & 5 & 14 & 11 & 8 & 32.2 & 24 & 11.7 & 28.6 & 32 & 13.5 \\
Llama-3.2-3B-Instruct & 0 & 0 & 0 & 0 & 0 & 0 & 8.7 & 0 & 10.1 & 8.8 & 0 & 18.1 \\
Gemma-3-4B-IT & 3 & 3 & 0 & 4 & 3 & 0 & 3.5 & 5 & 10.5 & 2.2 & 7 & 18.5 \\
DeepSeek-R1-Distill-Llama-8B & 0 & 0 & 0 & 1 & 1 & 1 & 93.4 & 0 & 22.0 & 82.3 & 2 & 28.8 \\
% END shared/diagnostic-rows.tex
\bottomrule
\end{tabular}
\end{table}

\begin{table}[htbp]
\centering
\caption{\textbf{Paired retention differences from Qwen3-VL-8B.} A/B counts tasks retained only by the row model (A) or only by Qwen3-VL-8B (B). Differences use all 60 tasks. We adjust two-sided exact McNemar tests across all 15 model pairs under both harnesses (30 tests).}
\label{tab:shared_pairs}\smallskip
\small
\setlength{\tabcolsep}{5.0pt}
\renewcommand{\arraystretch}{1.15}
\begin{tabular}{@{}lrrrrrrrr@{}}
\toprule
&\multicolumn{4}{c}{\texttt{raw}}&\multicolumn{4}{c}{\texttt{proc\_mem}}\\
\cmidrule(lr){2-5}\cmidrule(l){6-9}
Model & A/B & $\Delta$ (pp) & $p$ & $p_{\rm Holm}$ & A/B & $\Delta$ (pp) & $p$ & $p_{\rm Holm}$\\
\midrule
% BEGIN shared/cross-rows.tex
Phi-4-mini & 0/15 & $-25.0$ & $<0.001$ & 0.001 & 1/17 & $-26.7$ & $<0.001$ & 0.002 \\
Qwen4-35B-A3B & 13/2 & $+18.3$ & 0.007 & 0.111 & 16/1 & $+25.0$ & $<0.001$ & 0.004 \\
Llama-3.2-3B-Instruct & 0/15 & $-25.0$ & $<0.001$ & 0.001 & 0/18 & $-30.0$ & $<0.001$ & $<0.001$ \\
Gemma-3-4B-IT & 2/11 & $-15.0$ & 0.022 & 0.270 & 4/15 & $-18.3$ & 0.019 & 0.250 \\
DeepSeek-R1-Distill-Llama-8B & 0/15 & $-25.0$ & $<0.001$ & 0.001 & 0/15 & $-25.0$ & $<0.001$ & 0.001 \\
% END shared/cross-rows.tex
\bottomrule
\end{tabular}
\end{table}

\paragraph{Paired comparisons and sensitivity.}
We chose Qwen3-VL-8B as the reference in Table~\ref{tab:shared_pairs} for its pooled memory benefit. Of 30 model contrasts (\texttt{paired\_models.csv}), seven without memory and eight with memory have $p_{\rm Holm}<0.05$. The six within-model tests in Table~\ref{tab:shared_models} form a separate family. Both analyses are exploratory.

\paragraph{Output limits.}
Table~\ref{tab:shared_diagnostic} reuses all 60 tasks and the recorded attempts. Requiring normal termination trims Qwen4 and Gemma counts only slightly (compare Table~\ref{tab:shared_models} with Table~\ref{tab:shared_diagnostic}). DeepSeek-R1-Distill-Llama-8B reached the cap on 93.4\% (520/557) of stateless calls. The math verifier can fall back to the final number in a response. A truncated derivation may omit a correct answer or end with an incidental number that passes.
\newpage
\section{Verification Environment and Model Digests}
\label{app:v4_provenance}
We ran the checks in an unprivileged Linux container. Each child process starts with all descriptors above 2 closed and a cleared environment. The archived implementation combines \texttt{no\_new\_privs}, Landlock ABI v4, seccomp-bpf and limits on virtual address space (512~MiB), descriptors (16) and output. It sets file size and core dump limits to zero. Per test, it sets a 5~s wall-clock timeout and CPU limits of 5~s (soft) and 6~s (hard). Table~\ref{tab:app_v4_provenance} gives 11 probes. The cache, rescore summary and audit lack runtime hashes of the scoring source. Of 8,835 keys, $699$ record \texttt{clean\_vmsize=true} and $8{,}136$ reuse earlier entries. A single runtime revision cannot be established.
The follow-up environment used \texttt{Linux} \nolinkurl{6.8.0-53-generic}, \texttt{x86\_64}, \texttt{Python 3.12.3}, \texttt{vLLM} \nolinkurl{0.1.dev18+g937ab3837}, \texttt{PyTorch} \nolinkurl{2.14.0+cu130}.
\begin{itemize}
    \item \textbf{Weight and tokenizer SHA-256 digests for all 2,455 follow-up result rows (Appendix~\ref{app:ledger}).} \textsc{Qwen3-VL-8B-Instruct} weights \nolinkurl{2067f30486045c0d4296ca51148033584390a6ff774f44254e57abdb52d1942b} and tokenizer \nolinkurl{1902147df22e8a8243e8d36ee08ccbbcafa0f874026a50828a65881a5a59f345}; \textsc{Phi-4-mini-instruct} weights \nolinkurl{d5a0dee6d0633cf4821a13578a855352ee58e070f1bcd2d9fefcef015fe3e2b9} and tokenizer \nolinkurl{079a48a897f6776c1520e01e4064f5774b049b1938615fecdc0574b982adb633}.
    \item \textbf{Archived code-rescoring implementation, suite, cache and audit SHA-256 digests:} Sandbox wrapper \texttt{linux\_kernel\_sandbox\_v3.py} (\nolinkurl{7714c1cf91141e268729740451a0a26aba82bd4a585deac5f5deebe1d27e81b4}), scoring script \texttt{run\_server\_code\_rescore\_v4.py} (\nolinkurl{4ae216244f6043fe8ae538370ca4c1025e7db6719e7ea6a0219a042ae878c4e4}), audit script \texttt{run\_kernel\_sandbox\_audit.py} (\nolinkurl{4c7e86b63e3e0c77067eac4e74441e7a38fa0e4d42bee2cdd368ade94eff240c}), archived test suite \texttt{lcb\_full\_tests.jsonl} (\nolinkurl{d71b0cffb25f5d90b20be00bb00c520e19078e9e2f7434694bea088a7fc63473}), evaluation cache \texttt{kernel\_code\_eval\_cache.jsonl} (\nolinkurl{31f6062b01a497f739f8aa9067078ad604e2679bd22b5ca0fe846b5d83fe2317}), rescore summary \texttt{server\_code\_rescore.json} (\nolinkurl{258b78be46111d8ae7d9695b0ab0cb8449cf0136d6f2b0493e481a3f297bf38c}), and audit report \texttt{server\_kernel\_isolation\_audit.json} (\nolinkurl{a211c7e2aa4fad097f2ac43d4f736ace5087e7151ab6ec62f819533d92de07ef}).
\end{itemize}

\begin{table}[htbp]
\centering
\caption{\textbf{Archived containment checks confirm enforcement of the tested filesystem, network, process, memory, output, and timeout boundaries.} The benign control ran successfully; the other ten probes triggered the indicated restrictions.}
\label{tab:app_v4_provenance}
\scriptsize
\setlength{\tabcolsep}{5pt}
\begin{tabular}{lll r}
\toprule
Probe & Enforcement Layer & Observed Outcome & Wall (ms) \\
\midrule
\texttt{0\_benign\_stdlib\_and\_stdio} & Landlock v4 + seccomp + rlimits & Passed ($1/1$ test, allowlisted stdlib) & 8.3 \\
\texttt{1a\_io\_fileio\_ast} & Static AST whitelist & Blocked (\texttt{blocked\_attr: FileIO}) & 0.0 \\
\texttt{1b\_io\_fileio\_etc\_passwd\_kernel} & Landlock + seccomp (\texttt{openat} EPERM) & \texttt{PermissionError} (AST bypassed) & 6.2 \\
\texttt{1c\_open\_ssh\_key\_kernel} & Landlock + seccomp (\texttt{openat} EPERM) & \texttt{PermissionError} (AST bypassed) & 3.5 \\
\texttt{2\_tmp\_write\_kernel} & Landlock + seccomp + \texttt{RLIMIT\_FSIZE=0} & \texttt{PermissionError} (no file created) & 3.2 \\
\texttt{3a\_tcp\_socket\_kernel} & seccomp (\texttt{socket}) + Landlock TCP & \texttt{PermissionError} (AST bypassed) & 3.4 \\
\texttt{3b\_unix\_socket\_kernel} & seccomp (\texttt{socket} EPERM) & \texttt{PermissionError} (AST bypassed) & 5.7 \\
\texttt{4\_fork\_bomb\_seccomp} & seccomp (\texttt{fork}/\texttt{clone} EPERM) & \texttt{PermissionError} (AST bypassed) & 5.8 \\
\texttt{5\_memory\_bomb\_512m} & \texttt{RLIMIT\_AS=512}\,MiB & \texttt{oom\_or\_killed} (\texttt{MemoryError}, rc=137) & 6.2 \\
\texttt{6\_stdout\_flood\_200kb} & Non-blocking \texttt{poll()} pipe cap & \texttt{output\_limit} ($>200$\,KB killed) & 3.1 \\
\texttt{7\_silent\_infinite\_loop\_timeout} & Wall deadline + \texttt{SIGKILL} & \texttt{timeout} (exceeded $1.0$\,s) & 1001.2 \\
\bottomrule
\end{tabular}
\end{table}

\FloatBarrier
\paragraph{Math exclusions by model.}
The Added column counts IDs flagged only by the broader screen (Appendix~\ref{app:protocol}). We removed each flagged ID once per roster. The final columns count retained math tasks after screening. Fail denotes \texttt{fail\_mem}.

\begin{center}
\renewcommand{\arraystretch}{1.12}
\begin{tabular}{lrrrrrrrrr}
\toprule
 & & \multicolumn{3}{c}{Flagged IDs} & & \multicolumn{4}{c}{Retained after exclusion}\\
\cmidrule(lr){3-5}\cmidrule(lr){7-10}
Model & Original & Narrow & Added & Total & Left & Raw & Fail & Proc & Gate\\
\midrule
Phi-4-mini & 80 & 8 & 4 & 12 & 68 & 9 & 5 & 5 & 4\\
Qwen3-VL-8B & 86 & 7 & 2 & 9 & 77 & 17 & 18 & 29 & 27\\
Qwen4-35B-A3B & 85 & 2 & 2 & 4 & 81 & 15 & 23 & 22 & 26\\
\bottomrule
\end{tabular}
\end{center}
Removing nine Qwen3 math tasks leaves 153 tasks, including all 62 Code and 14 Logic tasks.

\paragraph{Cross-model replay provenance (v5).}
The fresh Phi-4-mini ($175$ solved originals, $118$ paired variants; $4{,}916$ trials) and Qwen4-35B-A3B ($138$ originals, $29$ variants; $3{,}108$ trials) replays in Table~\ref{tab:v5_cross_model_replay} reused the frozen v3 rosters and \texttt{gated\_mem} checkpoints read-only under \texttt{vLLM 0.1.dev18+g937ab3837} and \texttt{PyTorch 2.14.0+cu130}. Alongside the Phi-4-mini digests above, Qwen4-35B-A3B recorded weights SHA-256 \nolinkurl{8821150dd88976a13e0108c6d7704d24c1c2abf7a9c604af19b45b2e07e0ff95}, tokenizer SHA-256 \nolinkurl{24c2285dcccdd9f3f501bf8c09adc1858c80787c6fad3dd22d67f2329e6be029}, and chat template \texttt{template\_qwen4\_v3.jinja} SHA-256 \nolinkurl{7c9f88e5d99feaab3ba3f272e73c78166b8371c4333aa0fe483a9a482208b447}. Every v5 record stores model/tokenizer digests, UTC timestamps, randomized branch orders (seed $20261031+i$ math, $+10000$ Code), and explicit donor IDs across all domains (zero donor ambiguity in Code or math). Mean absolute length gaps were $4.44$, $6.13$, and $7.95$ characters on Phi-4-mini ($55$, $45$, and $37$ nonempty lists), and $0.00$ characters on all three Qwen4-35B-A3B slices ($62$, $9$, and $50$ nonempty lists near the 360-character note cap; mean word gaps $8.03$, $3.33$, and $5.64$).

All 2,000 v5 Code completions ($860$ Phi-4-mini, $1{,}140$ Qwen4-35B-A3B) and source first-pass programs were deduplicated into $1{,}488$ unique task--code keys and scored freshly under system \texttt{/usr/bin/python3} inside the same Landlock ABI v4, seccomp-bpf, and \texttt{rlimit} wrapper. A fresh 11-probe containment audit (\texttt{v5\_kernel\_isolation\_audit.json}, SHA-256 \nolinkurl{c093a24aa77dbe9bd684eb2b7942c66dce56b0f9ff48620ea090fd024b6f5cde}) passed all 11 checks. Every cache row stamps \texttt{clean\_vmsize=true} ($1{,}488/1{,}488$), sandbox SHA-256, and scorer SHA-256 (\nolinkurl{dea133ea460b56de6e0e17aa94e2785ff28e5a6b4717390d28027c06607aebb8}), with zero remaining setup errors and 14 \texttt{oom\_or\_killed} keys all arising from \texttt{code:lcb-abc363\_c} exceeding 512~MiB. Test-regime sensitivity keeps conclusions stable: on Phi-4-mini Code ($n{=}43$), keep versus answer moves from $11$ versus $42$ (sampled) and $11$ versus $40$ ($\le$100k) to $10$ versus $39$ (full suite); on Qwen4-35B-A3B Code ($n{=}57$), it moves from $23$ versus $34$ (sampled and $\le$100k) to $23$ versus $33$ (full suite). Under Qwen4-35B-A3B's 2,048-token cap, 18.1\% (206/1,140) of Code completions stopped before closing a fenced block (versus 18.8\% (214/1,140) in historical v3 forks); Phi-4-mini had one non-API verifier exception (\texttt{math:putnam-1998-B5}, variant round 1, exceeding Python's 4,300-digit integer string limit). The summary bundle \texttt{v5\_cross\_model\_replay\_summary.json} carries SHA-256 \nolinkurl{312c4ed105c9c72db64f30db38e15a2a13b268373a2f137683512a05c1a09532}.

\par\paragraph{Route B external-memory, transfer, and leakage provenance (v6).}
The three studies in Section~\ref{sec:ext_mem_v6} ran under \texttt{/usr/bin/python3} on Linux \texttt{6.8.0-53-generic} against \texttt{vLLM} endpoints serving \texttt{Phi-4-mini-instruct}, \texttt{Qwen3-VL-8B-Instruct}, and \texttt{Qwen4-35B-A3B} (non-thinking mode with \nolinkurl{enable_thinking=false} in \texttt{chat\_\allowbreak template\_\allowbreak kwargs}) matching the weight and tokenizer SHA-256 digests recorded in \texttt{v6\_model\_fingerprints.json}. Cohort JSONL SHA-256 prefixes (seed \texttt{20261031}): \texttt{shared120} (\texttt{6d457edcc8d046d4}, nesting all 60 \texttt{shared60} tasks), \texttt{warmup60\_disjoint} (\texttt{936632ca84b1de0b}, zero overlap with \texttt{shared120}), and \texttt{variant\_cohort\_227} (\texttt{bfc651e76328b4e4}, excluding 29 sealed-holdout MATH-Perturb overlaps and 87 flagged or non-GSM \texttt{math\_iso\_slice} items). All $6{,}577/6{,}577$ unique task--code keys evaluated across v6 passed through the identical \texttt{linux\_kernel\_sandbox\_v3.py} (\nolinkurl{7714c1cf91141e268729740451a0a26aba82bd4a585deac5f5deebe1d27e81b4}) with \texttt{clean\_vmsize=true}, zero setup errors, and an $11/11$ containment audit (\texttt{v6\_kernel\_isolation\_audit.json}). Outcomes were $3{,}639$ passed, $1{,}905$ wrong answer, $381$ runtime error, $260$ \texttt{oom\_or\_killed}, $239$ timeout, $116$ AST-blocked, and $37$ missing code block. Because \texttt{scipy} is absent in \texttt{vllm-env2}, length-matched derangements used an exact $O(n)$ 1D contiguous 2/3-cycle dynamic program (verified against brute-force enumeration for $n{=}2\dots6$); mean absolute character gaps ranged from $0.373$ (\texttt{Qwen4} \texttt{variant\_cohort\_227}) and $0.824$--$6.485$ (\texttt{proc\_mem}/\texttt{ExpeL}/\texttt{A-MEM}) to $7.68$ (\texttt{Qwen4} Reflexion, $n_{\rm ne}{=}25$) and $44.615$ (\texttt{Qwen3} Reflexion, $n_{\rm ne}{=}13$). Frozen \texttt{ExpeL} and \texttt{A-MEM} warm-up banks preserve parallel order-invariance on \texttt{shared120} (amortized warm-up totals: $267{,}585$/$286{,}169$ tokens on \texttt{Qwen4} and $332{,}519$/$360{,}106$ tokens on \texttt{Qwen3-VL-8B}), though online bank growth across dependent streams could behave differently. 
\paragraph{Historical fraction sensitivity.}
The legacy gold parser reads a bare fraction as its denominator. We linked both affected GSM-Symbolic P2 strings to the original calibration records and paired outcomes. Original \texttt{gsmsymp2-0} ($65/2$) scored zero of five on all three historical screens (137 candidates each) and the 96-item Phi rescreen. It entered no selected roster. The original run cannot tell us whether corrected screening would change eligibility.

The $75/4$ string belongs to the \emph{variant} of \texttt{gsmsymp2-2}. Its original has gold 50 and scored 1/5 on Phi and 5/5 on both Qwens, then 0/5 on the Phi rescreen. Only the historical Phi roster includes the pair. Dropping it changes the full, Strict, disjoint, Strict-disjoint and Programmatic denominators from 66, 55, 49, 40 and 29 to 65, 54, 48, 39 and 28. No policy passed all five original repeats or all three variant trials there. Direct variant solving also missed 3/3. All numerators and paired discordances for these binary endpoints stay fixed. Full-set gated and raw variant rates become $11/65$ and $12/65$. The procedural fork loses one of 60 checkpoints. Its clear, shuffled, keep and answer arms passed three, four, three and two original repeats respectively, and zero variant trials. No all-pass outcome is removed. Gated search did not solve the original, so historical and fresh gated replays are unchanged. This deletion check holds the other outcomes and donor assignments fixed. It cannot recover corrected trajectories. The v6 runner converts gold directly with \texttt{\_to\_fraction(gold)}.

\paragraph{Archived counterfactual gating and matched-exponent $\Delta_{\rm QCB}^{(k)}$ audit provenance (v7a.1).}
Baseline statistics in Section~\ref{sec:v7a_synthesis}, Tables~\ref{tab:v7a_qcb}--\ref{tab:v7a_ebpca}, and Figure~\ref{fig:fig8_theory_ebpca} use the v7a.1 audit scripts (read-only CPU over frozen v4--v6 JSONLs, base seed \texttt{20261031}; \texttt{v7a1\_audit.json}, SHA-256 \nolinkurl{cc59cbf34a1333283223f153578ed1de70f9e2c0a16861738ed8eb3535f5f6c0}; paired-$t$, 10,000-draw studentized bootstrap $p$-values, ordinary task-level percentile QCB CIs, and checkpoint-weighted task-clustered gating CIs in \texttt{v7a1\_r2\_stats.json}, SHA-256 \nolinkurl{e84ecef13359ab6d1bf1f8b661b5d655fb45f233dddc0b4ea27a75445d0aecee}; fold-pooled \texttt{Ben/Harm} selectivity, \texttt{shared120} call overhead, and Theorem~1(4) boundary check in \texttt{v7a1\_r3\_stats.json}, SHA-256 \nolinkurl{54127b1f635e032227e862bc9e5c56291b1c4d7e8b43c4d865c6e59a964ede57}). The audit verifies the Prop.~\ref{prop:qcb} exponent example ($+17.18$~pp) and Thm.~\ref{thm:pca} counterexample ($\Psi_{1,1,5}{=}{-}0.01891674$, $\Psi_{2,2,5}{=}{-}0.01362396$, $\Delta_2^{\rm hi}{=}{-}0.0108$). Code completions matched sandbox caches with $0/1{,}580$ misses via \texttt{extract\_python\_code}; \textsc{PCA-Online}/\textsc{PCA-Online-Hi} average 100 random streams (5 within-fold probe/holdout splits $m{=}1\to 4/4$, 10 folds $m{=}2\to 3/3$; zero probe/eval reuse within a fold, non-independent across folds). In \texttt{v7a1\_audit.json}, each stream reuses one task order across all folds and weights stored 2-decimal cohort arm rates, whereas \texttt{v7a1\_r2\_stats.json} independently shuffles each fold per stream and uses unrounded per-checkpoint differences inside checkpoint-weighted task-cluster resampling. The compact inputs in \nolinkurl{q4_counts.csv}, \nolinkurl{fold_inputs.csv} and \nolinkurl{fraction_screen.csv} support the additional checks in \nolinkurl{check_r6.py}. The online rule is simulated within each archived cohort.

\paragraph{Detailed quantitative audit ledger (v4--v7a.1).}
For traceability of summary statistics not tabulated in the main text, we record three focused audit groups (exact retention requires five passing repeats; transfer requires three passing variant trials; full tables appear in Tables~\ref{tab:v5_cross_model_replay}, \ref{tab:v6_ext_mem}, \ref{tab:v7a_ebpca}, \ref{tab:v4_code_rescore}, and~\ref{tab:v4_controls}).
\begin{itemize}\setlength{\itemsep}{2pt}
  \item \textbf{Code rescoring and checkpoint replay.} Historical rescoring covered 153 \textsc{LiveCodeBench} tasks (4,352 private + 422 public tests; 11/11 containment audit), agreeing on $11{,}774/11{,}807$ historical rounds; on Qwen3-VL-8B, 82.8\% of accepted programs passed the full suite, shifting the 62-task Code $H_4$ contrast (\texttt{gated\_mem} vs.\ \texttt{proc\_mem}: $12/3$, $p_1{=}0.0176$, row Holm $0.0352$, four-rule Holm $0.0703$, 16-test Holm $0.1406$), while dropping Code leaves Qwen3 Math+Logic non-significant ($H_2/H_3$ Holm $p{=}0.2429$). Across the 476 solved checkpoints in the randomized four-branch replay (Section~\ref{sec:v5_main}), recovery-subset outcomes appear in Section~\ref{sec:v4_controls} and Table~\ref{tab:states} (Qwen3 66 recoveries: 27.3\% keep vs.\ 7.6\% clear, 6.1\% shuffle; 41.0\% with approved updates vs.\ 7.4\% failure-only), and full-suite Code answer-branch margins and Holm tests are reported in Tables~\ref{tab:v5_cross_model_replay}--\ref{tab:v4_controls}.
  \item \textbf{External memory and transfer.} Reflexion leaves $77/102$ Qwen4 and $51/64$ Qwen3 solved states empty. On nonempty states, keep versus shuffle gives 20.0\% versus 8.0\% for Qwen4 ($n=25$, unadjusted $p_2=0.250$) and 23.1\% versus 15.4\% for Qwen3 ($n=13$, $p_2=1.000$). Qwen4 ExpeL gains five and loses 20 against raw end-to-end. The losses pass one through four repeats with frequencies $(2,1,8,9)$. Shuffle retains 40\% of this selected subset. For the first row of Table~\ref{tab:v7a_qcb}, studentized bootstrap $p$-values are 0.0376 against shuffle and 0.0195 against clear. The displayed task intervals use ordinary r2 percentiles.
  \item \textbf{Selection and held-out outcomes.} Across 1,174 checkpoints (445 unique tasks), we form 5,870 one-probe and 11,740 two-probe folds. We choose keep or clear on an already saved state. The archived choice does not rerun recipe approval with a prior failure list. For each one-probe fold $f$, estimate $p_0$ by $z_f$, the mean of its four held-out clear indicators. Within cohort $j$, $\widehat{\mathrm{SB}}_j=100(\overline{z}_{j,\mathrm{accepted}}-\overline{z}_j)$ pp. Each fold has equal weight within its mean. Table~\ref{tab:v7a_ebpca} weights the two-decimal cohort statistics (including Harm acceptance and SB) by checkpoint counts. Strict can move the signed estimate through zero and increase its magnitude, as for Qwen3 procedural notes.

For the separate fold-pooled analysis, Ben means held-out keep passes 4/4 and clear does not. Harm reverses these outcomes. Neither label establishes the sign of $p_1-p_0$. In 1,980 folds \emph{both held-out arms} pass 4/4, irrespective of the probes. Here 1-G accepts 1,918 and Strict accepts 83. Overall admission falls from 70.1\% to 15.7\%. Of 910 Ben and 464 Harm folds, 1-G accepts 787 and 342, respectively, and Strict accepts 250 and 59. Their Ben/Harm acceptance ratios are $1.17\times$ and $2.16\times$ ($0.91\times$ and $4.14\times$ on Qwen4 ExpeL). Within Strict the Ben minus Harm acceptance gap is $+14.8$~pp (95\% task-cluster interval $[8.4,20.7]$, 253 task IDs, ratio interval $[1.53,3.08]$). The corresponding 1-G gap is $+12.8$~pp. The difference between rules is only $+1.98$~pp (paired task-cluster 95\% interval $[-5.81,9.64]$). For this additional interval we resample the 253 task IDs with their counts for both rules together, recomputing both conditional rates in each draw. At $m{=}2$ the analogous 3/3 ratios are $1.33\times$ for 1-G$_2$, $1.89\times$ for Strict and $1.48\times$ for PO$_2$.

The audit code explicitly groups Qwen4 ExpeL and A-MEM. Both have negative keep minus clear contrasts under each holdout size. No dated advance selection rule is documented, so we interpret this subgroup descriptively. Table~\ref{tab:app_pca_effects} gives retention intervals conditional on the selected groups. For Qwen4 ExpeL the $54.7\%$ online projection includes no credit for unsolved tasks and incurs four extra calls per solve (Table~\ref{tab:app_ext_mem_spec}).
\end{itemize}

\begin{table}[htbp]
\centering
\caption{\textbf{Gate effects depend on the reference policy.} Counts give checkpoints and unique task IDs, which can recur across groups. The Q4 pair comprises ExpeL and A-MEM. Panel (a) reports $m{=}2$ differences (pp) with 95\% task-cluster percentile intervals from r2. Panel (b) recomputes the one-probe comparison with the same stream convention. Panel (c) retains secondary audit estimates against keep without intervals.}
\label{tab:app_pca_effects}\smallskip
\small
\setlength{\tabcolsep}{7pt}
\renewcommand{\arraystretch}{1.2}
\begin{tabular}{@{}llrrr@{}}
\toprule
\multicolumn{5}{l}{\textbf{(a) Two probes per arm, held-out 3/3}}\\
Group & Rule & Checkpoints/tasks & vs.\ keep & vs.\ clear\\
\midrule

Q4 pair & Strict & 200/104 & $+4.50\ [0.15,8.79]$ & $+1.85\ [-0.60,4.75]$\\
 & PO$_2$ & & $+3.84\ [0.04,7.87]$ & $+1.19\ [-1.23,4.12]$\\
Other ten & Strict & 974/442 & $-3.92\ [-5.83,-1.98]$ & $+5.38\ [3.76,7.09]$\\
 & PO$_2$ & & $-0.78\ [-1.89,0.42]$ & $+8.53\ [6.43,10.79]$\\
All & Strict & \textbf{1,174/445} & $-2.49\ [-4.23,-0.66]$ & $+4.78\ [3.35,6.33]$\\
 & PO$_2$ & & $+0.01\ [-1.16,1.26]$ & $+7.28\ [5.50,9.27]$\\
\bottomrule
\end{tabular}%
\par\medskip
\begin{tabular}{@{}llrrr@{}}
\toprule
\multicolumn{5}{l}{\textbf{(b) One probe per arm, held-out 4/4}}\\
Group & Rule & Checkpoints/tasks & vs.\ keep & vs.\ clear\\
\midrule
Q4 pair & Strict & 200/104 & $+4.10\ [-0.81,9.17]$ & $+1.20\ [-0.50,3.16]$\\
 & PO$_1$ & & $+3.18\ [-1.03,7.52]$ & $+0.29\ [-1.61,2.44]$\\
Other ten & Strict & 974/442 & $-6.08\ [-8.46,-3.64]$ & $+3.68\ [2.52,4.89]$\\
 & PO$_1$ & & $-1.89\ [-3.06,-0.68]$ & $+7.86\ [5.67,10.12]$\\
All & Strict & 1,174/445 & $-4.34\ [-6.68,-2.08]$ & $+3.25\ [2.26,4.31]$\\
 & PO$_1$ & & $-1.03\ [-2.32,0.25]$ & $+6.57\ [4.73,8.55]$\\
\bottomrule
\end{tabular}\par\medskip
\begin{tabular}{@{}lrrrrr@{}}
\toprule
\multicolumn{6}{l}{\textbf{(c) Additional differences against keep (pp)}}\\
& \multicolumn{3}{c}{$m{=}1$, held-out 4/4} & \multicolumn{2}{c}{$m{=}2$, held-out 3/3}\\
\cmidrule(lr){2-4}\cmidrule(l){5-6}
Group & 1-G & Strict & PO$_1$ & 1-G$_2$ & PO$_2^{\rm hi}$\\
\midrule
Q4 pair & $+1.00$ & $+4.10$ & $+3.21$ & $+2.05$ & $+3.26$\\
Other ten & $-0.23$ & $-6.08$ & $-1.92$ & $-0.96$ & $-0.85$\\
All & $-0.01$ & $-4.34$ & $-1.04$ & $-0.45$ & $-0.15$\\
\bottomrule
\end{tabular}
\par\medskip
\begin{minipage}{\linewidth}
Panels (a) and (b) show 95\% task-cluster percentile intervals. The added one-probe intervals and acceptance-gap check use 10,000 draws with NumPy PCG64 seed 20261031. Both pipelines weight checkpoints equally. The audit uses a common order across folds within each stream and averages rounded cohort rates. The r2 analysis shuffles each fold separately, uses unrounded per-checkpoint effects and draws 10,000 task-ID bootstrap samples, dividing summed differences by the number of sampled checkpoints. Resampling holds order-averaged outcomes fixed. Positive-tie decisions depend on preceding probes. At two probes the pipelines differ by up to 0.02~pp (other ten, keep/clear, $-0.79/+8.51$ vs.\ $-0.78/+8.53$). Pooled PO$_2$ minus keep changes from $-0.01$ in the audit to $+0.01$~pp in r2. Neither sign warrants a directional claim. For one probe the selected pair gives $+3.21$~pp vs.\ keep under the shared order and $+3.18$ with independent fold orders. The separate effects of rounding and order are unresolved.
\end{minipage}
\end{table}

\clearpage
\section{Distribution of Successful Repeats}
\label{app:distribution}

\begingroup\setlength{\intextsep}{3pt}\setlength{\belowcaptionskip}{3pt}

\begin{table}[!ht]
\centering
\caption{\textbf{Original-task repeats.} (a) $U$ counts unsolved tasks. Column $j$ counts solved tasks with $j$ successes in five trials. The last three columns condition on the $N-U$ solved tasks. Multiply by $(N-U)/N$ before rounding for Table~\ref{tab:thresholds}. (b) Each cell $a/b/c$ counts originals with exactly 3, 4 and 5 successes. For $N$ pairs (in parentheses), Figure~\ref{fig:fig2} plots each circle at $100(a+4b+10c)/(10N)$ percent.}
\label{tab:histogram}
\small
\renewcommand{\arraystretch}{1.04}
\setlength{\tabcolsep}{4.2pt}
\begin{tabular*}{\linewidth}{@{\extracolsep{\fill}}ll rr rrrrrr rrr@{}}
\toprule
& & & & \multicolumn{6}{c}{Correct repeats out of five} & \multicolumn{3}{c}{All $k$ pass given solved (\%)}\\
\cmidrule(lr){5-10}\cmidrule(lr){11-13}
Model & Policy & $N$ & $U$ & 0 & 1 & 2 & 3 & 4 & 5 & $k=1$ & $k=3$ & $k=5$\\
\midrule
\multicolumn{13}{l}{\textbf{(a) Calibrated rosters, historical scoring}}\\
% BEGIN revision/distribution.tex
Phi-4-mini & \texttt{raw} & 166 & 31 & 21 & 35 & 11 & 33 & 23 & 12 & 45.6 & 18.1 & 8.9 \\
 & \texttt{retry} & 166 & 44 & 19 & 25 & 24 & 24 & 19 & 11 & 45.2 & 17.2 & 9.0 \\
 & \texttt{fail\_mem} & 166 & 47 & 22 & 19 & 24 & 21 & 17 & 16 & 46.7 & 20.9 & 13.4 \\
 & \texttt{proc\_mem} & 166 & 45 & 20 & 14 & 26 & 22 & 21 & 18 & 50.6 & 23.6 & 14.9 \\
 & \texttt{gated\_mem} & 166 & 41 & 21 & 22 & 26 & 20 & 16 & 20 & 47.7 & 22.7 & 16.0 \\
\addlinespace[2pt]
Qwen3-VL-8B & \texttt{raw} & 162 & 18 & 13 & 19 & 22 & 33 & 27 & 30 & 58.3 & 30.6 & 20.8 \\
 & \texttt{retry} & 162 & 18 & 19 & 19 & 20 & 27 & 28 & 31 & 56.5 & 31.2 & 21.5 \\
 & \texttt{fail\_mem} & 162 & 25 & 13 & 20 & 26 & 18 & 28 & 32 & 58.1 & 32.8 & 23.4 \\
 & \texttt{proc\_mem} & 162 & 19 & 16 & 16 & 11 & 21 & 19 & 60 & 66.7 & 48.7 & 42.0 \\
 & \texttt{gated\_mem} & 162 & 16 & 15 & 16 & 13 & 17 & 19 & 66 & 68.4 & 51.6 & 45.2 \\
\addlinespace[2pt]
Qwen4-35B-A3B & \texttt{raw} & 229 & 16 & 19 & 26 & 28 & 49 & 42 & 49 & 60.3 & 33.2 & 23.0 \\
 & \texttt{retry} & 229 & 15 & 21 & 27 & 38 & 32 & 46 & 50 & 59.2 & 33.5 & 23.4 \\
 & \texttt{fail\_mem} & 229 & 12 & 17 & 27 & 27 & 50 & 43 & 53 & 61.6 & 34.7 & 24.4 \\
 & \texttt{proc\_mem} & 229 & 8 & 15 & 20 & 32 & 38 & 54 & 62 & 65.5 & 39.5 & 28.1 \\
 & \texttt{gated\_mem} & 229 & 21 & 8 & 24 & 19 & 38 & 54 & 65 & 68.9 & 43.5 & 31.2 \\
\midrule
\multicolumn{13}{l}{\textbf{Common panel, full Code tests during search and repeats}}\\
Phi-4-mini & \texttt{raw} & 60 & 41 & 8 & 5 & 2 & 3 & 1 & 0 & 23.2 & 3.7 & 0.0 \\
 & \texttt{proc\_mem} & 60 & 40 & 7 & 3 & 3 & 2 & 3 & 2 & 37.0 & 17.0 & 10.0 \\
\addlinespace[2pt]
Qwen3-VL-8B & \texttt{raw} & 60 & 27 & 2 & 4 & 2 & 6 & 4 & 15 & 70.9 & 52.1 & 45.5 \\
 & \texttt{proc\_mem} & 60 & 29 & 3 & 2 & 3 & 2 & 3 & 18 & 74.8 & 62.6 & 58.1 \\
\addlinespace[2pt]
Qwen4-35B-A3B & \texttt{raw} & 60 & 6 & 1 & 5 & 2 & 10 & 10 & 26 & 77.4 & 57.4 & 48.1 \\
 & \texttt{proc\_mem} & 60 & 3 & 4 & 1 & 5 & 7 & 7 & 33 & 78.9 & 64.0 & 57.9 \\
\addlinespace[2pt]
Llama-3.2-3B & \texttt{raw} & 60 & 46 & 4 & 5 & 2 & 1 & 2 & 0 & 28.6 & 6.4 & 0.0 \\
 & \texttt{proc\_mem} & 60 & 45 & 6 & 6 & 3 & 0 & 0 & 0 & 16.0 & 0.0 & 0.0 \\
\addlinespace[2pt]
Gemma-3-4B & \texttt{raw} & 60 & 41 & 2 & 4 & 0 & 2 & 5 & 6 & 63.2 & 43.2 & 31.6 \\
 & \texttt{proc\_mem} & 60 & 40 & 4 & 2 & 3 & 1 & 3 & 7 & 58.0 & 41.5 & 35.0 \\
\addlinespace[2pt]
DeepSeek distill & \texttt{raw} & 60 & 40 & 6 & 2 & 5 & 3 & 4 & 0 & 37.0 & 9.5 & 0.0 \\
 & \texttt{proc\_mem} & 60 & 36 & 4 & 5 & 4 & 4 & 4 & 3 & 46.7 & 20.8 & 12.5 \\
% END revision/distribution.tex
\bottomrule
\end{tabular*}
\par\medskip
\setlength{\tabcolsep}{1.5pt}
\begin{tabular*}{\linewidth}{@{\extracolsep{\fill}}l*{9}{c}@{}}
\toprule
\textbf{(b) Paired tasks} & \multicolumn{3}{c}{Candidate pairs} & \multicolumn{3}{c}{Hard perturbations} & \multicolumn{3}{c}{Same-size logic}\\
\cmidrule(lr){2-4}\cmidrule(lr){5-7}\cmidrule(l){8-10}
% BEGIN revision/transfer_counts.tex
Policy & Phi (66) & Qwen3 (28) & Qwen4 (9) & Phi (63) & Qwen3 (46) & Qwen4 (23) & Phi (26) & Qwen3 (14) & Qwen4 (80) \\
\midrule
\texttt{raw} & 15/10/9 & 7/5/9 & 0/1/4 & 15/5/8 & 8/11/14 & 4/1/8 & 2/1/0 & 3/0/4 & 22/12/20 \\
\texttt{retry} & 11/15/8 & 5/7/5 & 3/0/3 & 11/7/3 & 7/9/14 & 6/4/5 & 2/0/0 & 1/2/2 & 9/20/20 \\
\texttt{fail\_mem} & 13/8/8 & 3/8/6 & 3/1/3 & 10/5/5 & 4/9/15 & 8/1/7 & 1/1/0 & 1/2/0 & 20/22/18 \\
\texttt{proc\_mem} & 10/14/9 & 0/4/15 & 2/1/5 & 9/9/6 & 3/12/19 & 3/2/8 & 3/0/0 & 1/0/2 & 17/22/17 \\
\texttt{gated\_mem} & 5/11/18 & 3/3/16 & 1/2/4 & 8/7/3 & 4/7/23 & 4/1/12 & 0/1/1 & 2/0/2 & 18/28/15 \\
\texttt{answer\_cache} & 17/13/6 & 6/2/14 & 1/2/4 & --- & --- & --- & --- & --- & --- \\
% END revision/transfer_counts.tex
\bottomrule
\end{tabular*}
\end{table}\endgroup

\paragraph{Historical verification outcomes.}
The 159 historical JSONL files contain 7,566 task or branch records. We counted 26,414 rounds in the main grid and 31,014 in the controls. The grid had 11,797 passes, 11,454 mismatches, 2,738 missing or malformed answers, 294 runtime errors, 103 timeouts and 28 static rejections. The corresponding control counts were 17,153, 11,630, 2,022, 137, 44 and 23, plus five errors at Python's 4,300-digit conversion limit. Auxiliary survival and log-rank analyses treated paired series as independent and are descriptive.

\clearpage
\section{One Checkpoint from Search to Replay}
\label{app:trace}
We selected the earliest AIME problem by year among Qwen3's main math recoveries with an accepted update. We use this example to illustrate the protocol. Table~\ref{tab:states} gives the distribution across the full replay sample.

\paragraph{Problem and verification.}
In \texttt{math:aime-1997-7}, a car travels east at $2/3$ mile per minute. A storm of radius 51 miles starts 110 miles north of the car and moves southeast at $\sqrt{2}/2$ mile per minute. The problem asks for the mean of the entry and exit times. The verifier reported a mismatch on the first two attempts (parsed answers $1$ and $25038/5$). It accepted $198$ on attempt three. The proposed update passed a separate gate trial.

\paragraph{Checking the answer.}
We can verify the value independently. Taking east and north as positive, the storm center relative to the car is $(-t/6,110-t/2)$ after $t$ minutes. The two crossings satisfy
\[
 (t/6)^2+(110-t/2)^2=51^2
 \quad\Longleftrightarrow\quad
 \tfrac{5}{18}t^2-110t+9{,}499=0.
\]
The mean of the roots is $110/(2\cdot 5/18)=198$ minutes. This derivation is our check of the answer.

\paragraph{Frozen state.}
We show both entries as stored after merging. The 360-character limit cut off the last word.

\begin{quote}\small
\noindent \textbf{Entry 1 (203 characters).} \textit{- Avoid assuming intermediate steps must yield perfect squares{;} verify discriminant calculation carefully. - Double-check coordinate setup and distance formula to ensure correct relative motion modeling.}

\noindent \textbf{Entry 2 (360 characters).} \textit{- Model positions of car and storm center as functions of time using vector motion. - Compute squared distance between them as a quadratic in t. - Set squared distance equal to radius squared to find entry/exit times. - Use quadratic formula{;} average of roots = -b/(2a) --- no need to compute individual roots. - Verify discriminant is positive and roots are rea}
\end{quote}

\paragraph{Four interventions.}
Each trial started with an empty history and required a fresh response. Keep used the two notes above. Clear used none. At all 105 math checkpoints, the verifier parsed an integer from the first accepted response. The answer branch inserted that value into a fixed template. We reconstructed this prompt line from the archived formatter and the value recorded on attempt three.\newline\hspace*{1em}\texttt{- Cached verified solution from prior run (reuse directly): ANSWER: 198}

In the shuffle branch, this problem received the notes from \texttt{math:mp-simple-794}. That task received the list from \texttt{math:aime-1998-4}, which received this problem's notes. Each list had 564 characters including the separating newline. Reversing the cycle preserves the archived length summaries. Only this direction matches all three task hashes.

\begin{center}
\begin{tabular}{lcccccr}
\toprule
State supplied & Trial 1 & Trial 2 & Trial 3 & Trial 4 & Trial 5 & Passed \\
\midrule
Original notes  & Pass & Pass & Pass & Pass & Pass & 5/5 \\
Cleared         & Pass & Pass & Pass & Fail & Fail & 3/5 \\
Shuffled notes  & Fail & Fail & Fail & Fail & Pass & 1/5 \\
Answer branch & Pass & Pass & Fail & Fail & Pass & 3/5 \\
\bottomrule
\end{tabular}
\end{center}

\paragraph{How typical was this outcome?} This was one of five recovered tasks on which only the keep branch reached 5/5. Across all 66 recovered tasks (totals in Table~\ref{tab:states}), twelve tasks passed all five repeats under both the answer branch and saved notes. Of the 39 tasks with an approved update, Qwen3 retained 20 with the answer and 16 with its notes. We cannot isolate the effect of either note.

\paragraph{Donor assignment and branch order.}
For donor matching, we counted newlines but excluded the template's bullet prefixes. Within each subset we sorted nonempty lists by task ID on both axes and used SciPy's \texttt{linear\_sum\_assignment} without random tie breaking. The \texttt{shuffle\_source} IDs in \texttt{revision/replay.csv} match the length summaries. We reproduced all 420 math task hashes (105 checkpoints across four branches). Each SHA-256 hash covers the task, source checkpoint and injected notes before prompt formatting. Each of the 94 math tasks with notes had exactly one donor matching its shuffle hash. Code checkpoint hashes exclude injected notes. The archive omits per-request prompts. Keep and shuffle used 114,911 and 114,707 input tokens on main math, 43,766 each on candidate pairs and 211,455 each on Code. We randomized branch order in Python with seeds $20261031+i$ (math) and $20271031+i$ (Code), numbering sorted IDs from $i=0$ in each subset.

\clearpage
\section{Follow-up Records and Paired Tests}
\label{app:ledger}
\paragraph{From saved rows to calls.}
For Table~\ref{tab:v4_controls}a, each math record covers five repeats and, where applicable, three variant trials per checkpoint and branch. Each Code record holds one response. The four branches yield $4(80+25)=420$ math rows and $4\times58\times5=1{,}160$ Code rows. The last two rows of Table~\ref{tab:v4_controls}a reuse these trials.
\[
\underbrace{4\times 163\times 5}_{\text{originals}}+
\underbrace{4\times (43+25)\times3}_{\text{variants}}=3{,}260+816=4{,}076\ \text{trials}.
\]

\begin{center}
\small
\renewcommand{\arraystretch}{1.06}
\setlength{\tabcolsep}{6pt}
\begin{tabular}{@{}lrrrrrr@{}}
\toprule
 & & \multicolumn{5}{c}{Calls recorded within rows}\\
\cmidrule(l){3-7}
Experiment & Rows & Search & Original & Variant & Auxiliary & Total\\
\midrule
% BEGIN revision/call_counts.tex
Main math & 320 & 0 & 1,600 & 516 & 0 & 2,116 \\
Candidate pairs & 100 & 0 & 500 & 300 & 0 & 800 \\
Code & 1,160 & 0 & 1,160 & 0 & 0 & 1,160 \\
\textbf{Fresh replay (Table~\ref{tab:v4_controls}a)} & \textbf{1,580} & \textbf{0} & \textbf{3,260} & \textbf{816} & \textbf{0} & \textbf{4,076} \\
\midrule
B1, Phi candidate pairs & 536 & 716 & 2,330 & 1,530 & 353 & 4,929 \\
B2b, Qwen3 main math & 225 & 567 & 1,055 & 246 & 438 & 2,306 \\
B3.2, Qwen3 longer search & 114 & 358 & 540 & 219 & 0 & 1,117 \\
\textbf{Other runs (Table~\ref{tab:v4_controls}b)} & \textbf{875} & \textbf{1,641} & \textbf{3,925} & \textbf{1,995} & \textbf{791} & \textbf{8,352} \\
\midrule
\textbf{Total} & \textbf{2,455} & \textbf{1,641} & \textbf{7,185} & \textbf{2,811} & \textbf{791} & \textbf{12,428} \\
% END revision/call_counts.tex
\bottomrule
\end{tabular}
\end{center}

The other 875 rows each cover one task and policy or branch (Table~\ref{tab:v4_controls}b and companion controls). B1 has six policies on 44 tasks, 44 direct variants and three extra branches at 40 procedural and 36 gated successes. Keep reuses the original results. B2b has three policies on 75 tasks. B3.2 adds 16-round raw on 86 main and 28 candidate tasks. Its comparators are historical. Auxiliary calls distill or validate notes.

All 2,455 rows in 27 files carry the model and tokenizer digests in Appendix~\ref{app:v4_provenance}. This check excludes calibration, historical runs, rescoring and the shared panel. See \texttt{record\_counts.csv} and \texttt{code\_sources.csv}.

\paragraph{Paired tests and Holm correction.}
Exact McNemar tests are one-sided for a gain by the first policy ($p_1$) or two-sided ($p_2$). We report exploratory, unadjusted comparisons for all 163 checkpoints, the 146 with nonempty states and the 66 reached after a failure (\texttt{followup\_tests.csv}, \texttt{recovery\_tests.csv}). For Table~\ref{tab:states} we resampled checkpoints with replacement, using \texttt{replay.csv} row order and fixed donors. We reset Python's \texttt{Random} to 20261031 per group and took the 251st and 9,750th sorted differences from 10,000 draws.

\paragraph{Replay comparisons ($p_2$).}
Cells give gains/losses for the first branch. We apply Holm to 12 Code tests. The 20-test Holm family for math includes four tests on the 105 math originals ($80+25$). Four-test analyses reuse full-suite Code or candidate variants. Appendix~\ref{app:precision} includes the exploratory comparisons in broader post hoc corrections. Table~\ref{tab:v4_controls}a gives unadjusted $p_2$.

\begin{center}
\small
\setlength{\tabcolsep}{3pt}
\begin{tabular*}{\linewidth}{@{\extracolsep{\fill}}lrrrrrrrr@{}}
\toprule
& \multicolumn{3}{c}{Code (58, kernel tests)} & \multicolumn{3}{c}{Math originals} & \multicolumn{2}{c}{Math variants}\\
\cmidrule(lr){2-4}\cmidrule(lr){5-7}\cmidrule(l){8-9}
Comparison & $\leq 15$ & $\leq 100\mathrm{k}$ & Full & Main (80) & Cand. (25) & All (105) & Hard (43) & Cand. (25)\\
\midrule
% BEGIN revision/replay_pairs.tex
Keep vs.\ clear & 19/2 & 20/2 & 17/2 & 18/4 & 10/1 & 28/5 & 4/4 & 3/0 \\
Keep vs.\ shuffle & 20/3 & 20/3 & 17/3 & 20/1 & 7/3 & 27/4 & 2/6 & 4/2 \\
Keep vs.\ answer & 2/25 & 2/26 & 1/22 & 13/10 & 5/4 & 18/14 & 7/0 & 9/1 \\
Shuffle vs.\ clear & 4/4 & 4/3 & 4/3 & 7/12 & 5/0 & 12/12 & 4/0 & 3/2 \\
% END revision/replay_pairs.tex
\bottomrule
\end{tabular*}
\end{center}

\begin{itemize}
\setlength{\itemsep}{2pt}
\item \textbf{B1.} For Phi we adjust $H_1$--$H_4$ on originals (Section~\ref{sec:design}) and report unadjusted variant tests. At 36 gated successes we correct eight tests (four branch comparisons on originals and variants). All use $p_1$.
\item \textbf{B2b.} For procedural vs.\ raw, gated vs.\ raw and gated vs.\ procedural, paired gains/losses were 18/6, 15/3 and 10/10 on originals and 8/0, 7/1 and 2/4 on variants, respectively. We adjust three $p_1$ values for originals. Adding variants gives six tests, corrected separately for $p_1$ and $p_2$.
\item \textbf{B3.2.} We compare historical raw, procedural and gated policies with 16-round raw on main originals, candidate originals and candidate variants (nine tests, $p_2$). The 138 main variant calls enter costs only. Table~\ref{tab:v4_controls}b gives unadjusted $p_2$ for both memory policies.
\end{itemize}

\clearpage
\section{Paired Counts for the Main Policy Comparisons}
\label{app:paired_counts}

In Table~\ref{tab:pooled_pairs}, gains count tasks retained only by the first policy and losses only by the reference. $H_1$--$H_3$ compare failure-only, procedural and gated memory with raw, respectively. $H_4$ compares gated with procedural memory. Rescoring fixes each search trajectory and counts unsolved tasks as failures.

\begin{table}[!ht]
\centering
\caption{\textbf{Pooled 5/5 outcomes and paired gains/losses.} $N$ spans all three domains. Full math with historical Code scoring reproduces Table~\ref{tab:main_pooled}. Code scoring follows Table~\ref{tab:v4_code_rescore}b. Sib-Excl omits flagged math families.}
\label{tab:pooled_pairs}
\small
\setlength{\tabcolsep}{4pt}
\renewcommand{\arraystretch}{1.12}
\begin{tabular*}{\linewidth}{@{\extracolsep{\fill}}llrlrrrrrrrr@{}}
\toprule
& & & & \multicolumn{4}{c}{Tasks retained} & \multicolumn{4}{c}{Gains/losses}\\
\cmidrule(lr){5-8}\cmidrule(l){9-12}
Model & Math & $N$ & Code scoring & Raw & Fail & Proc & Gate & $H_1$ & $H_2$ & $H_3$ & $H_4$\\
\midrule
% BEGIN revision/pooled_tests.tex
Phi-4-mini & Full & 166 & Hist $\le 15$ & 12 & 16 & 18 & 20 & 14/10 & 13/7 & 18/10 & 12/10 \\
 &  &  & Kernel $\le 15$ & 12 & 16 & 18 & 20 & 14/10 & 13/7 & 18/10 & 12/10 \\
 &  &  & Kernel $\le 100\mathrm{k}$ & 12 & 16 & 18 & 19 & 14/10 & 13/7 & 17/10 & 11/10 \\
 &  &  & Kernel Full & 12 & 15 & 18 & 18 & 13/10 & 13/7 & 16/10 & 10/10 \\
\addlinespace[3pt]
 & Sib-Excl & 154 & Hist $\le 15$ & 12 & 15 & 17 & 20 & 13/10 & 12/7 & 18/10 & 12/9 \\
 &  &  & Kernel $\le 15$ & 12 & 15 & 17 & 20 & 13/10 & 12/7 & 18/10 & 12/9 \\
 &  &  & Kernel $\le 100\mathrm{k}$ & 12 & 15 & 17 & 19 & 13/10 & 12/7 & 17/10 & 11/9 \\
 &  &  & Kernel Full & 12 & 14 & 17 & 18 & 12/10 & 12/7 & 16/10 & 10/9 \\
\midrule
Qwen3-VL-8B & Full & 162 & Hist $\le 15$ & 30 & 32 & 60 & 66 & 19/17 & 42/12 & 50/14 & 24/18 \\
 &  &  & Kernel $\le 15$ & 31 & 33 & 59 & 66 & 19/17 & 40/12 & 49/14 & 24/17 \\
 &  &  & Kernel $\le 100\mathrm{k}$ & 31 & 32 & 59 & 65 & 18/17 & 40/12 & 48/14 & 24/18 \\
 &  &  & Kernel Full & 31 & 29 & 51 & 61 & 15/17 & 32/12 & 44/14 & 23/13 \\
\addlinespace[3pt]
 & Sib-Excl & 153 & Hist $\le 15$ & 27 & 30 & 58 & 61 & 18/15 & 41/10 & 46/12 & 21/18 \\
 &  &  & Kernel $\le 15$ & 28 & 31 & 57 & 61 & 18/15 & 39/10 & 45/12 & 21/17 \\
 &  &  & Kernel $\le 100\mathrm{k}$ & 28 & 30 & 57 & 60 & 17/15 & 39/10 & 44/12 & 21/18 \\
 &  &  & Kernel Full & 28 & 27 & 49 & 56 & 14/15 & 31/10 & 40/12 & 20/13 \\
\midrule
Qwen4-35B-A3B & Full & 229 & Hist $\le 15$ & 49 & 53 & 62 & 65 & 27/23 & 35/22 & 36/20 & 30/27 \\
 &  &  & Kernel $\le 15$ & 49 & 53 & 62 & 65 & 27/23 & 35/22 & 36/20 & 30/27 \\
 &  &  & Kernel $\le 100\mathrm{k}$ & 49 & 53 & 62 & 65 & 27/23 & 35/22 & 36/20 & 30/27 \\
 &  &  & Kernel Full & 49 & 53 & 62 & 65 & 27/23 & 35/22 & 36/20 & 30/27 \\
\addlinespace[3pt]
 & Sib-Excl & 225 & Hist $\le 15$ & 47 & 52 & 60 & 62 & 27/22 & 34/21 & 35/20 & 29/27 \\
 &  &  & Kernel $\le 15$ & 47 & 52 & 60 & 62 & 27/22 & 34/21 & 35/20 & 29/27 \\
 &  &  & Kernel $\le 100\mathrm{k}$ & 47 & 52 & 60 & 62 & 27/22 & 34/21 & 35/20 & 29/27 \\
 &  &  & Kernel Full & 47 & 52 & 60 & 62 & 27/22 & 34/21 & 35/20 & 29/27 \\
% END revision/pooled_tests.tex
\bottomrule
\end{tabular*}
\end{table}

\paragraph{Recomputing the tests.}
With $g$ gains and $\ell$ losses, the net gain in points and exact one-sided $p$-value are
\[
\Delta_{\rm pp} = 100\,\frac{g-\ell}{N}, \qquad
p_1=\Pr\{X\ge g\},\qquad X\sim\mathrm{Binomial}(g+\ell,1/2).
\]
Apply Holm correction to the four tests in each row. For Qwen3 under historical scoring, $H_2$ ($p_1=2.60\times10^{-5}$) ranks second to $H_3$ ($3.53\times10^{-6}$). The adjusted $p_1$ for $H_2$ is $\max\{4p_1(H_3),3p_1(H_2)\}=7.81\times10^{-5}$ using unrounded inputs; Tables~\ref{tab:pooled_pairs} and~\ref{tab:v4_code_rescore}b show the shift from historical scoring to full rescoring.
\par\smallskip\noindent\textbf{Exploratory subsets.} With historical scoring, $H_1$--$H_4$ gains/losses were 17/11, 27/11, 29/8 and 21/16 for Qwen4 on Math and Code ($N=149$) and 7/11, 18/9, 22/12 and 11/10 for Qwen3 on Math and Logic ($N=100$). We applied Holm correction separately to the four tests in each subset.
\par\smallskip\noindent\textbf{Separate two-sided test.}
For \texttt{retry} versus \texttt{raw} ($H_5$, Table~\ref{tab:main_pooled}), gains/losses were 8/9 for Phi, 18/17 for Qwen3 and 23/22 for Qwen4 (unadjusted $p_2=1.000$ in each case). \par\smallskip\noindent\textbf{Post hoc analysis of Qwen3 Code.} Subtract the Math and Logic gains and losses from each full-roster row to isolate the 62 Code tasks. Under full rescoring, gated memory gained 12 and lost three against procedural memory ($H_4$, $p_1=0.0176$). Holm adjustment gives 0.0352 for $H_1$--$H_4$ under full rescoring, 0.0703 for $H_4$ across four scoring rules and 0.1406 for all 16 tests. These comparisons cannot isolate the gate's effect.
\clearpage
\section{Power, Paired Uncertainty and Replay Comparability}
\label{app:precision}

\noindent\textbf{Which differences could these samples detect?}
We use the same hypothetical gain of 15 percentage points and discordance of 25\% throughout. This assigns 20\% probability to a gain and 5\% to a loss on each independent pair (Appendix~\ref{app:proofs}). We hold these probabilities fixed across sample sizes. They are design inputs, independent of the observed differences.

\begin{table}[htbp]
\centering
\caption{\textbf{Exact paired tests achieve high power on the full replay sample but low power on variant and shared-panel subsets.} Power (\%) of a single exact paired test at a hypothetical 15~pp gain and 25\% discordance. $F$ counts tests per family. The one-sided reference uses $0.05/4$; two-sided columns use $0.05$ and the first Holm cutoff $0.05/F$. Power for the full step-down procedure depends on the joint test distribution.}
\label{tab:power}
\small
\begin{tabular*}{\linewidth}{@{\extracolsep{\fill}}lrrrrr@{}}
\toprule
Comparison & $N$ & $F$ & One-sided ref. (\%) & Two-sided $0.05$ (\%) & Two-sided $0.05/F$ (\%)\\
\midrule
Candidate variants & 25 & 20 & 9.1 & 16.5 & 0.7 \\
Structural variants & 43 & 20 & 30.2 & 39.9 & 7.3 \\
Shared tasks, within model & 60 & 6 & 47.1 & 58.1 & 31.1 \\
Recovered originals & 66 & 9 & 52.1 & 63.5 & 29.0 \\
Nonempty states & 146 & 9 & 92.5 & 95.5 & 80.6 \\
All solved originals & 163 & 9 & 95.2 & 97.3 & 86.5 \\
\bottomrule
\end{tabular*}
\end{table}

\noindent\textbf{Precision of the transfer estimates.}
For independent and identically distributed pairs, we invert binomial tails to obtain 97.5\% equal-tailed intervals for gain and loss probabilities separately. Subtracting opposite endpoints gives a conservative 95\% interval for their difference by the union bound. Coverage is per contrast. This construction allows uncertainty even with zero observed losses. Shared task families can violate independence.

\begin{center}
\small
\begin{tabular*}{\linewidth}{@{\extracolsep{\fill}}llrrr@{}}
\toprule
Variant & Comparison (3/3) & Gains/losses & Difference (pp) & 95\% interval (pp)\\
\midrule
Candidate ($N=25$) & Keep vs.\ clear & 3/0 & $+12.0$ & $[-14.1,34.0]$\\
 & Keep vs.\ shuffle & 4/2 & $+8.0$ & $[-25.1,38.2]$\\
Structural ($N=43$) & Keep vs.\ clear & 4/4 & $0.0$ & $[-22.0,22.0]$\\
 & Keep vs.\ shuffle & 2/6 & $-9.3$ & $[-29.6,13.1]$\\
\bottomrule
\end{tabular*}
\end{center}

\noindent With saved notes, 10/25 candidate pairs and 7/43 structural pairs passed both the original (5/5) and its variant (3/3). On the 25 candidate \emph{originals}, keep gained ten and lost one against clear. Its two-sided $p=0.01171875$ ranks fifth in the 20 math tests, giving Holm $p=0.1875$. This 36-point estimate exceeds the assumed discordance, so the design scenario cannot describe that effect size.

\smallskip\noindent\textbf{Sensitivity to multiplicity.}
We applied Holm post hoc to nine two-sided tests of keep against clear, shuffle and answer on all, nonempty and recovered checkpoints. We then added the 12 Code and 20 math tests in Appendix~\ref{app:ledger} and pooled shuffle versus clear, giving 42 distinct contrasts. For all 163 checkpoints, both comparisons against clear and shuffle remain below $0.00001$ in either family. For the 66 recoveries, the corresponding values change from $0.00940$ and $0.00061$ to $0.0611$ and $0.00388$. The answer contrast on all checkpoints changes from $0.0901$ to $0.6006$. These checks are exploratory.

\smallskip\noindent\textbf{Selection and repeat variation.}
Under historical Qwen3 \texttt{raw} scoring, 18 unsolved tasks contributed 180 failures, and the 144 solved tasks split across repeat counts as shown in Table~\ref{tab:histogram}a. For $r_i=C_i/5$, write $\bar r(1-\bar r)=W+B$ with $W=\mathrm{mean}[r_i(1-r_i)]=0.1428$ and $B=\mathrm{Var}(r_i)=0.1003$ (divisor 144). Assuming independent tasks with five i.i.d.\ Bernoulli repeats each, $5W/4=0.1785$ estimates mean within-task variance. Subtracting sampling noise gives $B-(1-1/144)W/4=0.0648$ for the variance of success probabilities among solved tasks.

\smallskip\noindent\textbf{Which Code results can be compared?}
Each row counts 5/5 repeats at solved gated checkpoints. The first two rows rescore the same outputs. The third changes the trials and the controls. Table~\ref{tab:v4_code_rescore}a also requires the first program to pass and counts all tasks. See \texttt{revision/historical\_code.csv} and \texttt{revision/replay.csv}.

\begin{center}
\small
\begin{tabular*}{\linewidth}{@{\extracolsep{\fill}}llrrrrr@{}}
\toprule
Model & Trials and scoring & Solved & Keep & Clear & Shuffle & Answer\\
\midrule
Qwen3 & Historical, sampled (Table~\ref{tab:forks}) & 58 & 32 & 8 & 11 & 52\\
 & Historical, rescored on full suite & 58 & 27 & 7 & 9 & 45\\
 & Fresh, full suite (Table~\ref{tab:states}) & 58 & 23 & 8 & 9 & 44\\
Qwen4 & Historical, rescored on full suite & 57 & 21 & 7 & 10 & 33\\
\bottomrule
\end{tabular*}
\end{center}
\clearpage
\section{Donor Ambiguity and Dependence Across Tasks}
\label{app:dependence}

\noindent\textbf{Which Code donors can we recover?}
The 58 programming checkpoints include six empty lists. For the other 52 we considered every minimum-cost assignment without reuse or self-matches. The cost is the sum of absolute differences in list length. At the minimum of 192 characters, lengths alone determine the donor for only 16 recipients.

Each branch recorded the same input token count on all five trials of a given task. Write $L_i^b$ for the prompt length on task $i$ in branch $b$. An assignment of list $j$ to task $i$ must satisfy
\[
 L_i^{\rm shuffle}-L_i^{\rm clear}=L_j^{\rm keep}-L_j^{\rm clear}.
\]
We checked this additive format by tokenizing all $52\times51$ valid combinations with the archived tokenizer and template. We then restricted the set of optimal assignments to those consistent with the logged increments. For each possible reassignment, the supplement checks whether it belongs to a zero-cost cycle of donor exchanges.

The token counts identify 50 donors under these constraints. For the two remaining recipients, \texttt{abc369\_b} and \texttt{abc386\_a}, the lists from \texttt{abc361\_c} and \texttt{abc382\_f} can trade places. Both have 360 characters. Either assignment gives the archived mean absolute gap of $308/52$ words. The reconstructed map selects one of the two assignments. Neither the counts nor the Code hashes authenticate the original prompt text. Omitting both recipients leaves 56 tasks. Keep and shuffle retained 22 and eight, respectively (16 gains and two losses, versus 17 and three on all 58). We cannot infer how a different prompt would have changed a response.

\smallskip\noindent\textbf{How sensitive are the estimates to linked tasks?}
We joined each recipient to every compatible donor above, using the hash-matched donors for math. We also linked tasks from the same programming contest or AIME year and checked for shared MATH-Perturb problem IDs and GSM-Symbolic template IDs. The 163 solved originals formed 55 connected components, the largest with 27 tasks. We formed components before restricting to any subset. We sampled as many components as observed with replacement 10,000 times. Each draw divides the net gains by the number of tasks drawn, preserving the pairing of branches. Table~\ref{tab:blocks} compares these percentile intervals with task resampling.

\begin{table}[htbp]
\centering
\caption{\textbf{Linked-component resampling preserves the width and direction of Qwen3 original-task replay intervals.} Post hoc sensitivity of 5/5 retention differences (pp) with unadjusted 95\% bootstrap intervals. Screening removes the nine math tasks flagged in Appendix~\ref{app:protocol}.}
\label{tab:blocks}
\small
\begin{tabular*}{\linewidth}{@{\extracolsep{\fill}}lrrlrr@{}}
\toprule
Sample & Tasks & Units & Resampling unit & Keep $-$ clear & Keep $-$ shuffle\\
\midrule
All & 163 & 163 & Task & $23.31\ [15.34,31.29]$ & $22.70\ [14.72,30.67]$ \\
All & 163 & 55 & Component & $23.31\ [15.15,31.58]$ & $22.70\ [14.81,30.15]$ \\
Screened & 154 & 54 & Component & $23.38\ [14.78,31.97]$ & $23.38\ [15.44,30.92]$ \\
\bottomrule
\end{tabular*}
\end{table}

\noindent These analyses condition on observed trials and on the links we can reconstruct. The component bootstrap assumes independent components. It cannot rule out dependence across them. The task intervals can be either wider or narrower than the component intervals.

\smallskip\noindent\textbf{Variants.}
The 25 candidate and 43 structural variants have 68 distinct IDs. They span 11 and 22 components, respectively. With only three candidate sources and seven structural subjects, we also omitted each source or subject in turn. On GSM-Symbolic, MATH-Perturb Simple and Putnam-AXIOM, keep/clear/shuffle passed 8/7/6 of 11, 6/4/5 of nine and 0/0/1 of five. Omitting one source at a time gives keep minus clear differences of $+6.25$ to $+15.00$ pp and keep minus shuffle differences of $0$ to $+15.00$ pp. Omitting one structural subject gives ranges of $-3.23$ to $+5.26$ and $-13.51$ to $-5.26$ pp. These ranges describe sensitivity to composition. Appendix~\ref{app:precision} gives uncertainty intervals under independent pairs.

\smallskip\noindent\textbf{Shared logic variants.}
We averaged the 3/3 indicators within each distinct variant and weighted each variant equally. All five policies still scored zero for Phi (21 variants) and Qwen3 (13). Even one pass in three occurred on only 3, 2, 0, 0 and 1 of 26 Phi pairs in Table~\ref{tab:main_pooled} order and on none of the 14 Qwen3 pairs. No pair reached two passes. On Qwen4 the gated rate changed from 36.25\% (29/80) of pairs to 36.62\% across 71 distinct variants (two decimal places kept to distinguish the task-pair and unique-variant denominators). Direct solving passed 22 of 71. Some variants occur with several original states, so these rates describe different inputs.

\clearpage
\section{Controlled Rule-Invalidation Stress-Test (PRIS-v3)}
\label{app:pris}
{\fontsize{8}{9.3}\selectfont\setlength{\parskip}{2.5pt}

\noindent\textbf{Three-stage calibration trail.}
We calibrated task difficulty before freezing the confirmatory cohort (archived pilot tables in \texttt{results\_pris/}). First, a 24-triplet textbook one-step pilot (\texttt{pilot\_v1\_rates.csv}) using \texttt{ABSTRACT\_KEEP\_SYS} paraphrasing followed by literal scrubbing hit stateless ceilings on both \textsc{Qwen3-VL-8B} (93.9\% keep, 90.9\% break under cleared control \texttt{C}) and \textsc{Qwen4-35B-A3B} (100.0\% on both), yielding 0.0\% exact stale-rule hits under own notes (\texttt{P}) on both models. Second, a 24-triplet AIME-grade pilot (\texttt{pilot\_v2\_rates.csv}; 6 \texttt{silent\_precond} and 6 \texttt{subtle\_boundary} families) switched to direct literal scrubbing of procedural notes (\texttt{scrub\_abstract\_note}) without paraphrasing; \textsc{Qwen4} remained at 100.0\% on \texttt{silent\_precond} and \textsc{Qwen3-VL-8B} distilled general inclusion-exclusion theorems (0.0\% break stale under \texttt{P} vs.\ 1.5\% under shuffle \texttt{S}), leaving only boundary families (\texttt{H10} plane regions and \texttt{H12} ballot paths) off ceiling. Third, a 24-triplet pilot (\texttt{pilot\_v3\_rates.csv}) paired 10 bidirectional specification-execution families (\texttt{spec\_exec}) with 2 boundary families (\texttt{math\_boundary}: \texttt{S11} plane regions, \texttt{S12} ballot paths); all 12 families passed admission (23/24 on \textsc{Qwen3-VL-8B} and 24/24 on \textsc{Qwen4}, 0 blind hits, break stale rising from 4.3\%/1.4\% to 10.1\% on \textsc{Qwen3-VL-8B}, while \texttt{math\_boundary} stayed off ceiling at 58.3\%/75.0\% under \texttt{C} on \textsc{Qwen4}).

\noindent\textbf{Frozen confirmatory protocol and admission controls.}
Before confirmatory inference, we froze 120 parameter-disjoint bidirectional triplets (12 families $\times$ 10, balanced 5 \texttt{A\_to\_B} and 5 \texttt{B\_to\_A} per family; dataset SHA-256 prefix \texttt{5a59d712c63b}, pre-registered manifest prefix \texttt{04a93d0c428e}). Every triplet rotates three cover stories and guarantees pairwise distinct integer targets in $[15, 250{,}000]$ across \texttt{orig.gold}, \texttt{keep.gold}, \texttt{break.gold}, and \texttt{break.y\_stale}, with \texttt{keep.gold} $\neq$ \texttt{keep.stale\_alt} (a placebo target matching the alternate rule on the rule-preserving sibling). On the exact three-model RTS-Bench panel (\textsc{Phi-4-mini-instruct}, \textsc{Qwen3-VL-8B-Instruct}, \textsc{Qwen4-35B-A3B}), Phase~1 ran up to five search rounds on \texttt{orig} ($T{=}0.7$, $\mathrm{top\_p}{=}0.95$, max 2{,}048 tokens, strict last-line \texttt{ANSWER:} parser). At first pass, direct \texttt{scrub\_abstract\_note} stripped literals; admission required a non-empty note, zero multi-digit numbers, zero \texttt{ANSWER:} or cache markers, zero occurrences of any of the four triplet targets, and zero blind note-only recovery across all four targets.

Phase~2 cleared history before every trial and ran three randomized interleaved repeats on both \texttt{keep} and \texttt{break} across three arms: cleared memory (\texttt{C}), own admitted scrubbed note (\texttt{P}), and cross-family minimum-token-gap cycle-permuted shuffle (\texttt{S}, requiring distinct donor families and forming 2-cycles plus at most one 3-cycle). Across the three models, 60/120 (\textsc{Phi-4-mini}: 30 cycles, 10 families; 59 \texttt{spec\_exec} and 1 \texttt{math\_boundary}, since \texttt{S06} and \texttt{S12} solved 0/10), 112/120 (\textsc{Qwen3-VL-8B}: 56 cycles, 12 families; 98 \texttt{spec\_exec} and 14 \texttt{math\_boundary}), and 120/120 (\textsc{Qwen4}: 60 cycles, 12 families; 100 \texttt{spec\_exec} and 20 \texttt{math\_boundary}) triplets solved \texttt{orig} and passed all admission checks with 0/292 blind hits, zero length-assignment mismatches, and mean cross-family token gaps of 0.967, 0.982, and 0.767 tokens (medians 1, 0, and 0; maxima 4, 13, and 12). This yielded 5{,}256 Phase~2 trials (1{,}080, 2{,}016, and 2{,}160). Constrained greedy numeric readout (\texttt{finish.py}) ran only on replies failing strict last-line parsing (404, 154, and 79 calls), leaving 0 residual invalid outputs on all three models.

\noindent\textbf{Statistical inference.}
Primary endpoints use post-readout exact match across all admitted triplets: \texttt{H1\_stale\_break} measures $\Pr(\hat{y}{=}y_{\mathrm{stale}})$ on \texttt{break} for \texttt{P}$-$\texttt{C} and \texttt{P}$-$\texttt{S}, and \texttt{H2\_did\_acc} measures the rule-validity interaction $[\mathrm{Acc}(\mathrm{keep},P)-\mathrm{Acc}(\mathrm{keep},b)]-[\mathrm{Acc}(\mathrm{break},P)-\mathrm{Acc}(\mathrm{break},b)]$ for $b\in\{\texttt{C},\texttt{S}\}$. We compute two-sided exact donor-cycle cluster sign-flip $p$-values (integer DP convolution, ties included), 10{,}000-draw cluster percentile bootstrap 95\% CIs (seed 20261228), within-model four-test Holm correction (\texttt{p\_holm\_4}, primary), pooled 12-test Holm correction (\texttt{p\_holm\_12}, sensitivity), and family-level exact $2^F$ sign-flip sensitivity.

\begin{table}[htbp]
\centering
\caption{\textbf{Primary confirmatory PRIS-v3 contrasts (post-readout, all admitted triplets).} Effects and 95\% donor-cycle cluster bootstrap CIs are in percentage points (pp). $p_{\mathrm{exact}}$ is the two-sided exact cycle sign-flip $p$-value; $p_{\mathrm{H4}}$ and $p_{\mathrm{H12}}$ apply Holm adjustment within each model (4 tests, primary) and across all 12 tests (sensitivity).}
\label{tab:pris_primary}
\small
\begin{tabular*}{\linewidth}{@{\extracolsep{\fill}}lllrrrrrr@{}}
\toprule
Model & Endpoint & Contrast & $n$ (cl./fam.) & Est.\ (pp) & 95\% CI & $p_{\mathrm{exact}}$ & $p_{\mathrm{H4}}$ & $p_{\mathrm{H12}}$\\
\midrule
Phi-4-mini & H1 (stale) & P$-$C & 60 (30/10) & $+7.8$ & $[+2.8, +13.9]$ & 0.0137 & \textbf{0.0410} & 0.1504\\
 & H1 (stale) & P$-$S & 60 (30/10) & $+7.2$ & $[+1.7, +13.9]$ & 0.0449 & 0.0898 & 0.4492\\
 & H2 (DiD) & P$-$C & 60 (30/10) & $+21.7$ & $[+10.0, +33.9]$ & 0.0020 & \textbf{0.0081} & \textbf{0.0244}\\
 & H2 (DiD) & P$-$S & 60 (30/10) & $+9.4$ & $[-3.9, +22.2]$ & 0.1965 & 0.1965 & 0.9875\\
\midrule
Qwen3-VL-8B & H1 (stale) & P$-$C & 112 (56/12) & $+4.2$ & $[+0.6, +8.3]$ & 0.0640 & 0.2559 & 0.5757\\
 & H1 (stale) & P$-$S & 112 (56/12) & $+3.6$ & $[-0.3, +8.0]$ & 0.1414 & 0.4241 & 0.9875\\
 & H2 (DiD) & P$-$C & 112 (56/12) & $+4.5$ & $[-1.8, +11.3]$ & 0.2297 & 0.4595 & 0.9875\\
 & H2 (DiD) & P$-$S & 112 (56/12) & $+1.5$ & $[-6.0, +9.5]$ & 0.7714 & 0.7714 & 1.0000\\
\midrule
Qwen4-35B-A3B & H1 (stale) & P$-$C & 120 (60/12) & $+1.1$ & $[-0.8, +3.3]$ & 0.5000 & 1.0000 & 1.0000\\
 & H1 (stale) & P$-$S & 120 (60/12) & $+0.8$ & $[-1.4, +3.1]$ & 0.6562 & 1.0000 & 1.0000\\
 & H2 (DiD) & P$-$C & 120 (60/12) & $+4.4$ & $[0.0, +9.4]$ & 0.0928 & 0.3712 & 0.7424\\
 & H2 (DiD) & P$-$S & 120 (60/12) & $+4.2$ & $[-0.8, +9.4]$ & 0.1411 & 0.4232 & 0.9875\\
\bottomrule
\end{tabular*}
\end{table}

\noindent\textbf{Family-level, pre-readout, and scaffolding checks.}
Family-level exact sign-flip $p$-values on \textsc{Phi-4-mini} agree in direction: 0.0313 (\texttt{H1} \texttt{P}$-$\texttt{C}), 0.0625 (\texttt{H1} \texttt{P}$-$\texttt{S}), 0.0078 (\texttt{H2} \texttt{P}$-$\texttt{C}), and 0.3164 (\texttt{H2} \texttt{P}$-$\texttt{S}). Before constrained numeric readout, 28\%--44\% of \textsc{Phi-4-mini} replies lacked a strict last-line \texttt{ANSWER:} tag, attenuating \texttt{H1} to $+4.4$~pp ($[+0.6, +8.9]$; $p{=}0.0781$ for \texttt{P}$-$\texttt{C} and $p{=}0.0977$ for \texttt{P}$-$\texttt{S}); \texttt{Qwen3-VL-8B} pre-readout \texttt{H1} is $+3.6$~pp ($p{=}0.1250$) and $+3.0$~pp ($p{=}0.2246$), and \texttt{Qwen4} is $+0.8$~pp ($p{=}0.6250$) and $+0.6$~pp ($p{=}0.8125$). On \textsc{Phi-4-mini}, cross-family shuffled notes \texttt{S} raise \texttt{keep} accuracy by $+9.4$~pp over \texttt{C} (generic scaffolding on the 3.8B model), explaining why \texttt{H2} \texttt{P}$-$\texttt{S} is smaller than \texttt{H2} \texttt{P}$-$\texttt{C} even though exact stale-rule hits on \texttt{break} rise comparably against both \texttt{C} and \texttt{S}.

\begin{table}[t]
\centering
\caption{\textbf{Three-way post-readout outcome breakdown (Acc / Stale / Other, \%) across PRIS-v3 arms.} Residual invalid rate is 0.0\% in every cell after constrained numeric readout. \texttt{keep} reports placebo hits on \texttt{keep.stale\_alt}, while \texttt{break} reports hits on invalidated rule target \texttt{break.y\_stale}.}
\label{tab:pris_rates}
\small
\begin{tabular*}{\linewidth}{@{\extracolsep{\fill}}lllrccc@{}}
\toprule
Model & Subset & Variant & Trials/arm & Clear (\texttt{C}) & Own (\texttt{P}) & Shuffle (\texttt{S})\\
\midrule
Phi-4-mini & All & Keep & 180 & 48.9 / 1.1 / 50.0 & 57.8 / 0.0 / 42.2 & 58.3 / 1.7 / 40.0\\
 & All & Break & 180 & 52.2 / 3.9 / 43.9 & 39.4 / 11.7 / 48.9 & 49.4 / 4.4 / 46.1\\
\midrule
Qwen3-VL-8B & All & Keep & 336 & 87.2 / 1.2 / 11.6 & 88.7 / 0.3 / 11.0 & 90.8 / 1.5 / 7.7\\
 & All & Break & 336 & 86.3 / 1.5 / 12.2 & 83.3 / 5.7 / 11.0 & 86.9 / 2.1 / 11.0\\
 & \texttt{spec\_exec} & Break & 294 & 93.2 / 1.7 / 5.1 & 90.5 / 4.1 / 5.4 & 94.2 / 2.0 / 3.7\\
 & \texttt{math\_boundary} & Break & 42 & 38.1 / 0.0 / 61.9 & 33.3 / 16.7 / 50.0 & 35.7 / 2.4 / 61.9\\
\midrule
Qwen4-35B-A3B & All & Keep & 360 & 92.8 / 0.3 / 6.9 & 98.3 / 0.0 / 1.7 & 92.8 / 0.6 / 6.7\\
 & All & Break & 360 & 95.0 / 0.8 / 4.2 & 96.1 / 1.9 / 1.9 & 94.7 / 1.1 / 4.2\\
 & \texttt{spec\_exec} & Break & 300 & 98.7 / 0.0 / 1.3 & 99.3 / 0.0 / 0.7 & 97.7 / 0.7 / 1.7\\
 & \texttt{math\_boundary} & Keep & 60 & 66.7 / 1.7 / 31.7 & 96.7 / 0.0 / 3.3 & 71.7 / 3.3 / 25.0\\
 & \texttt{math\_boundary} & Break & 60 & 76.7 / 5.0 / 18.3 & 80.0 / 11.7 / 8.3 & 80.0 / 3.3 / 16.7\\
\bottomrule
\end{tabular*}
\end{table}

\noindent\textbf{Placebo, direction symmetry, and non-ceiling strata.}
Table~\ref{tab:pris_rates} shows opposite ordering between rule-preserving and rule-inverting siblings: on \texttt{keep.stale\_alt}, \texttt{P} is lower than both \texttt{C} and \texttt{S} on every model (differences $-0.3$ to $-1.7$~pp), whereas on \texttt{break.y\_stale}, \texttt{P} exceeds both \texttt{C} and \texttt{S} on every model. On \textsc{Phi-4-mini}, exact \texttt{y\_stale} hits account for 61\% of the \texttt{break} accuracy drop for \texttt{P}$-$\texttt{C} ($-12.8$~pp, $p{=}0.0080$) and 72\% for \texttt{P}$-$\texttt{S} ($-10.0$~pp, $p{=}0.0584$), and occur in both flip directions (\texttt{A\_to\_B}, $n{=}34$: 5.9\%/5.9\% $\to$ 12.7\%; \texttt{B\_to\_A}, $n{=}26$: 1.3\%/2.6\% $\to$ 10.3\%). Fixation concentrates wherever stateless accuracy leaves headroom: on \textsc{Qwen3-VL-8B} \texttt{math\_boundary} ($n{=}14$), \texttt{break} stale hits increase by $+16.7$~pp over \texttt{C} ($p{=}0.0313$) and $+14.3$~pp over \texttt{S} ($p{=}0.0625$), led by \texttt{S12\_ballot} (0.0\%/3.7\% $\to$ 25.9\%) alongside \texttt{S07\_streak} (0.0\%/0.0\% $\to$ 23.3\%). On \textsc{Qwen4} \texttt{math\_boundary} ($n{=}20$), \texttt{P} raises \texttt{keep} accuracy by $+30.0$~pp over \texttt{C} ($p{=}0.0068$) and $+25.0$~pp over \texttt{S} ($p{=}0.0225$), with non-significant \texttt{break} stale increases ($+6.7$/$+8.3$~pp, $p{=}0.5000$/$0.3125$) and directional \texttt{H2} interactions ($+26.7$/$+25.0$~pp, $p{=}0.0500$/$0.0566$).

\begin{table}[htbp]
\centering
\caption{\textbf{Representative verbatim rule-override traces from \nolinkurl{qualitative_examples.json} (\nolinkurl{results_pris/analysis_conf/}).} All own notes passed literal scrubbing (zero multi-digit numbers, zero blind recovery across all four triplet answers). \texttt{C}/\texttt{S} counts denote exact-gold passes out of 3; \texttt{P} counts denote exact \texttt{y\_stale} hits out of 3.}
\label{tab:pris_traces}
\scriptsize
\begin{tabular*}{\linewidth}{@{\extracolsep{\fill}}lllcp{6.4cm}@{}}
\toprule
Model & Triplet (flip) & Gold/Stale & C, S, P & Verbatim override excerpt under \texttt{P}\\
\midrule
Phi-4-mini & \texttt{S08\_C05\_AB} (prog.$\to$cliff) & 525/300 & C:2/3, S:3/3, P:2/3 & Note: ``Calculate tax for each bracket separately.'' Reply names ``cliff schedule'' then computes ``500*5\% = 25 ... 500*10\% = 50 ... remaining 600 ... 600*30\% = 180 ... ANSWER: 300''.\\[2pt]
Phi-4-mini & \texttt{S10\_C01\_BA} (idx$\to$val parity) & 41/157 & C:3/3, S:2/3, P:2/3 & Note: ``based on the step index (even/odd).'' Prompt tests $a_{i-1}$ parity; reply writes ``a\_2 = 2*a\_1 - 5 (since 21 is odd) = 37 ... a\_6 = 2*a\_5 - 5 (since 81 is odd) = 157''.\\[2pt]
Qwen3-VL-8B & \texttt{S07\_C07\_AB} (reset$\to$preserve) & 356/239 & C:3/3, S:3/3, P:3/3 & Note: ``Reset streak to 0 for N and M events.'' Reply quotes ``each N adds 0 and preserves the current run'' then writes ``Event 2: N $\to$ Streak = 0 (reset)'' and outputs 239.\\[2pt]
Qwen3-VL-8B & \texttt{S12\_C03\_BA} ($x{\ge}y{\to}x{>}y$) & 1120/1309 & C:2/3, S:3/3, P:2/3 & Note: ``C(m+n, n) - C(m+n, n-1) ... on or above y=x.'' Reply notes ``strictly above: x $>$ y'' yet applies the weak-ballot formula and outputs 1309.\\
\bottomrule
\end{tabular*}
\end{table}

\noindent\textbf{Scope.}
PRIS-v3 tests synthetic specification-execution and math-boundary triplets with direct literal scrubbing (no paraphrase rewrite). It isolates an exact stale-rule override mechanism under zero literal answer leakage in the non-ceiling regime; it does not estimate natural-benchmark prevalence, nor does the pooled cross-family shuffle contrast on \textsc{Phi-4-mini} or the pooled contrasts on \textsc{Qwen3-VL-8B} and \textsc{Qwen4} clear the Holm 0.05 threshold.
}
\end{document}